\PassOptionsToPackage{table}{xcolor}
\documentclass[10pt,twocolumn,letterpaper]{article}
\usepackage[pagenumbers]{cvpr}

\usepackage{amsmath,amsfonts,bm}

\def\eqref#1{equation~\ref{#1}}

\def\1{\bm{1}}

\DeclareMathAlphabet{\mathsfit}{\encodingdefault}{\sfdefault}{m}{sl}
\SetMathAlphabet{\mathsfit}{bold}{\encodingdefault}{\sfdefault}{bx}{n}

\definecolor{cvprblue}{rgb}{0.21,0.49,0.74}
\usepackage[pagebackref,breaklinks,colorlinks,allcolors=cvprblue]{hyperref}
\usepackage{url}
\usepackage{booktabs}
\usepackage{tabularx}
\usepackage{array}
\usepackage{xcolor}
\usepackage{pifont}
\usepackage{graphicx}
\usepackage{multirow}

\ifdefined\XeTeXversion
  \DeclareFontFamily{OT1}{rwtable}{}
  \DeclareFontShape{OT1}{rwtable}{m}{n}
    {<-> "[fonts/texgyretermes-regular.otf]:mapping=tex-text"}{}
  \DeclareFontShape{OT1}{rwtable}{m}{it}
    {<-> "[fonts/texgyretermes-italic.otf]:mapping=tex-text"}{}
  \DeclareFontShape{OT1}{rwtable}{b}{n}
    {<-> "[fonts/texgyretermes-bold.otf]:mapping=tex-text"}{}
  \DeclareFontShape{OT1}{rwtable}{b}{it}
    {<-> "[fonts/texgyretermes-bolditalic.otf]:mapping=tex-text"}{}
  \DeclareFontShape{OT1}{rwtable}{bx}{n}
    {<-> "[fonts/texgyretermes-bold.otf]:mapping=tex-text"}{}
  \DeclareFontShape{OT1}{rwtable}{bx}{it}
    {<-> "[fonts/texgyretermes-bolditalic.otf]:mapping=tex-text"}{}
  \newcommand{\RoboWeaveTableFont}{\fontencoding{OT1}\fontfamily{rwtable}\selectfont}
\else
  \newcommand{\RoboWeaveTableFont}{\rmfamily}
\fi

\newcommand{\RoboWeaveModelIcon}[1]{%
  \makebox[1.30em][c]{%
    \raisebox{\dimexpr0.33em-0.5\height\relax}[0pt][0pt]{%
      \includegraphics[width=1.04em,height=0.92em,keepaspectratio]{figure/model_icons/aligned/#1.pdf}%
    }%
  }\hspace{0.36em}%
}

\newcolumntype{L}[1]{>{\raggedright\arraybackslash}p{#1}}
\newcolumntype{C}[1]{>{\centering\arraybackslash}p{#1}}
\newcolumntype{Y}{>{\raggedright\arraybackslash}X}

\title{RoboDeliberator: Benchmarking Agentic Cognitive Capabilities in Interactive Embodied Tasks}

\newcommand{\AffiliationMark}[1]{%
  \hspace{0.12em}\raisebox{-0.19em}{\includegraphics[height=0.96em]{#1}}\hspace{0.28em}%
}
\newcommand{\ProjectPageLink}{%
  \href{https://shawnlee0910.github.io/embodiedscope/}{%
    \mbox{\raisebox{-0.19em}{\includegraphics[height=1em]{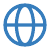}}%
      \hspace{0.34em}Project Page}%
  }%
}
\author{%
  Yuanshuai Li\textsuperscript{1,*}\quad
  Yuping Yan\textsuperscript{1,*}\quad
  Jiaqi Gu\textsuperscript{2}\quad
  Yujing Lou\textsuperscript{2}\quad
  Lubin Fan\textsuperscript{2}\quad
  Yaochu Jin\textsuperscript{1,\ensuremath{\dagger}}\\[3pt]
  \textsuperscript{1}\AffiliationMark{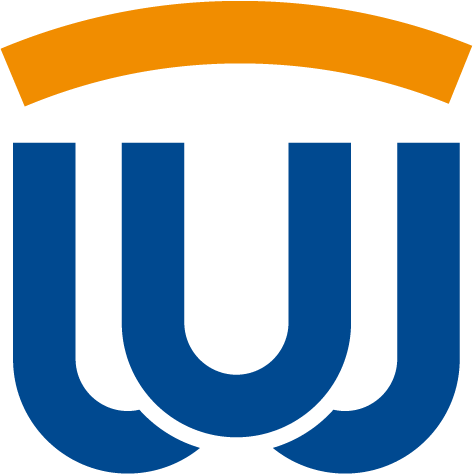}Westlake University\qquad
  \textsuperscript{2}\AffiliationMark{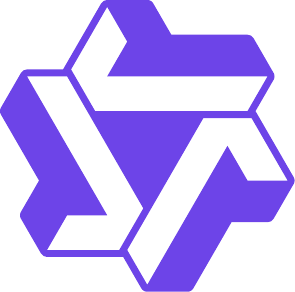}Alibaba Token Hub, Alibaba Group\\[2pt]
  {\small \ProjectPageLink}\\[2pt]
  {\small \textsuperscript{*}Equal contribution\qquad
  \textsuperscript{\ensuremath{\dagger}}Corresponding author}%
}
\hypersetup{pdftitle={\thetitle},pdfauthor={Yuanshuai Li, Yuping Yan, Jiaqi Gu, Yujing Lou, Lubin Fan, Yaochu Jin}}

\usepackage{placeins}
\usepackage{tcolorbox}
\tcbuselibrary{breakable}
\tcbset{
    roboweave listing/.style={
        fonttitle=\bfseries,
        fontupper=\fontsize{8.5}{10}\selectfont,
        coltitle=black,
        colbacktitle=black!7,
        colback=black!2,
        colframe=black!24,
        boxrule=0.45pt,
        sharp corners,
        boxsep=0pt,
        left=8pt, right=8pt, top=5pt, bottom=5pt,
        toptitle=4pt, bottomtitle=4pt,
        before skip=6pt, after skip=8pt,
        before upper={\setlength{\topsep}{0pt}},
    },
}
\newenvironment{RoboWeaveInlineFigure}[1]{%
    \par\addvspace{#1}\nointerlineskip\hbox\bgroup
    \begin{minipage}[b]{\linewidth}\centering\captionsetup{type=figure}%
}{%
    \end{minipage}\egroup
}

\begin{document}

\maketitle

\begin{abstract}

In embodied tasks, agents must link what they observe, what they remember, how they act, and when they verify. Yet overall task success alone cannot show whether a failure comes from basic interaction, one weak capability, or poor coordination across steps. We introduce \textbf{RoboDeliberator}, a benchmark of 240 interactive tasks for a humanoid robot in BEHAVIOR-based simulation that tests both individual capabilities and their coordination. It evaluates four agentic cognitive capabilities: active information acquisition, memory, physical reasoning, and verification and recovery. Its three-level hierarchy spans L0 basic interactions, L1 controlled tasks each emphasizing one capability, and L2 tasks requiring coordinated execution across interdependent steps. Agents rely on egocentric vision and execution feedback without privileged simulator state and act through a shared mid-level action interface that abstracts motor control while preserving task-level decisions. We evaluate 24 agent configurations spanning general-purpose multimodal models and embodied foundation models, with human reference scores on the same tasks. Results reveal distinct L1 capability profiles even among systems with similar average scores. On L1, the leading configuration, GPT-6 Astra with Codex, matches the human average of 85.0\%. On the 20 L2 tasks, it achieves 60.0\% success, compared with 93.3\% for human participants. Analysis of execution trajectories reveals that agents often repeat blocked actions, misidentify targets, and fail to verify task completion. All code will be publicly released.

\end{abstract}

\begin{figure*}[!t]
    \centering
    \includegraphics[width=\textwidth,pagebox=cropbox]{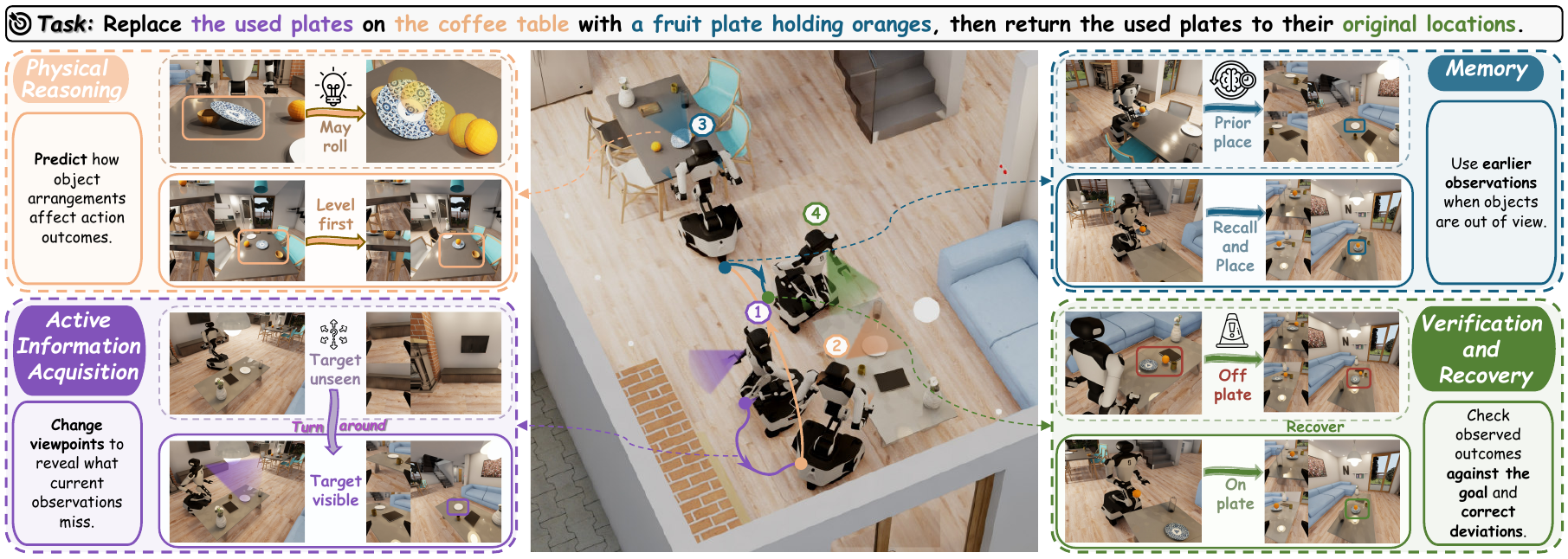}
    \caption{\textbf{Interacting capability demands in RoboDeliberator.} A household task couples active information acquisition~(1), physical reasoning~(2), memory~(3), and verification and recovery~(4) within a single episode.}
    \label{fig:overview}
\end{figure*}

\section{Introduction}

Language-model-based agents have made substantial progress in software engineering and computer use through reasoning, tool use, and iterative feedback \citep{yang2024sweagent,wang2025openhands,zhou2026qwenuiagent}. Extending these advances to physical environments, however, requires agents to reason from partial visual observations, respect physical constraints, and track how their actions change the environment \citep{li2026humanclaw}. Solving physical tasks thus requires a continuous decision loop that links perception, memory, physical reasoning, and verification across steps.

Recent embodied-agent benchmarks examine different aspects of this decision loop, yet still fall short of diagnosing why complete tasks fail. ESI-Bench allows agents to explore and manipulate objects to answer spatial questions, rather than executing physical tasks to a verifiable goal \citep{hong2026esi}. EmbodiedBench spans diverse tasks, but its high-level action interface can bypass some visual grounding decisions, while its low-level manipulation controls can make reasoning errors harder to distinguish from motor execution failures \citep{yang2025embodiedbench}. Isolating task-level decisions therefore requires complete embodied tasks in which agents decide where to look, how to move, and which objects to act on. Because completing these tasks depends on multiple capabilities working together, overall success alone leaves two questions open: which specific capabilities limit current agents, and can they coordinate them across interdependent steps?

To answer these questions, we introduce \textbf{RoboDeliberator}, a diagnostic benchmark of 240 interactive tasks for a humanoid robot across 23 scenes in BEHAVIOR-based simulation, spanning homes, yards, schools, and hotels. It organizes these tasks into a three-level hierarchy. L0 tests basic interactions as a baseline, while L1 uses controlled tasks that each emphasize one core cognitive capability: active information acquisition, memory, physical reasoning, or verification and recovery. L2 tests how agents coordinate multiple capabilities when earlier observations and action outcomes constrain later decisions, as illustrated in Figure~\ref{fig:overview}. Across all tasks, agents act through a shared mid-level action interface with 20 primitives for local movement, viewpoint adjustment, and object interaction. This interface abstracts fine-grained motor control under physical constraints while leaving visual grounding and task-level decisions to the agent. Agents select actions using the task instruction, egocentric RGB observations, and execution feedback, without access to oracle task actions or privileged simulator state such as ground-truth object poses.

We evaluate 24 agent configurations pairing general-purpose multimodal and embodied foundation models with standardized and native agent harnesses, alongside human reference scores on the same tasks. The four L1 subsets reveal distinct capability profiles even among systems with similar average success rates, and the leading configuration matches the overall human average across L1 at 85.0\%. On L2, however, it achieves only 60.0\% success, while human participants average 93.3\% on the same 20 tasks. Trajectory analysis further shows that agents often repeat blocked actions, make spatial grounding errors, and fail to verify task completion.

In summary, our contributions are threefold.

\textbf{First}, we introduce \textbf{RoboDeliberator}, a diagnostic benchmark of 240 interactive tasks for a humanoid robot across 23 scenes in BEHAVIOR-based simulation. We build a mid-level action interface with 20 primitives that leaves visual grounding and task decisions to the agent, while the execution backend handles fine-grained motor control under physical constraints.

\textbf{Second}, we design a three-level task hierarchy in which L0 establishes a baseline for basic interactions, L1 assesses active information acquisition, memory, physical reasoning, and verification and recovery through controlled tasks that each emphasize one capability, and L2 tests coordinated execution on tasks with interdependent capability demands.

\textbf{Third}, we benchmark 24 model--harness configurations alongside human baselines, uncovering distinct capability profiles across L1, clear trade-offs from native harnesses, and a persistent human--agent gap on interdependent L2 tasks.

\section{Related Work}

\subsection{Foundation Models and Agent Systems}

Recent advances in foundation models have enabled diverse approaches to vision-driven robotic control. Vision-language-action models, such as OpenVLA and $\pi_{0.5}$, predict low-level robot actions directly from visual observations and language instructions \citep{kim2025openvla,black2025pi05}. Embodied foundation models, including Embodied-R1.5, Cosmos 3, and RynnBrain 1.1, instead develop multimodal models for spatial perception and physical reasoning \citep{yuan2026embodiedr15,nvidia2026cosmos3,li2026rynnbrain11}. At the system level, multimodal agents and runtime frameworks add planning, memory, and execution monitoring to handle multi-step tasks, as in MAESTRO, Show-Harness, Harness VLA, RoboHarness, and REA \citep{shi2025maestro,chen2026show,zhang2026harness,huang2026roboharness,zhou2026rea}. Because task performance depends on both the model and its agent harness, RoboDeliberator evaluates general-purpose and embodied foundation models under a shared Common Harness alongside native agent harnesses.

\begin{figure*}[!t]
    \centering
    \includegraphics[width=\textwidth,pagebox=cropbox]{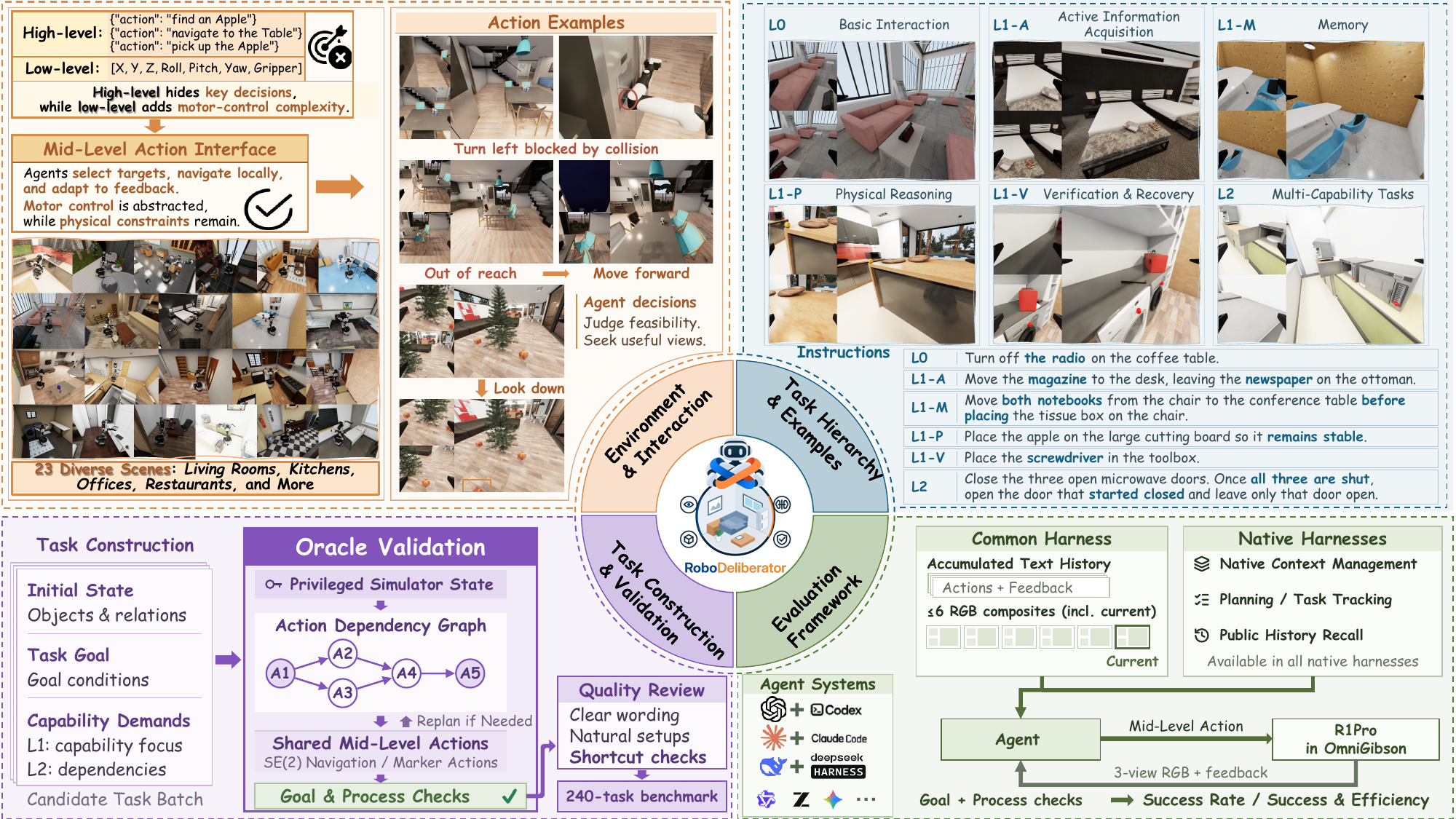}
    \caption{\textbf{RoboDeliberator framework.} Environment and interaction, task hierarchy and examples, task construction and validation, and the evaluation framework.}
    \label{fig:benchmark-framework}
\end{figure*}

\subsection{Embodied Environments and Benchmarks}

Existing embodied-agent benchmarks differ in how agents interact with the environment and how capabilities are evaluated. On the interaction side, ESI-Bench tests spatial reasoning through active question answering \citep{hong2026esi}, while VisualAgentBench and SpatialWorld evaluate visually grounded task execution \citep{liu2025visualagentbench,gao2026spatialworld}. Across action interfaces, EmbodiedBench spans high- and low-level controls \citep{yang2025embodiedbench}, HumanCLAW abstracts fine-grained motion execution \citep{li2026humanclaw}, REAL provides high-level navigation and object-discovery tools \citep{mi2026exploratory}, and SCOPER-bench tests observation-dependent execution and recovery in BEHAVIOR and ProcTHOR via high-level skills such as category-directed navigation \citep{wei2026scoper}. For capability diagnosis, several benchmarks break tasks into modular subproblems \citep{li2024embodied,qi2025bear} or examine individual capabilities such as spatial reasoning-to-action \citep{liu2026spatialact}, memory \citep{yadav2025findingdory,liang2026embodiedmemory}, and failure recovery \citep{liu2026libero}, while RobotAgentBench combines capability-specific tasks with open-ended household scenarios \citep{mao2026robotagentbench}. RobotWorld further profiles multimodal agents across diverse robot embodiments \citep{yang2026robotworld}. In contrast, RoboDeliberator evaluates given tasks for one humanoid robot under a shared mid-level action interface that leaves local movement, viewpoint, and visual instance selection to the agent, pairing controlled L1 capability tasks with interdependent L2 tasks.

\section{RoboDeliberator}
\label{sec:RoboWeave}

Figure~\ref{fig:benchmark-framework} outlines the RoboDeliberator framework. Below, Sec.~\ref{sec:problem-setting} defines the interaction interface, Sec.~\ref{sec:capability-hierarchy} introduces the capability taxonomy and task hierarchy, Sec.~\ref{sec:task-construction} explains controlled task construction, and Sec.~\ref{sec:task-validation} summarizes task validation and benchmark composition.

\subsection{Benchmark Setup and Interaction Interface}
\label{sec:problem-setting}

RoboDeliberator evaluates goal-directed robotic tasks for a humanoid robot in BEHAVIOR-based simulation~\citep{li2023behavior1k}. Each task specifies an initial environment configuration, a natural-language instruction $g$, and task requirements covering final goal conditions and, when specified, execution-history constraints. At decision step $t$, let $s_t$ be the underlying environment state and $o_t$ be the egocentric visual observation generated from that state. Given $g$, current observation $o_t$, and the accessible public interaction history $h_t$ retained from earlier steps, the evaluated agent policy $\pi$, representing the underlying model and its runtime harness, selects an action:
\begin{equation}
    a_t = \pi(g,o_t,h_t).
\end{equation}
Executing $a_t$ produces an updated state $s_{t+1}$, a public execution receipt $\rho_t$, and the next observation $o_{t+1}$:
\begin{equation}
    (s_{t+1},\rho_t) = \mathcal{E}(s_t,a_t),
    \qquad
    o_{t+1} = \mathcal{O}(s_{t+1}),
\end{equation}
where $\mathcal{E}$ models action execution and state transitions, and $\mathcal{O}$ generates visual observations.

All agent configurations use the same grounded interaction interface, as shown in the lower-right panel of Figure~\ref{fig:benchmark-framework}. The interface provides egocentric RGB views from one head camera and two wrist cameras, temporary visual markers for target selection, mid-level actions, and public execution receipts. Depth maps, semantic segmentation, object poses, scene graphs, and hidden verification signals remain internal to the environment. The \emph{Common Harness} runs a standardized observation--decision--action loop across model APIs. It retains public text records of actions and receipts along with a bounded window of RGB observations. \emph{Native Agent Harnesses} manage their own planning and session context and can retrieve earlier observations and execution records from the public history of the same episode. Appendix~\ref{app:evaluation-harness} describes both settings in detail.

\begin{figure}[!t]
    \centering
    \includegraphics[width=\columnwidth]{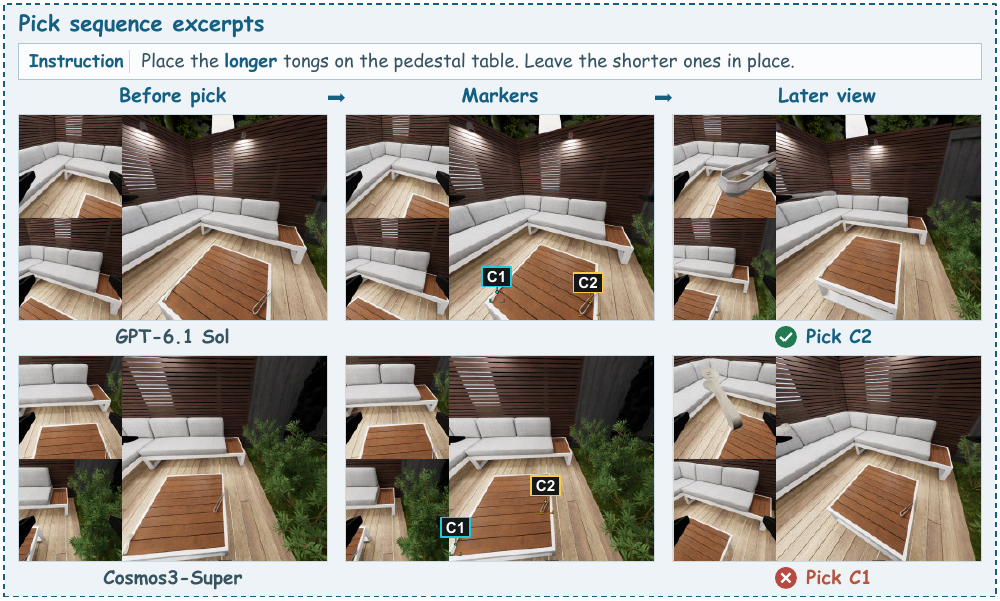}
    \caption{\textbf{Marker selection.} Each row shows a trajectory excerpt. The right column shows views after the pick and repositioning.}
    \label{fig:marker-trajectories}
\end{figure}

The mid-level action interface preserves task-level decisions while abstracting fine-grained motor control. High-level commands that locate targets, navigate to named objects, or execute entire subtasks can make those task-level decisions on the agent's behalf. Joint-level commands and continuous end-effector trajectories require the agent to handle motor control outside our evaluation scope. With the 20 primitives in Table~\ref{tab:action20-overview}, agents choose where to move, where to look, and which targets to act on. For object-directed actions, a category name such as \texttt{mug} can refer to several instances. The agent requests temporary markers for candidate objects or interaction regions visible in the current observation and uses the current observation and task context to select the intended target, which the backend executes under geometric and state constraints. Because marker IDs apply only to the current selection stage and carry no object identity once that frame leaves the active view, the agent may also attach a brief target description when selecting a marker. Retaining this description in the public action history lets later steps track earlier actions through the agent's own visual identification, even if mistaken, without leaking ground-truth object names. Figure~\ref{fig:marker-trajectories} shows two target selections in the same task, and Appendix~\ref{app:visual-target-selection} details the selection protocol.

\begin{table}[t]
    \centering
    \caption{\textbf{Mid-level action interface.}}
    \label{tab:action20-overview}
    \small
    \setlength{\tabcolsep}{4pt}
    \renewcommand{\arraystretch}{1.06}
    \begin{tabularx}{\columnwidth}{@{}>{\raggedright\arraybackslash\itshape}p{0.50\columnwidth}>{\raggedright\arraybackslash}X@{}}
        \toprule
        \textbf{\upshape\small Action} & \textbf{Description} \\
        \midrule
        Move forward or backward\newline
        Move left or right
        & Body-relative translation\newline $0.15$\,m per basic step \\
        Turn left or right
        & Yaw by $10^\circ$ per basic step \\
        Look up or down
        & Camera pitch (down/center/up) \\
        \midrule[0.35pt]
        Pick
        & Grasp the target object \\
        Place on the floor
        & Place on the floor \\
        Place inside or on top\newline
        Place next to or under
        & Place relative to the target \\
        Open or close
        & Open or close the target \\
        Toggle on or off
        & Switch a device on or off \\
        \midrule[0.35pt]
        Wait & Refresh the observation \\
        Done & End the episode \\
        \bottomrule
    \end{tabularx}
\end{table}

\begingroup\clubpenalty=10000
The shared execution backend checks action-specific constraints, including reachability, navigation collisions, placement feasibility, and object-state preconditions. As execution feedback, public execution receipts report whether an action completed or was blocked, along with measured local displacement and a coarse failure category when available, such as out of reach or navigation blockage. They provide no object identities, exact distances, direction hints, or task-progress signals, as detailed in Appendix~\ref{app:public-outcomes}. The scene can change even when an action is blocked, so the agent uses the receipt and the resulting visual observation to check what changed and decide whether to continue, recover, or stop. The environment's canonical verifier independently determines task success by checking the final goal conditions and any requirements specified for the execution history.
\par\endgroup

\subsection{Capability Taxonomy and Task Hierarchy}
\label{sec:capability-hierarchy}

Completing a robotic task involves more than executing a fixed sequence of actions. As illustrated in Figure~\ref{fig:overview}, an agent may need to search for an unseen object, remember its original location, choose a physically feasible placement, and check whether the result meets the task requirements. These demands arise at different points during execution and can affect one another. RoboDeliberator organizes them into four agentic cognitive capabilities based on the information and decisions required to complete the task.

The first two dimensions concern how agents obtain and use information. \textbf{Active Information Acquisition (A)} requires the agent to seek information that is not yet available, often by moving, changing its view, or interacting with the environment. \textbf{Memory (M)} requires the agent to use information from earlier in the episode that is unavailable in the current view~\citep{liang2026embodiedmemory}. The other two dimensions concern actions and their outcomes. \textbf{Physical Reasoning (P)} requires the agent to choose actions based on physical constraints, such as reachability, containment, support, and available space. \textbf{Verification and Recovery (V)} requires the agent to check whether an action produced the expected result and adjust its behavior when necessary.

To evaluate these capabilities, RoboDeliberator organizes tasks into three levels with distinct diagnostic roles. \textbf{L0: Basic Interaction} evaluates whether agents can complete basic interactions through the shared interface. Performance on L0 provides a baseline for interpreting results on L1 and L2, which also rely on basic navigation and manipulation. \textbf{L1: Capability-Focused Tasks} uses controlled tasks that each emphasize one capability. Isolating one primary demand per subset separates capability-specific weaknesses that aggregate scores can hide. \textbf{L2: Structured Multi-Capability Tasks} requires agents to meet two or three interdependent capability demands within the same episode. Information acquired or conditions established to meet one demand constrain how the agent can meet another, testing whether agents coordinate capabilities across steps.

Section~\ref{sec:task-construction} details how these controlled capability demands and cross-step dependencies are constructed.

\subsection{Controlled Task Construction}
\label{sec:task-construction}

Every task in RoboDeliberator is built on BEHAVIOR-1K assets across 23 scenes, including homes, yards, schools, and hotels~\citep{li2023behavior1k}. We populate each scene with everyday objects, furniture, containers, and support surfaces, specifying an initial state, target goal conditions, and required capabilities, as summarized in Figure~\ref{fig:benchmark-framework}.

L0 tasks provide a baseline for basic interaction, such as turning off a radio on a coffee table (Figure~\ref{fig:benchmark-framework}).

We construct L1 tasks around four capability demands, with each task designed to emphasize one primary capability under the shared action interface. Active Information Acquisition tasks withhold key evidence from the initial view, requiring agents to move and inspect candidates, such as finding the desk and distinguishing the magazine from the newspaper. Memory tasks tie later goals to earlier object locations, states, or events across intervening actions, such as recalling which chair initially held the notebooks after retrieving a tissue box. Physical Reasoning tasks impose fit, support, stacking, and reachability constraints, such as stabilizing a tilted cutting board before placing an apple on it. Verification and Recovery tasks introduce outcome mismatches via predefined post-action resets that alter the scene after a \texttt{completed} receipt, such as an opened toolbox failing to stay open, requiring visual verification and recovery rather than trusting receipts alone, detailed in Appendix~\ref{app:controlled-variants}.

L2 couples two or three capability demands within an episode through explicit action-dependency graphs in Figure~\ref{fig:benchmark-framework}. Rather than putting independent subtasks side by side, L2 makes earlier observations or states govern later feasibility and verification: in a multi-microwave store scene, the agent must locate microwaves outside its initial view while remembering which door started closed so it opens only that door after closing the rest. Appendix~\ref{app:l2-current-condition-example} shows an L2 trajectory.

\subsection{Task Validation and Benchmark Composition}
\label{sec:task-validation}
\label{sec:benchmark-composition}

RoboDeliberator validates tasks in two stages, outlined in Figure~\ref{fig:benchmark-framework}. First, we filter out tasks already satisfied at initialization and validate remaining candidates with a privileged, execution-based oracle restricted to the shared mid-level actions; evaluated agents never access privileged simulator state.

Given the target goal and current simulator state, the oracle compiles an action dependency graph covering access prerequisites, ordering, and goal-preservation rules. During execution, it queries the canonical verifier after each operation, recompiling the remaining plan when a postcondition stays unmet and applying bounded recovery across alternative candidates or independent subtasks when safe continuation is possible. A successful rollout provides a constructive witness that the task is solvable under the benchmark's action and verification contracts. Automating this check under the mid-level interface enables scalable construction of verified, solvable tasks.

Candidates that pass oracle validation then undergo a quality review to remove ambiguous wording, unnatural setups, or capability shortcuts. This pipeline yields 240 tasks: 100 basic interactions in L0, 120 in L1 with 30 per cognitive capability, and 20 structured tasks in L2. Appendix~\ref{app:benchmark-details} details task validation and benchmark composition.

\section{Experiments}
\label{sec:experiments}

\subsection{Evaluation Setup}
\label{sec:evaluation-setup}
\label{sec:agent-configurations}

\noindent\textbf{Evaluation Protocol.}
We evaluate all agent systems on the same 240 RoboDeliberator tasks. Each run starts from the specified initial state and uses the shared interaction interface without access to privileged simulator state or hidden verification signals. All systems share the same action-decision budget for each task (Appendix~\ref{app:action-budgets}), and an episode can end when the agent calls \texttt{done} or reaches the budget limit. The verifier checks the final world state and all required conditions during execution.

\noindent\textbf{Evaluated Agent Systems.}
We evaluate 24 configurations, comprising 18 under the Common Harness and six native-harness pairings, across general-purpose multimodal models and embodied foundation models~\citep{nvidia2026cosmos3,yuan2026embodiedr15,li2026rynnbrain11}. The native configurations pair four GPT models with Codex~\citep{openai2025codexcli}, Claude Opus 5.5 with Claude Code~\citep{anthropic2025claudecode}, and DeepSeek-V4.1-Flash-1017 with DeepSeek Harness~\citep{deepseek2026harness}. For models with explicit reasoning control, we generally use the highest setting. For Opus 5.5, we use \texttt{high} to balance reasoning effort and runtime. Appendix~\ref{app:frozen-configurations} lists the full configurations and inference settings.

\noindent\textbf{Human Evaluation.}
Three different participants attempted each task through a web console,
using the same mid-level actions and rules as the agents.
Human (Avg.) averages the three outcomes for each task and then averages
across tasks. Human (Best-of-3) reports the fraction of tasks solved by
at least one of the three participants.
Appendix~\ref{app:human-evaluation} details the protocol and shows the web console.

\begin{table*}[!t]
\centering
\small\RoboWeaveTableFont
\newlength{\RoboWeaveSRWidth}
\newlength{\RoboWeaveSELWidth}
\newsavebox{\RoboWeaveSELNumber}
\settowidth{\RoboWeaveSRWidth}{\textbf{100.00}}
\settowidth{\RoboWeaveSELWidth}{{\footnotesize 00.00}}
\newcommand{\RoboWeaveParenthesizedSEL}[1]{%
    \sbox{\RoboWeaveSELNumber}{#1}%
    \rlap{\kern\dimexpr(\RoboWeaveSELWidth-\wd\RoboWeaveSELNumber)*2/5\relax(}%
    \phantom{(}\makebox[\RoboWeaveSELWidth][r]{\usebox{\RoboWeaveSELNumber}})}
\newcommand{\RoboWeaveAlignedScores}[2]{\mbox{%
    \makebox[\RoboWeaveSRWidth][r]{#1}\kern.1em{\footnotesize #2}}}
\newcommand{\RoboWeaveScore}[2]{\RoboWeaveAlignedScores{#1}{\textcolor{black!65}{\RoboWeaveParenthesizedSEL{#2}}}}
\newcommand{\RoboWeaveHumanScore}[1]{\RoboWeaveAlignedScores{#1}{\phantom{\RoboWeaveParenthesizedSEL{}}}}
\caption{\textbf{Overall performance across RoboDeliberator.} Task Success Rate (SR) and Success weighted by Execution Length (SEL), both $\uparrow$.}
\label{tab:l1_panel_matrix_accuracy}
\setlength{\tabcolsep}{3.5pt}
\renewcommand{\arraystretch}{1.15}
\begin{tabularx}{\textwidth}{@{}l*{6}{>{\centering\arraybackslash}X}@{}}
\toprule
\textbf{Agent system} & \textbf{L0} & \multicolumn{4}{c}{\textbf{L1}} & \textbf{L2} \\
\cmidrule(lr){3-6}
& & \textbf{Info.\ Acq.} & \textbf{Memory} & \textbf{Verif.\ \& Rec.} & \textbf{Phys.\ Reason.} & \\
\midrule
\multicolumn{7}{l}{\textit{General-purpose large models}} \\
\RoboWeaveModelIcon{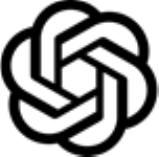}GPT-6.1 Terra & \RoboWeaveScore{87.00}{74.00} & \RoboWeaveScore{86.67}{52.04} & \RoboWeaveScore{73.33}{58.67} & \RoboWeaveScore{53.33}{38.91} & \RoboWeaveScore{56.67}{42.27} & \RoboWeaveScore{50.00}{29.07} \\
\rowcolor{gray!10}
\hspace*{1em}\RoboWeaveModelIcon{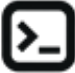}+ \textbf{\textit{Codex}} & \RoboWeaveScore{94.00}{\underline{80.82}} & \RoboWeaveScore{90.00}{57.00} & \RoboWeaveScore{76.67}{65.20} & \RoboWeaveScore{66.67}{45.13} & \RoboWeaveScore{66.67}{46.11} & \RoboWeaveScore{55.00}{\textbf{40.16}} \\
\RoboWeaveModelIcon{openai}GPT-6.1 Sol & \RoboWeaveScore{77.00}{65.26} & \RoboWeaveScore{80.00}{52.77} & \RoboWeaveScore{46.67}{31.70} & \RoboWeaveScore{26.67}{23.16} & \RoboWeaveScore{43.33}{32.63} & \RoboWeaveScore{25.00}{14.98} \\
\rowcolor{gray!10}
\hspace*{1em}\RoboWeaveModelIcon{codex}+ \textbf{\textit{Codex}} & \RoboWeaveScore{80.00}{67.78} & \RoboWeaveScore{96.67}{\textbf{67.59}} & \RoboWeaveScore{80.00}{62.63} & \RoboWeaveScore{60.00}{42.74} & \RoboWeaveScore{33.33}{23.29} & \RoboWeaveScore{45.00}{31.66} \\
\RoboWeaveModelIcon{openai}GPT-6 Astra & \RoboWeaveScore{88.00}{76.09} & \RoboWeaveScore{90.00}{\underline{64.45}} & \RoboWeaveScore{66.67}{47.52} & \RoboWeaveScore{73.33}{\underline{54.14}} & \RoboWeaveScore{86.67}{\textbf{61.17}} & \RoboWeaveScore{45.00}{28.05} \\
\rowcolor{gray!10}
\hspace*{1em}\RoboWeaveModelIcon{codex}+ \textbf{\textit{Codex}} & \RoboWeaveScore{95.00}{\textbf{82.95}} & \RoboWeaveScore{90.00}{55.84} & \RoboWeaveScore{90.00}{\textbf{69.66}} & \RoboWeaveScore{83.33}{\textbf{59.91}} & \RoboWeaveScore{76.67}{\underline{57.78}} & \RoboWeaveScore{60.00}{\underline{33.98}} \\
\RoboWeaveModelIcon{openai}GPT-5.6 Sol & \RoboWeaveScore{69.00}{58.62} & \RoboWeaveScore{70.00}{36.77} & \RoboWeaveScore{43.33}{35.17} & \RoboWeaveScore{26.67}{17.98} & \RoboWeaveScore{30.00}{24.89} & \RoboWeaveScore{25.00}{13.15} \\
\rowcolor{gray!10}
\hspace*{1em}\RoboWeaveModelIcon{codex}+ \textbf{\textit{Codex}} & \RoboWeaveScore{71.00}{59.97} & \RoboWeaveScore{73.33}{47.20} & \RoboWeaveScore{70.00}{50.33} & \RoboWeaveScore{26.67}{16.70} & \RoboWeaveScore{33.33}{28.04} & \RoboWeaveScore{30.00}{21.44} \\
\rowcolor{gray!10}
\RoboWeaveModelIcon{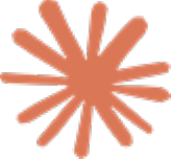}Opus 5.5 + \mbox{\textbf{\textit{Claude Code}}} & \RoboWeaveScore{89.00}{71.87} & \RoboWeaveScore{90.00}{63.36} & \RoboWeaveScore{86.67}{\underline{65.31}} & \RoboWeaveScore{56.67}{38.90} & \RoboWeaveScore{60.00}{44.26} & \RoboWeaveScore{45.00}{26.79} \\
\RoboWeaveModelIcon{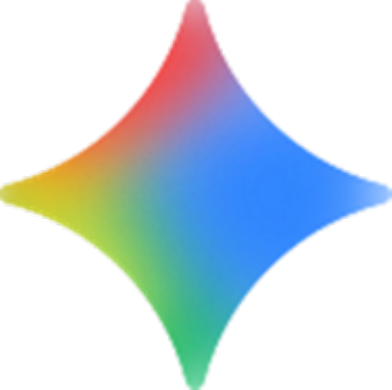}Gemini-3.8-Flash & \RoboWeaveScore{51.00}{39.87} & \RoboWeaveScore{80.00}{39.83} & \RoboWeaveScore{66.67}{38.80} & \RoboWeaveScore{33.33}{20.75} & \RoboWeaveScore{43.33}{24.88} & \RoboWeaveScore{20.00}{8.28} \\
\RoboWeaveModelIcon{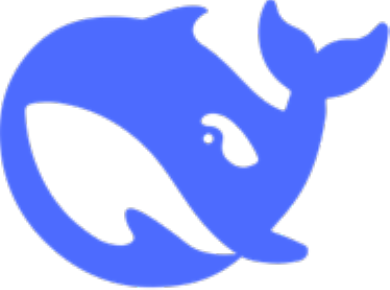}DeepSeek-V4.1-Flash & \RoboWeaveScore{57.00}{38.86} & \RoboWeaveScore{63.33}{22.10} & \RoboWeaveScore{36.67}{23.24} & \RoboWeaveScore{40.00}{8.56} & \RoboWeaveScore{33.33}{6.56} & \RoboWeaveScore{15.00}{4.65} \\
\RoboWeaveModelIcon{deepseek}DeepSeek-V4.1-Flash-1017 & \RoboWeaveScore{52.00}{39.72} & \RoboWeaveScore{63.33}{25.12} & \RoboWeaveScore{23.33}{6.81} & \RoboWeaveScore{43.33}{22.65} & \RoboWeaveScore{23.33}{10.49} & \RoboWeaveScore{10.00}{2.29} \\
\rowcolor{gray!10}
\hspace*{1em}\RoboWeaveModelIcon{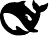}+ \mbox{\textbf{\textit{DeepSeek Harness}}} & \RoboWeaveScore{69.00}{41.64} & \RoboWeaveScore{76.67}{30.00} & \RoboWeaveScore{36.67}{15.76} & \RoboWeaveScore{50.00}{15.90} & \RoboWeaveScore{46.67}{20.78} & \RoboWeaveScore{30.00}{15.06} \\
\RoboWeaveModelIcon{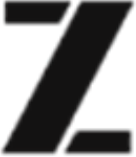}GLM-5.3-Flash & \RoboWeaveScore{52.00}{39.58} & \RoboWeaveScore{53.33}{19.58} & \RoboWeaveScore{36.67}{20.47} & \RoboWeaveScore{46.67}{27.29} & \RoboWeaveScore{23.33}{15.65} & \RoboWeaveScore{15.00}{5.92} \\
\RoboWeaveModelIcon{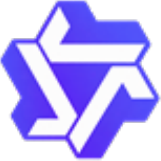}Qwen3.8-Max & \RoboWeaveScore{47.00}{40.97} & \RoboWeaveScore{63.33}{34.86} & \RoboWeaveScore{33.33}{17.35} & \RoboWeaveScore{50.00}{35.86} & \RoboWeaveScore{53.33}{31.41} & \RoboWeaveScore{25.00}{12.62} \\
\RoboWeaveModelIcon{qwen}Qwen3.8-27B & \RoboWeaveScore{39.00}{35.59} & \RoboWeaveScore{50.00}{26.17} & \RoboWeaveScore{10.00}{8.89} & \RoboWeaveScore{16.67}{14.30} & \RoboWeaveScore{13.33}{8.86} & \RoboWeaveScore{20.00}{10.42} \\
\RoboWeaveModelIcon{qwen}Qwen3.5-122B-A10B & \RoboWeaveScore{23.00}{19.62} & \RoboWeaveScore{33.33}{12.20} & \RoboWeaveScore{3.33}{3.33} & \RoboWeaveScore{6.67}{6.67} & \RoboWeaveScore{13.33}{7.27} & \RoboWeaveScore{0.00}{0.00} \\
\midrule
\multicolumn{7}{l}{\textit{General-purpose small models}} \\
\RoboWeaveModelIcon{qwen}Qwen3.5-4B & \RoboWeaveScore{15.00}{11.03} & \RoboWeaveScore{10.00}{7.62} & \RoboWeaveScore{3.33}{3.33} & \RoboWeaveScore{10.00}{5.12} & \RoboWeaveScore{0.00}{0.00} & \RoboWeaveScore{0.00}{0.00} \\
\RoboWeaveModelIcon{qwen}Qwen3.5-9B & \RoboWeaveScore{16.00}{10.09} & \RoboWeaveScore{16.67}{8.02} & \RoboWeaveScore{0.00}{0.00} & \RoboWeaveScore{3.33}{0.58} & \RoboWeaveScore{3.33}{0.59} & \RoboWeaveScore{0.00}{0.00} \\
\midrule
\multicolumn{7}{l}{\textit{Embodied foundation models}} \\
\RoboWeaveModelIcon{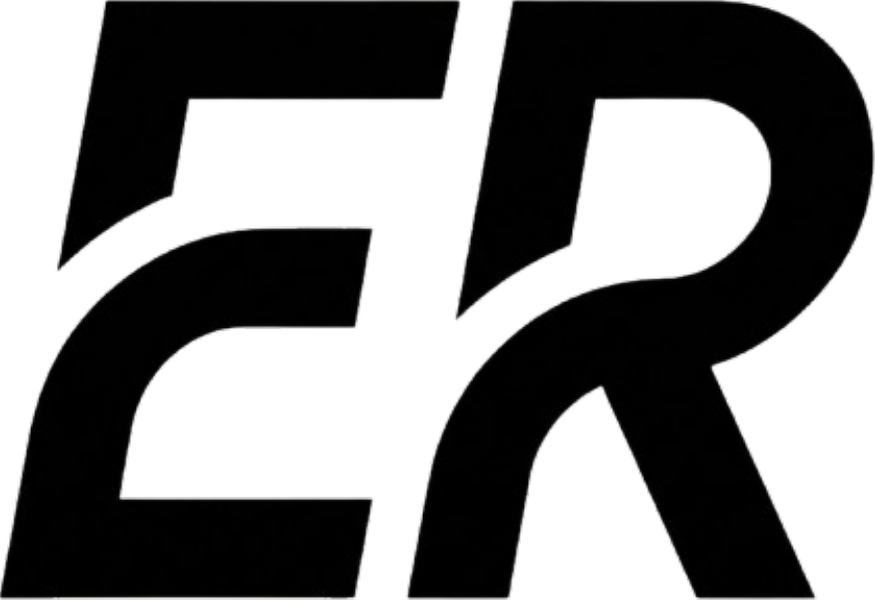}Embodied-R1.5 & \RoboWeaveScore{6.00}{4.54} & \RoboWeaveScore{0.00}{0.00} & \RoboWeaveScore{0.00}{0.00} & \RoboWeaveScore{0.00}{0.00} & \RoboWeaveScore{0.00}{0.00} & \RoboWeaveScore{0.00}{0.00} \\
\RoboWeaveModelIcon{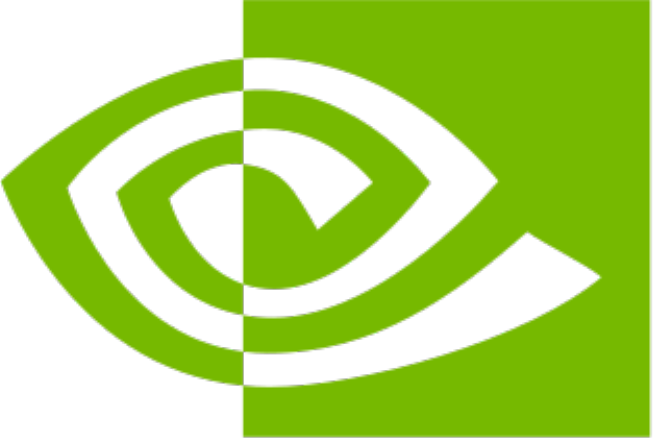}Cosmos3-Nano & \RoboWeaveScore{10.00}{7.73} & \RoboWeaveScore{3.33}{3.33} & \RoboWeaveScore{0.00}{0.00} & \RoboWeaveScore{10.00}{1.85} & \RoboWeaveScore{0.00}{0.00} & \RoboWeaveScore{0.00}{0.00} \\
\RoboWeaveModelIcon{nvidia}Cosmos3-Super & \RoboWeaveScore{16.00}{5.26} & \RoboWeaveScore{6.67}{1.67} & \RoboWeaveScore{3.33}{3.10} & \RoboWeaveScore{10.00}{2.51} & \RoboWeaveScore{3.33}{0.67} & \RoboWeaveScore{0.00}{0.00} \\
\RoboWeaveModelIcon{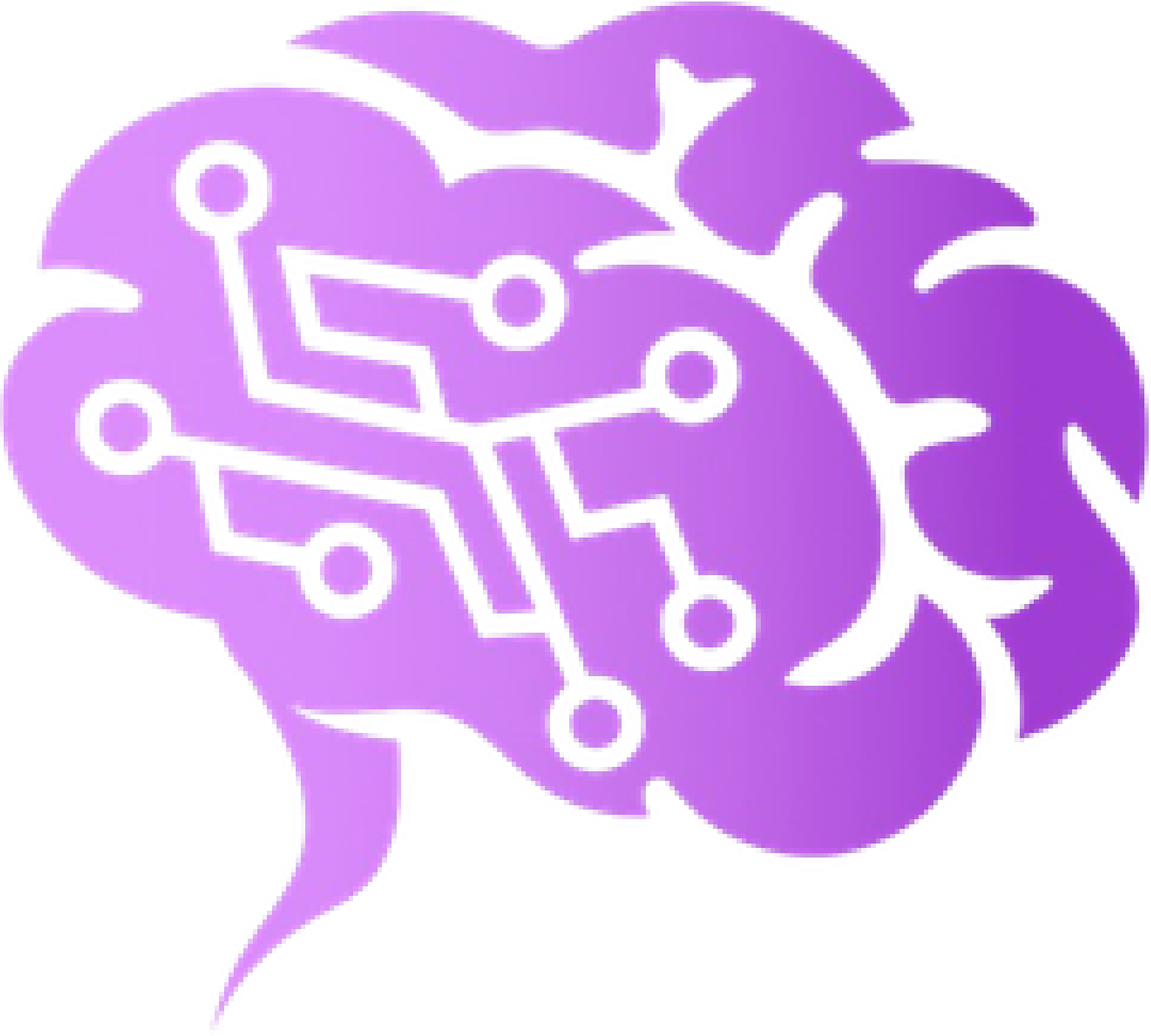}RynnBrain1.1-9B & \RoboWeaveScore{14.00}{11.22} & \RoboWeaveScore{6.67}{6.67} & \RoboWeaveScore{0.00}{0.00} & \RoboWeaveScore{3.33}{2.22} & \RoboWeaveScore{3.33}{1.11} & \RoboWeaveScore{0.00}{0.00} \\
\RoboWeaveModelIcon{rynnbrain}RynnBrain1.1-122B-A10B & \RoboWeaveScore{24.00}{16.03} & \RoboWeaveScore{23.33}{7.06} & \RoboWeaveScore{13.33}{10.56} & \RoboWeaveScore{13.33}{11.72} & \RoboWeaveScore{10.00}{4.62} & \RoboWeaveScore{0.00}{0.00} \\
\midrule
\rowcolor{blue!5}
\RoboWeaveModelIcon{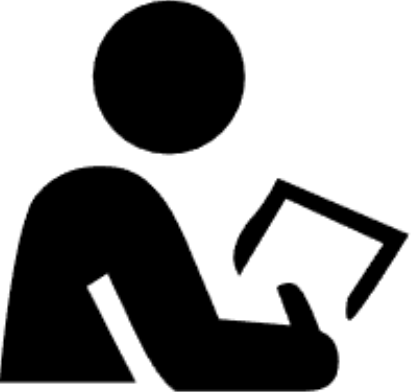}Human (Avg.) & \RoboWeaveHumanScore{91.00} & \RoboWeaveHumanScore{82.22} & \RoboWeaveHumanScore{85.56} & \RoboWeaveHumanScore{91.11} & \RoboWeaveHumanScore{81.11} & \RoboWeaveHumanScore{93.33} \\
\rowcolor{blue!5}
\RoboWeaveModelIcon{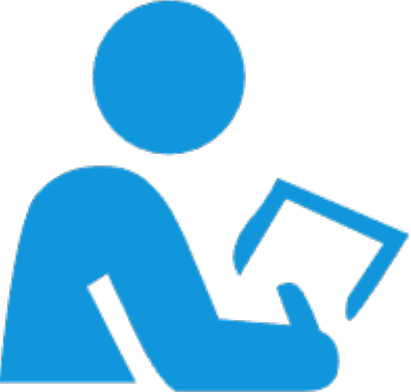}Human (Best-of-3) & \RoboWeaveHumanScore{100.00} & \RoboWeaveHumanScore{100.00} & \RoboWeaveHumanScore{100.00} & \RoboWeaveHumanScore{100.00} & \RoboWeaveHumanScore{100.00} & \RoboWeaveHumanScore{95.00} \\
\bottomrule
\end{tabularx}
\par\smallskip
\raggedright \textbf{Bold} and \underline{underlining} mark the highest and second-highest eligible SEL, respectively.
\end{table*}

\begin{figure*}[!t]
    \centering
    \includegraphics[width=0.92\textwidth]{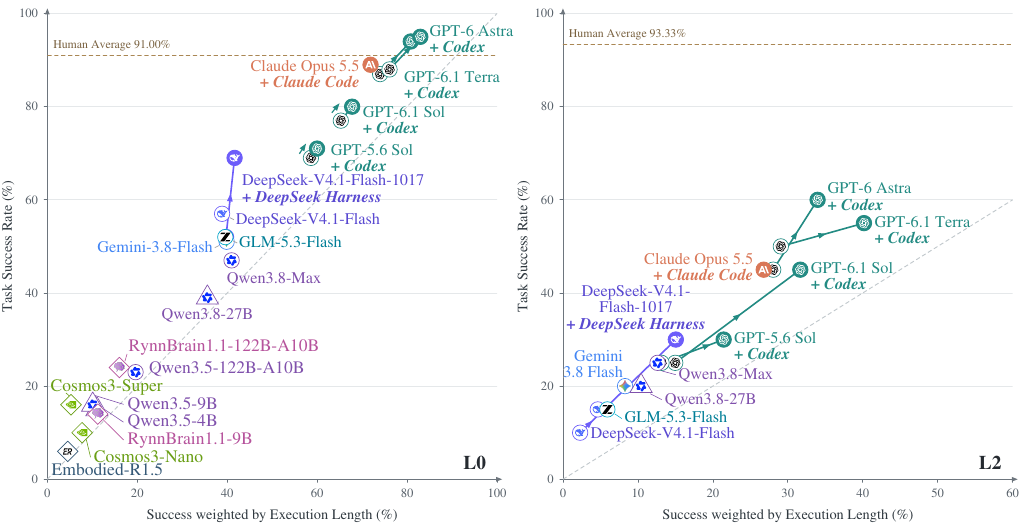}%
    \caption{\textbf{Task Success Rate (SR) vs.\ SEL on L0 and L2.} Arrows connect matched Common and native configurations. The brown horizontal dashed line marks mean human SR, and the light-gray dashed diagonal marks $\mathrm{SEL}=\mathrm{SR}$ (all solved tasks finish within $H_i$ steps); zero-score L2 systems are omitted.}
    \label{fig:l0-l2-sr-sel}
\end{figure*}

\noindent\textbf{Evaluation Metrics.}
We use Task Success Rate (SR) to measure task completion. For a subset of $N$ tasks, let $S_i\in\{0,1\}$ indicate whether task $i$ succeeds, and let $c=100$ scale scores to percentages:
\begin{equation}
    \mathrm{SR}=\frac{c}{N}\sum_{i=1}^{N}S_i.
\end{equation}
SR does not account for execution cost. Comparing average action steps directly can also be misleading, as agents that fail early may appear more efficient. Even when considering only successful runs, different agents often solve different subsets of tasks. We therefore define Success weighted by Execution Length (SEL), following Success weighted by Path Length (SPL)~\citep{anderson2018evaluation}:
\begin{equation}
    \mathrm{SEL}=\frac{c}{N}\sum_{i=1}^{N}
    S_i\frac{H_i}{\max(H_i,E_i)},
\end{equation}
where $H_i>0$ is the fixed human reference step count for task $i$, shared across all evaluated systems, and $E_i$ is the agent's execution step count. When available, we use the smallest verified step count among eligible successful human runs on that task. Appendix~\ref{app:basic-execution-counting} details reference selection and step counting.

Failed tasks contribute zero, while solved tasks earn credit $1$ when $E_i\leq H_i$ and $H_i/E_i$ otherwise, bounding $0\leq\mathrm{SEL}\leq\mathrm{SR}\leq c$ without rewarding shorter runs and reaching $\mathrm{SEL}=\mathrm{SR}$ when all solved tasks stay within $H_i$.

\subsection{Overall Performance and Capability Profiles}
\label{sec:capability-performance}

Table~\ref{tab:l1_panel_matrix_accuracy} reports SR and SEL for 24 agent configurations. Figure~\ref{fig:l0-l2-sr-sel} plots these two metrics for L0 and L2. On L0, GPT-6 Astra with Codex reaches 95.0\% SR, while the embodied foundation models range from 6.0\% to 24.0\% under the shared interface. However, strong L0 performance does not guarantee strong reasoning: under the Common Harness, GPT-6.1 Terra and GPT-6 Astra reach similar L0 scores at 87.0\% and 88.0\%, yet diverge sharply on L1 Physical Reasoning at 56.7\% vs.\ 86.7\%.

Even within L1, similar averages can mask different capability profiles. Under the Common Harness, GPT-5.6 Sol and DeepSeek-V4.1-Flash achieve nearly identical average success rates across the four subsets at 42.5\% and 43.3\%. Yet their strengths differ: GPT-5.6 Sol leads on Active Information Acquisition at 70.0\% vs.\ 63.3\%, whereas DeepSeek-V4.1-Flash leads on Verification and Recovery at 40.0\% vs.\ 26.7\%. GPT-6 Astra with Codex exceeds Human (Avg.) on L0 (95.0\% vs.\ 91.0\%) and matches it across the four L1 subsets at 85.0\%.

On L2, GPT-6 Astra with Codex completes 12 of 20 tasks (60.0\%), and GPT-6.1 Terra with Codex completes 11 (55.0\%). Eighteen of the 24 configurations solve at most six tasks. On the same 20 tasks, Human (Avg.) reaches 93.3\%, 33.3 percentage points above the leading agent configuration. In the calculator handoff task, a Codex--Terra run switched off the original calculator while the backup was off; both calculators were off at the end, and the run failed the process check (Appendix~\ref{app:l2-current-condition-example}).

Comparing SR with SEL also shifts top rankings on L2: GPT-6 Astra with Codex leads in SR at 60.0\% vs.\ 55.0\%, whereas GPT-6.1 Terra with Codex leads in SEL at 40.16\%, compared with 33.98\% for GPT-6 Astra with Codex in Figure~\ref{fig:l0-l2-sr-sel}. On the 10 L2 tasks both systems solved, Terra with Codex averaged 51.5 basic execution steps, compared with 91.5 for Astra with Codex. Across three medium-effort runs of GPT-6.1 Terra with Codex on 210 tasks, overall SR stays tightly clustered (76.67\%, 77.14\%, and 75.71\%), with 9/20 on L2 in an initial run and identical 11/20 pass/fail outcomes across the two subsequent runs (Appendix~\ref{app:terra-supplementary-evaluations}).

Beyond backbone differences, the agent harness itself substantially affects both overall performance and capability balance, as shown in Figure~\ref{fig:l0-l2-sr-sel} and Table~\ref{tab:l1_panel_matrix_accuracy}. On the same 20 L2 tasks, each of the four paired GPT backbones completes one to four more tasks and achieves higher SEL with Codex than with the Common Harness, with GPT-6.1 Sol rising from 5 to 9 completed tasks. On L1, however, switching harnesses shifts a backbone's capability profile rather than raising every capability uniformly: with Codex, Memory rises across all four paired models (e.g., from 46.7\% to 80.0\% for GPT-6.1 Sol and from 66.7\% to 90.0\% for GPT-6 Astra), whereas Physical Reasoning shows no consistent gain, rising on GPT-6.1 Terra (56.7\% to 66.7\%) and GPT-5.6 Sol (30.0\% to 33.3\%) while falling on GPT-6.1 Sol (43.3\% to 33.3\%) and GPT-6 Astra (86.7\% to 76.7\%). Appendix~\ref{app:paired-harness-comparisons} reports additional backbone-matched results.

We evaluate five representative configurations on four physical tabletop manipulation tasks (container completion, memory-guided placement, lid matching, and appearance-based placement) using a robotic arm under a separate execution setup. Across three trials per task, the physical outcomes align with the relative ordering in simulation: GPT-6 Astra with Codex completes all trials across all four tasks (100.0\%), followed by GPT-6 Astra (66.7\%--100.0\%), GPT-5.6 Sol (66.7\%), Gemini-3.8-Flash (33.3\%--100.0\%), and Qwen3.8-Max (33.3\%--66.7\%). Appendix~\ref{app:real-robot} details the execution setting, full results, and trajectories.

\begin{figure}[!b]
    \centering
    \includegraphics[width=0.92\columnwidth,pagebox=cropbox]{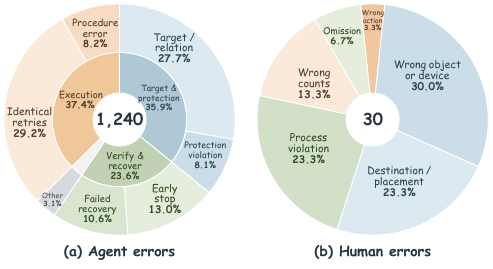}
    \caption{\textbf{Agent and human error types.} Percentages are computed separately within the agent and human samples.}
    \label{fig:failure_analysis}
\end{figure}

\subsection{Behavioral Findings and Failure Analysis}
\label{sec:failure-analysis}

\noindent\textbf{Finding 1: Agent failures are dominated by feedback-insensitive retries and missing post-action verification.}
Figure~\ref{fig:failure_analysis} compares 1,240 audited failed agent runs with an identified primary behavior error (one label per run) against 30 human failure episodes, with cohort details and examples in Appendix~\ref{app:behavioral-evidence}. Execution and verification categories together account for 61.0\% of agent errors: execution accounts for 37.4\%, led by 29.2\% identical retries, while verification and recovery add 23.6\% via 13.0\% early stops and 10.6\% failed recoveries. Among the 30 audited human failures in Figure~\ref{fig:failure_analysis}, none involve identical retries; errors concentrate in 53.3\% object or placement confusion, 23.3\% process violations, 13.3\% wrong counts, and 6.7\% omissions. Thus, interactive failures arise less from misunderstanding task goals than from \textbf{failing to condition subsequent movement and viewpoint choices on blocked receipts and updated RGB views}, alongside \textbf{missing closed-loop visual verification before advancing or calling \texttt{done}}. After a blocked call, agents should adjust pose or viewpoint from receipts and new views, then verify action outcomes.

\noindent\textbf{Finding 2: Native harnesses aid loop recovery and visual retention, but remain bounded by underlying model capabilities.}
Within a 529-run paired subset of these audited failures across ten configurations, native harnesses cut errors by 21\% from 296 to 233, led by a 45\% drop in identical retries after blocked calls from 42 to 23. Retaining visual history beyond the Common Harness's six-frame cap (five prior rounds plus the current view) helps agents adjust strategy after blocked feedback and aligns with the L1 Memory gains in Table~\ref{tab:l1_panel_matrix_accuracy}. Yet outcomes governed by the backbone model's spatial grounding, action-rule tracking, and completion judgment remain constrained, without consistent gains in Physical Reasoning. Correspondingly, target or placement errors still lead native failures at 34.8\%, early stops stay at 14.6\%, and ordering, omission, or count errors fall by only two cases from 26 to 24. Thus, \textbf{agent harnesses strengthen loop recovery and history retention, but cannot overcome core model bottlenecks in grounding, rule tracking, and verification}.

\noindent\textbf{Finding 3: Spatial competence in embodied foundation models does not directly transfer to closed-loop execution.}
Although embodied foundation models target spatial perception and grounding, all five reach only 6.0\% to 24.0\% on L0 and 0.0\% on L2 under RoboDeliberator's shared interface. Across 300 stratified failure episodes, errors concentrate in navigation recovery at 32.3\%, entity selection at 31.3\%, action preconditions and feedback at 12.7\%, and procedural constraints at 11.0\%. Larger models largely overcome stuck navigation, with navigation failures dropping from 70.8\% in Cosmos3-Nano to 12.2\% in Cosmos3-Super and from 26.2\% in RynnBrain1.1-9B to 3.1\% in RynnBrain1.1-122B-A10B. Yet L2 remains at 0.0\% as errors shift to entity selection at 46.3\% and 44.6\%, alongside persistent precondition and rule failures. Thus, \textbf{spatial perception alone does not ensure reliable interactive target selection, feedback recovery, and cross-step rule compliance}.

\section{Conclusion}
\label{sec:conclusion}

We introduced \textbf{RoboDeliberator}, a 240-task benchmark for humanoid agents that pairs basic and capability-focused testing across L0 and L1 with coordinated multi-step evaluation in L2. Evaluating 24 agent configurations alongside human baselines shows that L1 uncovers distinct profiles across all four capabilities while revealing a clear gap between spatial competence in embodied models and closed-loop execution. On the same 20 L2 tasks, the leading agent configuration trails the human average by 33.3 percentage points. Trajectory analysis motivates improvements in feedback-conditioned recovery, persistent state tracking, and post-action verification to support reliable embodied deliberation.

\subsection*{LLM Usage Statement}
We used ChatGPT solely for language polishing and improving clarity during manuscript preparation. The authors take full responsibility for the scientific content and final text of the paper.



{\fontsize{9}{10.2}\selectfont
\setlength{\bibsep}{0.5pt plus 0.5pt}
\bibliographystyle{ieeenat_fullname}
\bibliography{iclr2027_conference}
}

\clearpage
\onecolumn
\setcounter{figure}{0}
\setcounter{table}{0}
\renewcommand{\theHfigure}{appendix.\arabic{figure}}
\renewcommand{\theHtable}{appendix.\arabic{table}}
\renewcommand{\thefigure}{S\arabic{figure}}
\renewcommand{\thetable}{S\arabic{table}}
\raggedbottom
\appendix
\raggedbottom
\makeatletter
\setlength{\@fptop}{0pt}
\setlength{\@fpsep}{12pt}
\setlength{\@fpbot}{0pt plus 1fil}
\makeatother
\section*{Supplementary Material}

\section*{Appendix Outline}

The appendix describes task construction (A), the grounded interaction interface (B),
evaluation harnesses and accounting (C), quantitative summaries (D),
selected simulation episode traces (E), and real-robot task cases (F).

\vspace{0.4em}

\begingroup
\small
\setlength{\parindent}{0pt}
\setlength{\parskip}{2pt}

\newcommand{\AppendixOutlineEntry}[2]{%
    \noindent
    \hyperref[#1]{%
        \textbf{\ref*{#1}\hspace{0.7em}#2}%
    }%
    \dotfill
    \hyperref[#1]{\pageref*{#1}}%
    \par
}

\newcommand{\AppendixOutlineSubentry}[2]{%
    \noindent
    \hspace*{1.5em}%
    \hyperref[#1]{%
        \ref*{#1}\hspace{0.7em}#2%
    }%
    \dotfill
    \hyperref[#1]{\pageref*{#1}}%
    \par
}

\AppendixOutlineEntry
    {app:benchmark-details}
    {Benchmark Construction and Validation Details}

\AppendixOutlineSubentry
    {app:controlled-variants}
    {Controlled Capability Demands}

\AppendixOutlineSubentry
    {app:integration-levels}
    {Capability Integration Across Levels}

\AppendixOutlineSubentry
    {app:task-validation-details}
    {Task Validation and Benchmark Composition}

\vspace{0.35em}

\AppendixOutlineEntry
    {app:action-interface}
    {Grounded Interaction Interface and Execution Semantics}

\AppendixOutlineSubentry
    {app:shared-interface}
    {Public Observation and Interaction Boundary}

\AppendixOutlineSubentry
    {app:model-facing-action-protocol}
    {Mid-Level Action Interface}

\AppendixOutlineSubentry
    {app:navigation-viewpoint}
    {Navigation and Viewpoint Control}

\AppendixOutlineSubentry
    {app:visual-target-selection}
    {Temporary Visual References and Object Selection}

\AppendixOutlineSubentry
    {app:placement-semantics}
    {Placement Actions and Preconditions}

\AppendixOutlineSubentry
    {app:public-outcomes}
    {Public Execution Receipts and State-Change Actions}

\AppendixOutlineSubentry
    {app:episode-control}
    {Episode Control and Verification}

\vspace{0.35em}

\AppendixOutlineEntry
    {app:evaluation-harness}
    {Evaluation Harnesses and Reproducibility}

\AppendixOutlineSubentry
    {app:evaluation-settings}
    {Evaluation Settings and Shared Contract}

\AppendixOutlineSubentry
    {app:common-harness}
    {Common Harness}

\AppendixOutlineSubentry
    {app:native-harnesses}
    {Native Agent Harnesses}

\AppendixOutlineSubentry
    {app:frozen-configurations}
    {Reported System Configurations}

\AppendixOutlineSubentry
    {app:human-evaluation}
    {Human Evaluation Protocol}

\AppendixOutlineSubentry
    {app:action-budgets}
    {Task-Specific Action Budgets}

\AppendixOutlineSubentry
    {app:decision-accounting}
    {Decision Accounting and Protocol Handling}

\AppendixOutlineSubentry
    {app:basic-execution-counting}
    {Basic Execution Costs and Human References}

\vspace{0.35em}

\AppendixOutlineEntry
    {app:additional-results}
    {Additional Quantitative Results}

\AppendixOutlineSubentry
    {app:paired-harness-comparisons}
    {Backbone-Matched Harness Comparisons}

\AppendixOutlineSubentry
    {app:successful-basic-steps}
    {Basic Execution Steps on Successful Tasks}

\AppendixOutlineSubentry
    {app:execution-efficiency}
    {Action-Decision Counts}

\AppendixOutlineSubentry
    {app:independent-supplementary-reruns}
    {Aggregation and Reporting Notes}

\AppendixOutlineSubentry
    {app:terra-supplementary-evaluations}
    {Execution Costs Across Terra + Codex Runs}

\vspace{0.35em}

\AppendixOutlineEntry
    {app:episode-trajectories}
    {Qualitative Episode Examples}

\AppendixOutlineSubentry
    {app:basic-examples}
    {L0 Basic Interaction Examples}

\AppendixOutlineSubentry
    {app:focused-examples}
    {L1 Capability-Focused Examples}

\AppendixOutlineSubentry
    {app:l2-current-condition-example}
    {L2 Memory and Verification Example}

\AppendixOutlineSubentry
    {app:behavioral-evidence}
    {Failure Analysis and Trajectory Examples}

\vspace{0.35em}

\AppendixOutlineEntry
    {app:real-robot}
    {Real-Robot Task Cases}

\AppendixOutlineSubentry
    {app:real-robot-tasks}
    {Tasks and Execution Setting}

\AppendixOutlineSubentry
    {app:representative-l1-instances}
    {Reported Task Outcomes}

\AppendixOutlineSubentry
    {app:container-trajectories}
    {Real-Robot Trajectories and Failure Cases}

\endgroup

\clearpage
\section{Benchmark Construction and Validation Details}
\label{app:benchmark-details}

This appendix details the task design, level organization, validation pipeline, and
composition of RoboDeliberator. Rather than assigning capability labels post hoc,
we construct each task directly from an executable BEHAVIOR-1K task configuration
with a specified scene, natural-language instruction, shared mid-level action
interface, and canonical goal and verifier contract. Task configurations combine
adapted BEHAVIOR-1K setups with newly authored specifications, binding task roles
to native scene furniture and objects instantiated from the asset library.

\subsection{Controlled Capability Demands}
\label{app:controlled-variants}

Each L1 subset emphasizes one primary cognitive demand within the shared execution
setting, ordered below as in Table~\ref{tab:l1_panel_matrix_accuracy} and
Table~\ref{tab:benchmark-composition}. For instance, in the bedroom magazine task,
an L0 task discloses the magazine's position on the right side of the desk,
whereas the corresponding L1-A task withholds that location so the agent must
search and distinguish it from distractors.

\paragraph{Active Information Acquisition (A).}
An A task withholds decision-critical evidence from the initial observation,
requiring the agent to move, reorient its view, or inspect candidates before
committing to an object choice. Across the 30 tasks, this demand spans three
patterns: (i)~searching beyond the initial field of view or inside containers;
(ii)~performing close-range attribute comparison across closely related candidates
(such as selecting the wider milk carton or longer tongs while leaving distractors
undisturbed); and (iii)~inspecting initial device states or spatial associations
to determine the required target action (such as matching or inverting a power
state or identifying which container holds a cue item). In the representative
magazine-transfer trace (Figure~\ref{fig:app-l1a-active-information-acquisition}),
the target magazine is initially out of sight, so the agent must search the
reading-area desk and distinguish it from distractors before moving it to the
coffee table.

\paragraph{Memory (M).}
An M task makes later decisions depend on earlier observations or actions whose
distinguishing cues are no longer visible in the current scene. Across the 30
tasks, this demand spans three patterns: (i)~tracking object origin or identity
across intervening moves; (ii)~retaining initial door or device states across
intermediate operations before restoring or inverting them; and (iii)~tracking
self-action history, completion order, and prerequisite handoff rules (such as
identifying which door was cycled second, returning the earliest-placed item, or
keeping an initially active device on while toggling a backup). In the
representative milk-carton trace (Figure~\ref{fig:app-l1m-memory}), intermediate
moves bring both cartons onto the counter, so the required transfer order depends
on recalling each carton's origin (see Appendix~\ref{app:evaluation-harness} for
how each harness retains or retrieves public episode history).

\paragraph{Verification and Recovery (V).}
A V task introduces a controlled discrepancy between an action's expected outcome
and the resulting world state through a predefined post-action reset after the
backend returns a \texttt{completed} receipt, forcing the agent to inspect updated
RGB observations rather than rely on receipts alone. Across the 30 tasks, this
demand spans three patterns: (i)~single-object resets following door articulation,
placement, or device toggling; (ii)~multi-device verification where each appliance
or device must be checked rather than assumed satisfied; and (iii)~container- or
cabinet-access recovery where prerequisite door and placement states must both be
verified and restored. In the representative microwave trace
(Figure~\ref{fig:app-l1v-verification-recovery}), a post-action reset reopens the
door after the first closing action succeeds, requiring visual inspection and a
second closing action to satisfy the goal.

\paragraph{Physical Reasoning (P).}
A P task imposes geometric and physical feasibility constraints---including
reachability, containment fit, support stability, clearance, articulation, and
placement order---on task-level action choices under the shared Symbolic execution
profile (Appendix~\ref{app:shared-interface}). Across the 30 tasks (combining the
PA, PI inside-placement, and PO on-top-placement partitions evaluated together as
Physical Reasoning), this demand spans three patterns: (i)~multi-object stacking
and nesting into one stable pile, optionally under top, bottom, relative-order, or
exclusion constraints; (ii)~stabilizing or adjusting a tilted or raised support
before placing a target object stably onto it; and (iii)~selecting the physically
viable container or support between competing candidates. In the representative
soap-dispenser trace (Figure~\ref{fig:app-l1p-physical-reasoning}), the agent must
identify and use a physically viable support before completing the placement.

\subsection{Capability Integration Across Levels}
\label{app:integration-levels}

RoboDeliberator organizes its 240 tasks into three levels with distinct diagnostic
roles.

\paragraph{L0: Basic Interaction (100 tasks).}
L0 establishes the execution baseline under the shared grounded interaction
interface, evaluating closed-loop navigation, viewpoint control, target selection,
and basic manipulation without an added cognitive obstacle
(Figures~\ref{fig:app-l0-close-microwave}--\ref{fig:app-l0-place-soap-on-dish}).

\paragraph{L1: Capability-Focused Tasks (120 tasks).}
Each L1 subset targets one primary cognitive demand from A, M, V, or P
(Appendix~\ref{app:controlled-variants};
Figures~\ref{fig:app-l1a-active-information-acquisition}--\ref{fig:app-l1v-verification-recovery})
while retaining the basic perception, navigation, and manipulation requirements of
L0, separating capability-specific weaknesses that aggregate scores can hide.

\paragraph{L2: Structured Multi-Capability Tasks (20 tasks).}
Rather than concatenating independent subtasks, L2 couples two or three capability
demands within a single episode so that earlier observations, physical choices, or
state transitions govern later feasibility and verification. Across the 20 tasks,
these cross-step couplings span four recurring patterns: (i)~locating a target
workspace, temporarily staging an item, and preserving origin relationships for
later placement; (ii)~tracking initial object or device states under process
preservation and post-reset recovery (such as emptying and restoring stationery
trays, keeping an initially closed microwave door untouched while closing others,
or the M+V calculator handoff in Appendix~\ref{app:l2-current-condition-example});
(iii)~selecting a physically viable container or support and maintaining or
restoring valid placement under subsequent constraints or resets; and
(iv)~tracking exact multi-device toggle cycles under interleaving rules. Because
L1 and L2 comprise distinct task sets, L2 scores serve alongside L0 and L1 as a
complementary measure of multi-capability coordination rather than a direct
matched-task comparison.

\subsection{Task Validation and Benchmark Composition}
\label{app:task-validation-details}
\label{app:benchmark-composition-details}

Every task in RoboDeliberator passes a two-stage validation pipeline before
inclusion: automated execution-based oracle validation followed by manual quality
review.

\paragraph{Stage 1: Execution-Based Oracle Validation.}
Candidate tasks whose goals are already satisfied at initialization are discarded.
Each remaining candidate is executed from its frozen initial state by a privileged
oracle restricted strictly to the same 20 mid-level actions used by evaluated
agents; privileged simulator state is used only to guide oracle decisions and is
never exposed to evaluated agents. Given the target goal and current simulator
state, the oracle compiles an action-dependency graph encoding access
prerequisites, ordering constraints, and goal-preservation rules. After each
operation, it queries the canonical verifier, recompiling the remaining plan when
a postcondition remains unmet and applying bounded recovery across alternative
candidates or independent subtasks when safe continuation is possible. A task
passes Stage~1 only when the oracle completes it and the canonical verifier
confirms both the terminal goal and all process- or history-dependent contracts.

\paragraph{Stage 2: Manual Quality Review and Validation Scope.}
Oracle-validated candidates then undergo manual review of their instructions,
scene layouts, and rollouts to remove ambiguous phrasing, physically unnatural
setups, navigation-dominated overhead, and obvious capability shortcuts. For L2,
the review additionally verifies that information or state changes from one
capability demand genuinely constrain subsequent decisions tied to another.
Together, oracle validation confirms executability under the action and verifier
contracts, manual review screens task quality and shortcuts, and the human
evaluation (Table~\ref{tab:l1_panel_matrix_accuracy})---reaching 100.0\% Best-of-3
success across L0 and all four L1 subsets and 95.0\% on L2 under the identical
public interface---further confirms solvability from public observations.

\paragraph{Benchmark Composition.}
This pipeline yields 240 validated tasks across 23 BEHAVIOR-1K scenes spanning
residential and public indoor--outdoor settings, including single- and multi-floor
homes, yards, school laboratories, hotel suites and gyms, offices, restaurants,
and convenience stores. As summarized in Table~\ref{tab:benchmark-composition},
the benchmark comprises 100 L0 basic-interaction tasks, 120 L1 capability-focused
tasks (30 each for A, M, V, and P), and 20 L2 structured multi-capability tasks.
The shared interaction interface, evaluation harnesses and budgets, and
qualitative episode traces are detailed in Appendices~\ref{app:action-interface},
\ref{app:evaluation-harness}, and \ref{app:episode-trajectories}, respectively.

\begin{table}[!htbp]
\centering
\caption{\textbf{Composition of the 240-task RoboDeliberator benchmark.}}
\label{tab:benchmark-composition}
\small
\setlength{\tabcolsep}{5pt}
\renewcommand{\arraystretch}{1.15}
\begin{tabularx}{\textwidth}{@{}ll r >{\raggedright\arraybackslash}X l@{}}
\toprule
\textbf{Level} & \textbf{Subset} & \textbf{Tasks} & \textbf{Diagnostic focus and key mechanisms} & \textbf{Example} \\
\midrule
L0 & Basic Interaction & 100 & Closed-loop navigation, viewpoint control, and manipulation baseline & Figs.~\ref{fig:app-l0-close-microwave}--\ref{fig:app-l0-place-soap-on-dish} \\
L1 & Active Information Acquisition (A) & 30 & Out-of-view search, attribute comparison, and state/cue inspection & Fig.~\ref{fig:app-l1a-active-information-acquisition} \\
L1 & Memory (M) & 30 & Origin tracking, initial-state inversion, and action-order/handoff memory & Fig.~\ref{fig:app-l1m-memory} \\
L1 & Verification and Recovery (V) & 30 & Single-object resets, multi-device checks, and container-access recovery & Fig.~\ref{fig:app-l1v-verification-recovery} \\
L1 & Physical Reasoning (P) & 30 & Multi-object stacking/nesting, support stabilization, and fit/support selection & Fig.~\ref{fig:app-l1p-physical-reasoning} \\
L2 & Structured Multi-Capability & 20 & Search--staging, memory--recovery, physical--recovery, and multi-device cycling & App.~\ref{app:l2-current-condition-example} \\
\midrule
\textbf{Total} & \textbf{All subsets} & \textbf{240} & \multicolumn{2}{l}{\textbf{23 scenes across BEHAVIOR-1K}} \\
\bottomrule
\end{tabularx}
\end{table}

\FloatBarrier

\section{Grounded Interaction Interface and Execution Semantics}
\label{app:action-interface}

This appendix specifies the grounded interaction interface, including the public
observation boundary, mid-level action interface, target-selection mechanism,
execution receipts, and termination semantics used throughout RoboDeliberator.

\subsection{Public Observation and Interaction Boundary}
\label{app:shared-interface}

All evaluated systems control the same simulated R1Pro humanoid robot (base
footprint approximately $0.64\,\text{m} \times 0.68\,\text{m}$, with arms and
grippers that may extend beyond the base and are not directly pose-controlled)
through the same grounded interaction interface. Each default observation is a
three-view RGB composite: the head-camera view occupies the large right panel,
with the left-wrist view above the right-wrist view on the left. Only the left
arm manipulates objects; the right-wrist camera supplies observations. Each
harness organizes the public episode history accompanying the current view. The
Common Harness uses the bounded image window and retained public text described
in Appendices~\ref{app:common-visual-context} and~\ref{app:common-text-context};
native harnesses manage their own session context as described in
Appendix~\ref{app:native-contract}.

Environment-side evaluation state is kept separate from the agent-visible
interface. Depth, semantic segmentation, object poses, scene graphs, hidden
verifier predicates, private diagnostic state, future outcomes, and other
privileged simulator state are not exposed to the agent. Historical recall,
when available through an evaluated harness, is restricted to information that
was already made public earlier in the same episode.

Agents request environment changes through the mid-level action interface. For object-directed
interactions, the agent may first request visual candidates and then select a
temporary C-marker from the current observation. Marker labels are local to the
corresponding observation and selection stage and cannot be used as persistent
object identifiers (Appendix~\ref{app:visual-target-selection}).

\paragraph{Execution profile.}
The evaluation uses the Symbolic execution profile, which applies kinematic and
state transitions validated by action-specific geometric, reachability, collision,
containment, and support checks without low-level joint physics stepping, thereby
isolating task-level embodied deliberation from motor-control execution.

Actions are executed sequentially. Completion of an individual action does not
imply completion of the task. Final task success is determined only by the
environment-side verifier defined by the frozen task contract.

\subsection{Mid-Level Action Interface}
\label{app:model-facing-action-protocol}

The mid-level action interface provides 20 named actions, grouped in Table~\ref{tab:action20-inventory}.
The protocol examples in Table~\ref{tab:action-protocol} then show how an action
request is formed and how a target-selection stage is completed.

\begin{table}[!htbp]
\centering
\caption{\textbf{Complete mid-level action inventory.} Twenty named interface
primitives across seven functional families.}
\label{tab:action20-inventory}
\footnotesize
\setlength{\tabcolsep}{4pt}
\renewcommand{\arraystretch}{1.15}
\begin{tabularx}{\linewidth}{@{}p{0.20\linewidth}Xr@{}}
\toprule
\textbf{Family} & \textbf{Action names} & \textbf{Count} \\
\midrule
Body translation & \texttt{move\_forward}, \texttt{move\_backward},\newline
\texttt{move\_left}, \texttt{move\_right} & 4 \\
Body rotation & \texttt{turn\_left}, \texttt{turn\_right} & 2 \\
Viewpoint & \texttt{look\_up}, \texttt{look\_down} & 2 \\
Object acquisition & \texttt{pick} & 1 \\
Placement & \texttt{place\_on\_floor}, \texttt{place\_inside},\newline
\texttt{place\_on\_top}, \texttt{place\_next\_to}, \texttt{place\_under} & 5 \\
State changes & \texttt{open}, \texttt{close}, \texttt{toggle\_on}, \texttt{toggle\_off} & 4 \\
Episode control & \texttt{wait}, \texttt{done} & 2 \\
\midrule
\textbf{Total} & & \textbf{20} \\
\bottomrule
\end{tabularx}
\end{table}

The model-facing input, expected output, and public responses are summarized in
Table~\ref{tab:action-protocol}. Examples show the JSON arguments of a single
\texttt{robot\_action} call.

\begin{table}[!htbp]
\centering
\caption{\textbf{Model-facing action protocol.}
Each call specifies one action; target selection proceeds through sequential
calls using the latest observation-bound C-markers.}
\label{tab:action-protocol}
\footnotesize
\setlength{\tabcolsep}{4pt}
\renewcommand{\arraystretch}{1.18}

\begin{tabularx}{\linewidth}{
    @{}
    >{\raggedright\arraybackslash}p{0.23\linewidth}
    >{\raggedright\arraybackslash}X
    @{}
}
\toprule
\textbf{Component} & \textbf{Specification or example} \\
\midrule

Model input &
Task instruction, onboard RGB observations, previous actions,
and public results. \\

Robot action request &
One \texttt{robot\_action} call with JSON arguments.
The model waits for its result before the next robot call; actions are not batched,
and plans or reasoning are not included in the arguments. \\

Translation &
\texttt{\{"action":"move\_forward",}\newline
\texttt{"move\_distance\_m":0.30,}\newline
\texttt{"repeat":2\}} \\

Body rotation &
\texttt{\{"action":"turn\_left",}\newline
\texttt{"turn\_angle\_deg":30\}} \\

Candidate request &
\texttt{\{"action":"pick"\}} \\

Target selection &
\texttt{\{"action":"pick","target":3\}}\newline
Select C3 from the latest same-action selection stage. \\

Staged placement &
\texttt{\{"action":"place\_inside"\}}\newline
Select a container; if another \texttt{selection\_required} response is
returned, select a compartment or region using its new labels. \\

No target required &
\texttt{\{"action":"place\_on\_floor"\}}\newline
or \texttt{\{"action":"wait"\}}. \\

Termination &
\texttt{\{"action":"done"\}}\newline
End the episode; this does not assert verifier success. \\

Public response &
\texttt{selection\_required}, \texttt{completed}, or
\texttt{blocked}, with observations and applicable metadata such as a
blocked category, body-relative motion, and remaining decision budget. \\

\bottomrule
\end{tabularx}

\par\vspace{2pt}
\begin{minipage}{\linewidth}
\footnotesize
\raggedright
\textit{Note.}
An action decision may involve several sequential calls: all marker-selection
stages for the same action count as one decision. The optional
\texttt{target\_description} records the agent's target description for retained text history; only the current C-marker resolves
the target.
\end{minipage}
\end{table}

\subsection{Navigation and Viewpoint Control}
\label{app:navigation-viewpoint}

Translations are expressed in the robot's current body frame, with
\texttt{move\_distance\_m} chosen from $\{0.15,0.30,0.60\}$\,m
(default: $0.15$\,m). Body turns use
\texttt{turn\_angle\_deg}$\in\{10,30\}^{\circ}$ (default: $10^{\circ}$).
The interface decomposes larger commands into $0.15$\,m translation or
$10^{\circ}$ rotation substeps. Public \texttt{body\_odometry} reports measured
forward, leftward, and yaw increments in this local frame. Camera actions step
one pitch level among down, center, and up; a request beyond the available range
is blocked.

\paragraph{Repeated navigation.}
\texttt{repeat}$\in\{1,\ldots,10\}$ repeats a body translation or turn
(default: one), with each constituent substep executed separately. For example,
a $0.30$\,m move with \texttt{repeat=3} requests six $0.15$\,m substeps.
Execution halts immediately if a substep is blocked or triggers termination,
returning measured body-relative motion only for the substeps executed.
The agent cannot intervene within a repeated command; returned steps preserve
their order, and a repeated command counts as one action decision toward the
budget while each executed $0.15$\,m or $10^{\circ}$ substep counts toward basic
execution cost (Appendices~\ref{app:decision-accounting}
and~\ref{app:basic-execution-counting}).

Figures~\ref{fig:app-move-forward}--\ref{fig:app-look-down} illustrate the eight
navigation and viewpoint primitives.

\begin{RoboWeaveInlineFigure}{8pt}
    \centering
    \begin{minipage}[t]{0.485\textwidth}
        \centering
        \includegraphics[width=\linewidth]
        {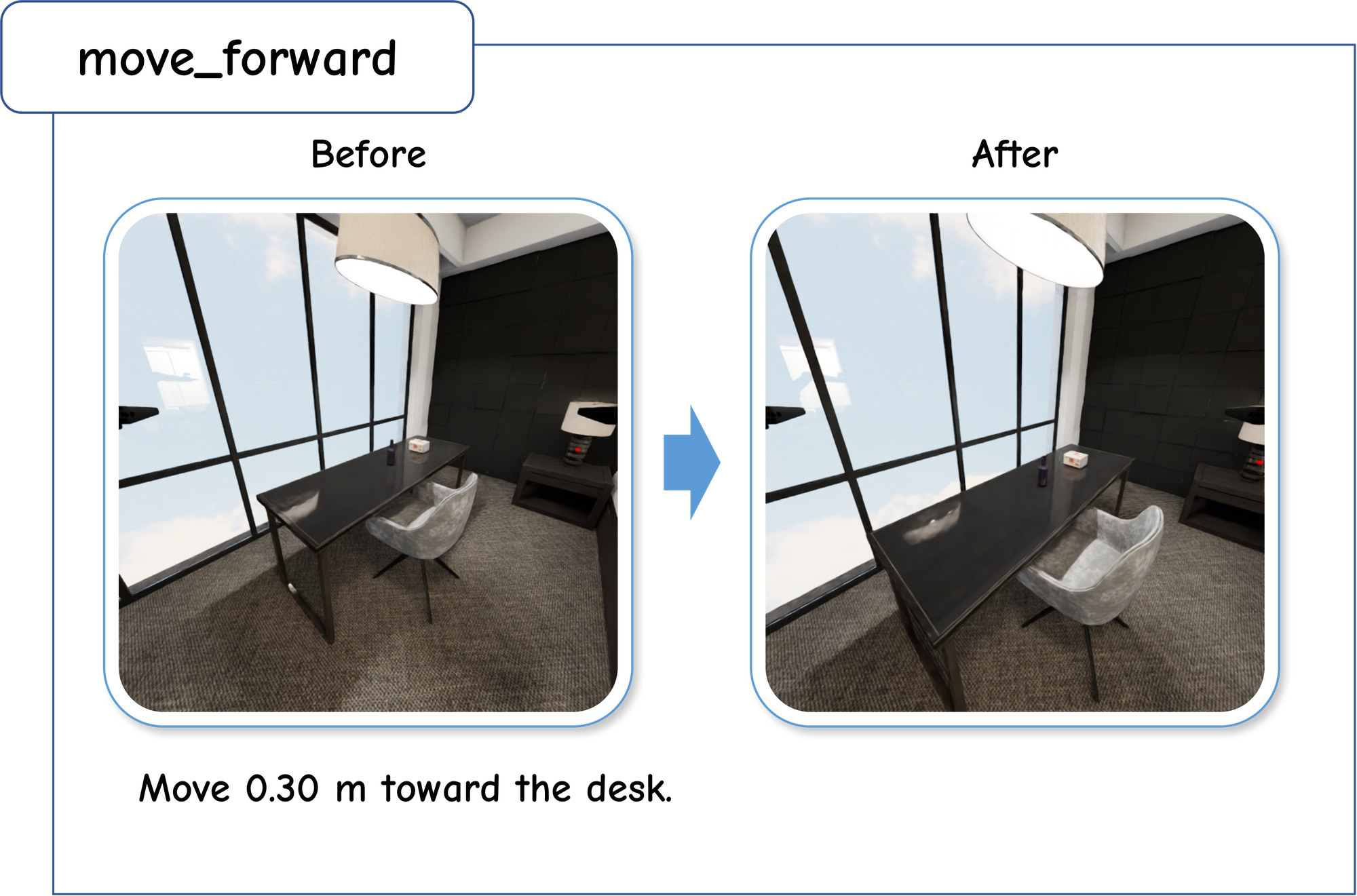}
        \caption{\textbf{Forward Translation.}
        The robot moves 0.30\,m toward the desk.}
        \label{fig:app-move-forward}
    \end{minipage}
    \hfill
    \begin{minipage}[t]{0.485\textwidth}
        \centering
        \includegraphics[width=\linewidth]
        {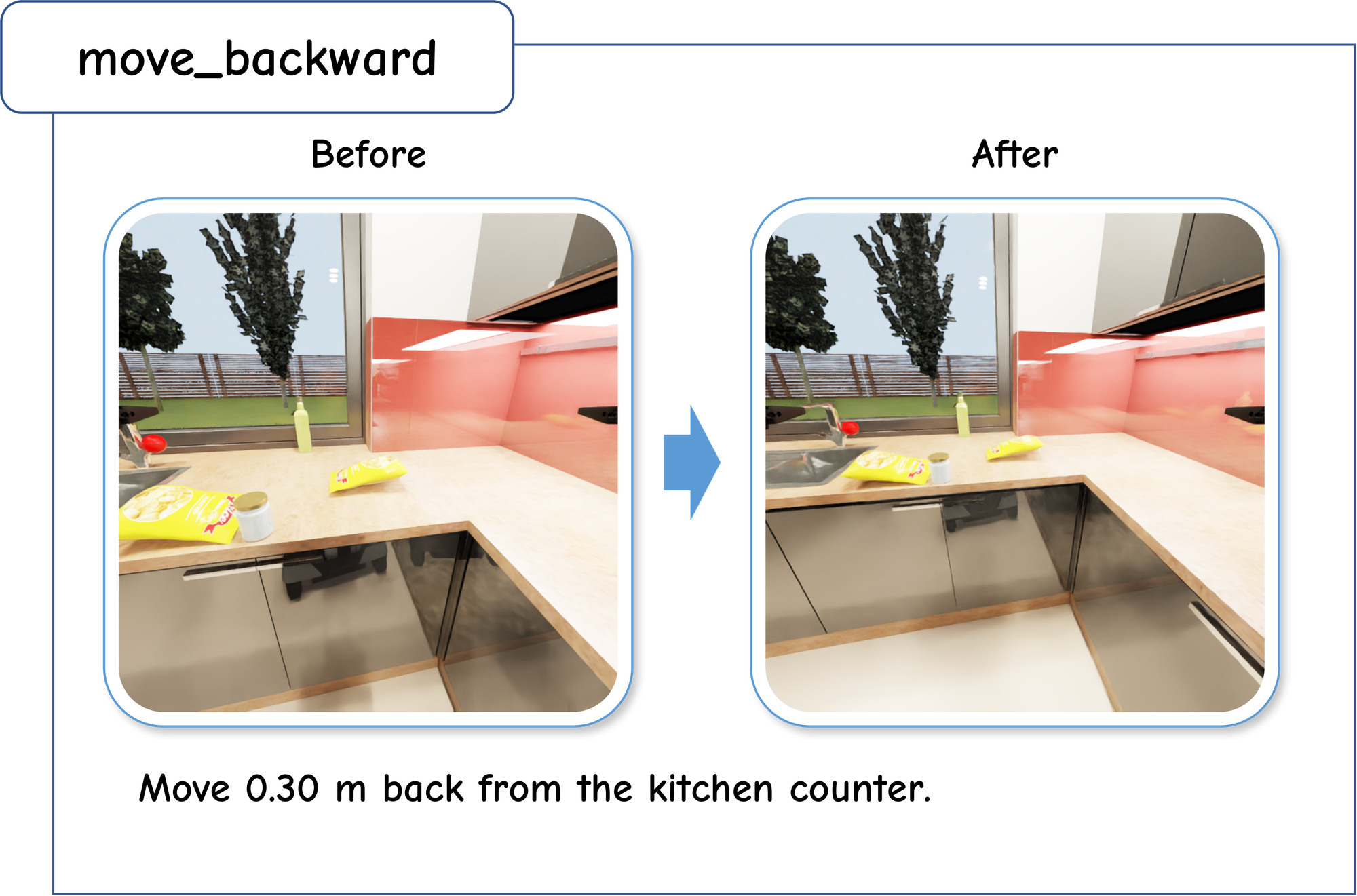}
        \caption{\textbf{Backward Translation.}
        The robot moves 0.30\,m away from the kitchen counter.}
        \label{fig:app-move-backward}
    \end{minipage}
\end{RoboWeaveInlineFigure}

\begin{RoboWeaveInlineFigure}{8pt}
    \centering
    \begin{minipage}[t]{0.485\textwidth}
        \centering
        \includegraphics[width=\linewidth]
        {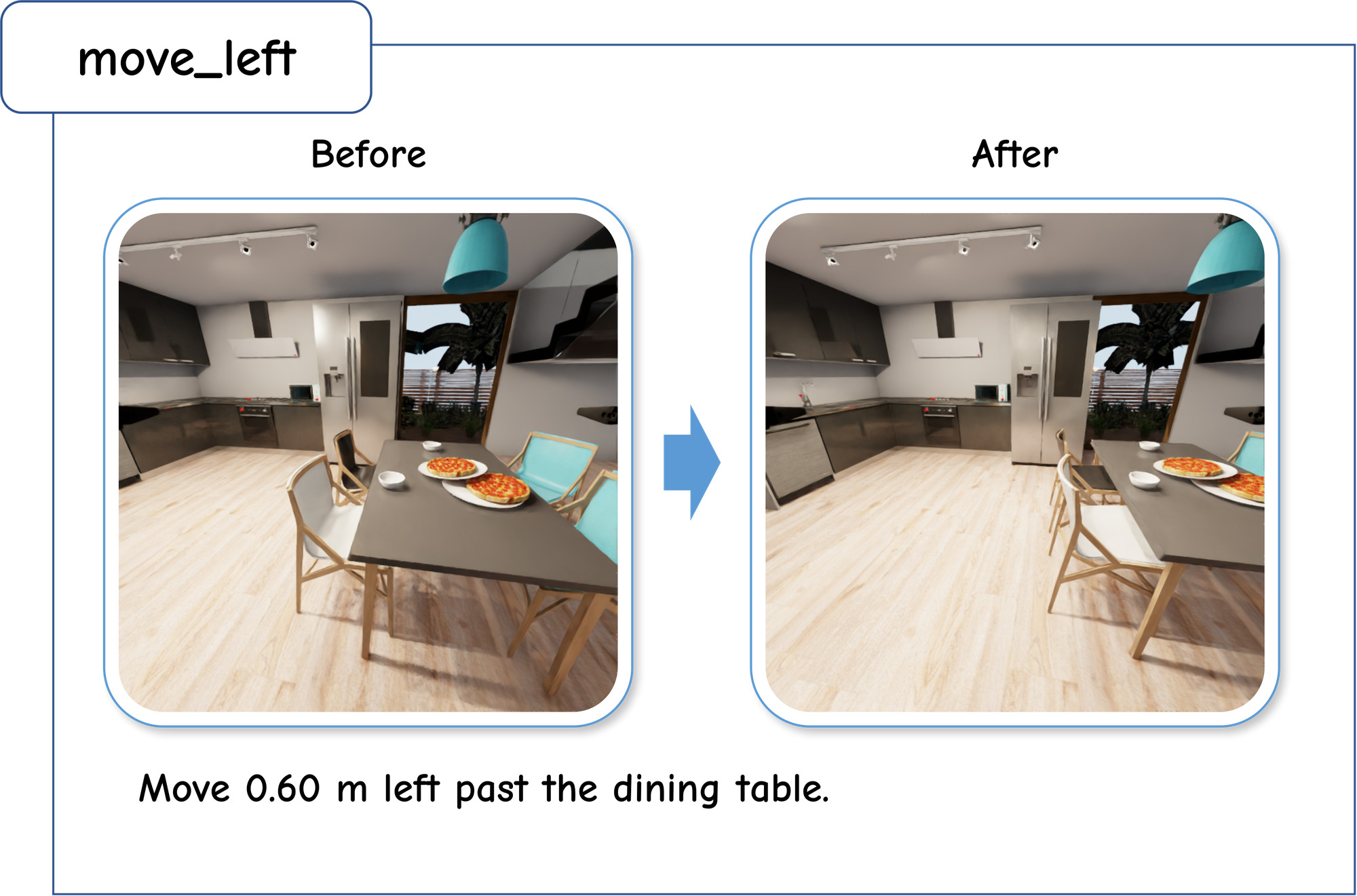}
        \caption{\textbf{Leftward Translation.}
        The robot moves 0.60\,m left past the dining table.}
        \label{fig:app-move-left}
    \end{minipage}
    \hfill
    \begin{minipage}[t]{0.485\textwidth}
        \centering
        \includegraphics[width=\linewidth]
        {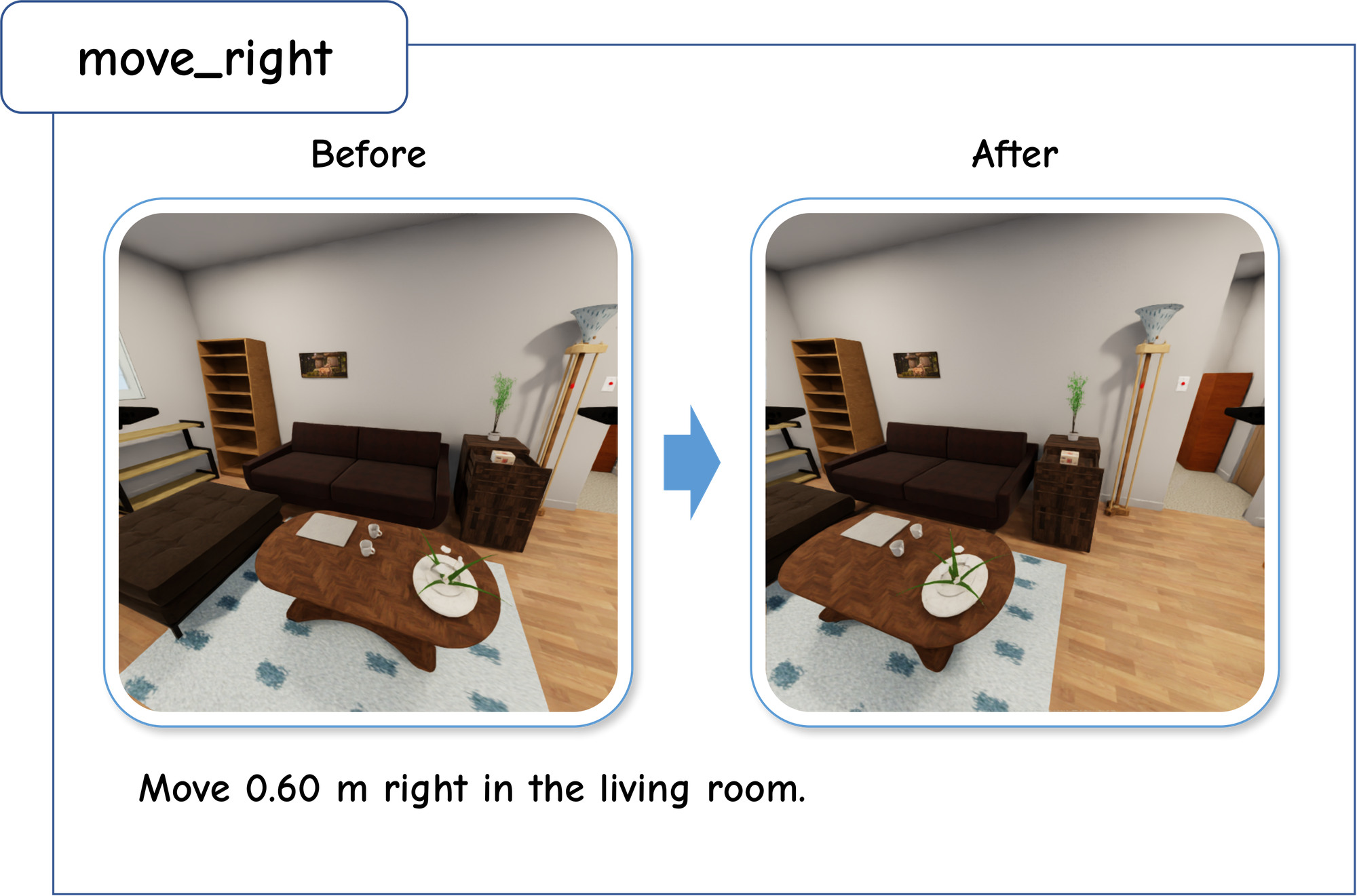}
        \caption{\textbf{Rightward Translation.}
        The robot moves 0.60\,m right in the living room.}
        \label{fig:app-move-right}
    \end{minipage}
\end{RoboWeaveInlineFigure}

\begin{RoboWeaveInlineFigure}{8pt}
    \centering
    \begin{minipage}[t]{0.485\textwidth}
        \centering
        \includegraphics[width=\linewidth]
        {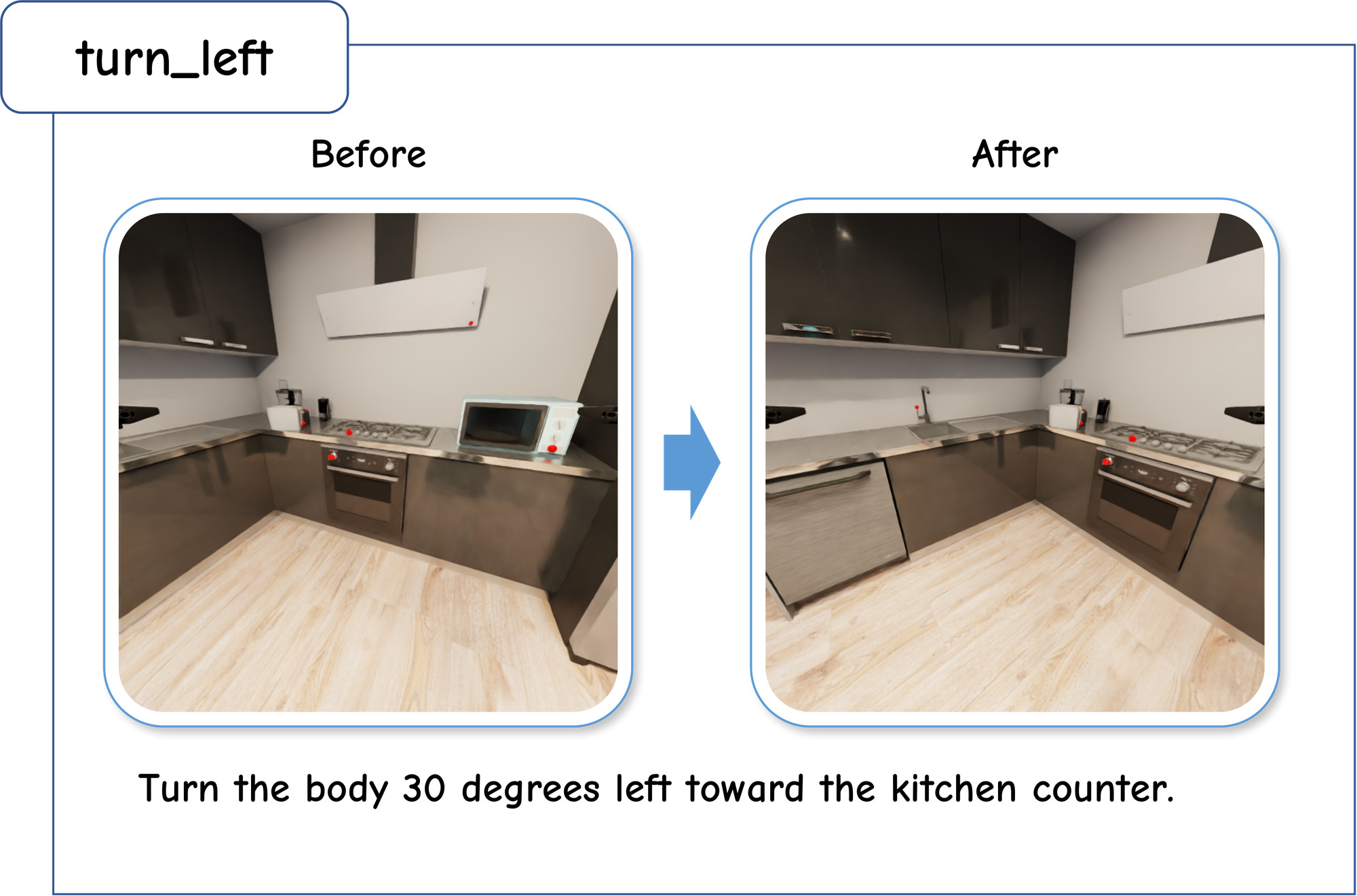}
        \caption{\textbf{Left Body Rotation.}
        The robot turns $30^{\circ}$ left toward the kitchen counter.}
        \label{fig:app-turn-left}
    \end{minipage}
    \hfill
    \begin{minipage}[t]{0.485\textwidth}
        \centering
        \includegraphics[width=\linewidth]
        {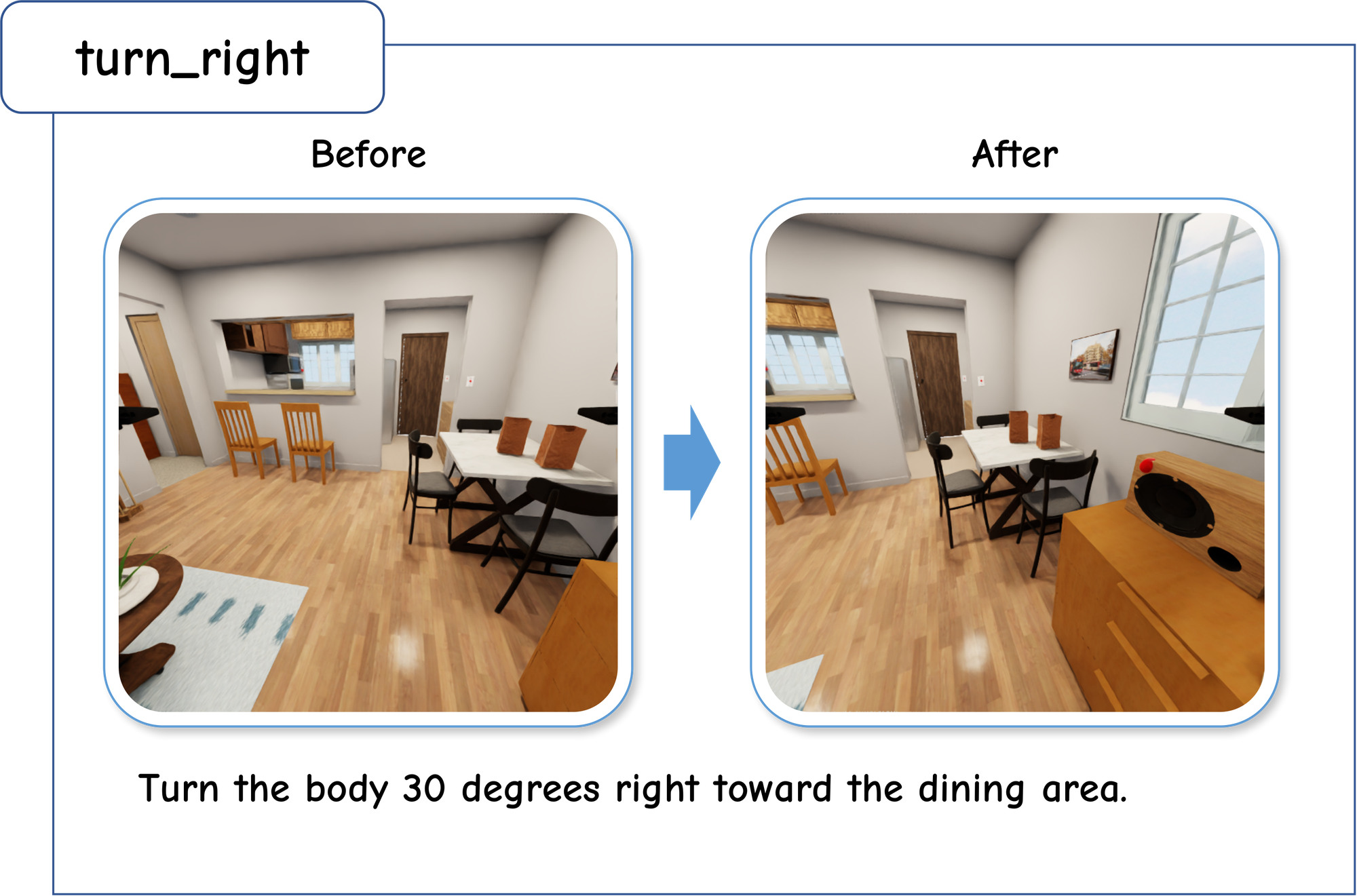}
        \caption{\textbf{Right Body Rotation.}
        The robot turns $30^{\circ}$ right toward the dining area.}
        \label{fig:app-turn-right}
    \end{minipage}
\end{RoboWeaveInlineFigure}

\begin{RoboWeaveInlineFigure}{8pt}
    \centering
    \begin{minipage}[t]{0.485\textwidth}
        \centering
        \includegraphics[width=\linewidth]
        {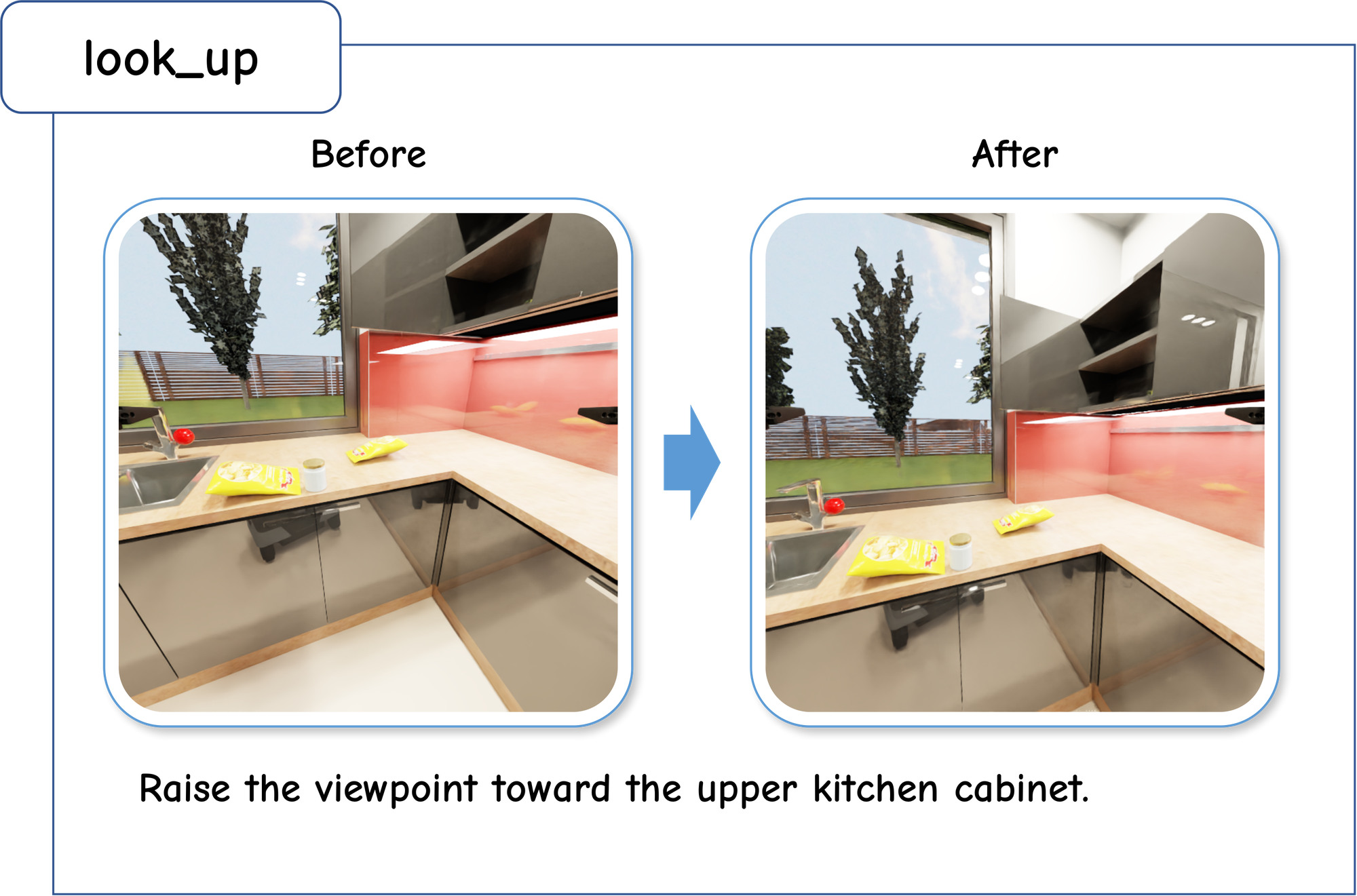}
        \caption{\textbf{Upward Viewpoint Adjustment.}
        The viewpoint is raised toward the upper kitchen cabinet.}
        \label{fig:app-look-up}
    \end{minipage}
    \hfill
    \begin{minipage}[t]{0.485\textwidth}
        \centering
        \includegraphics[width=\linewidth]
        {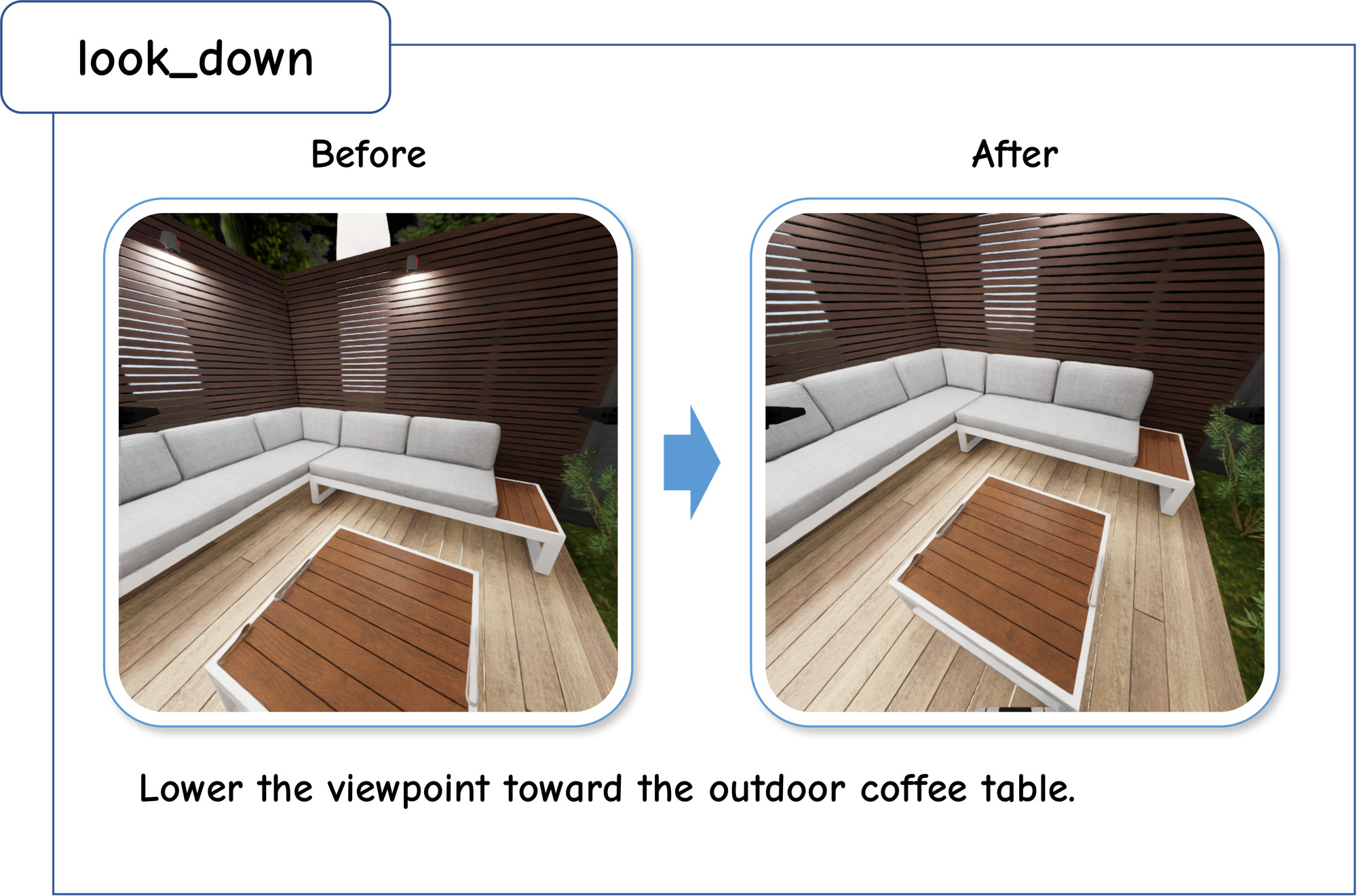}
        \caption{\textbf{Downward Viewpoint Adjustment.}
        The viewpoint is lowered toward the outdoor coffee table.}
        \label{fig:app-look-down}
    \end{minipage}
\end{RoboWeaveInlineFigure}

\subsection{Temporary Visual References and Object Selection}
\label{app:visual-target-selection}

Object-directed actions separate candidate selection from execution. The
agent first omits \texttt{target} to request candidates. A
\texttt{selection\_required} response presents the current C-markers without
executing the requested grasp or placement. The agent then repeats the same
action with an integer target, for example \texttt{target=3} for C3. If a
further selection stage is returned, it chooses again using that stage's new
labels; otherwise it interprets the execution receipt.

Each marker points to an object or region in the current selection view.
Annotation colors do not encode object categories, and labels do not establish
persistent identities or cross-view correspondences. Only \texttt{target}
selects a candidate. The optional \texttt{target\_description} records the
agent's description for retained text history.

The overlay is action-dependent public information. Placement may expose
supports, compartments, or regions
(Appendix~\ref{app:placement-semantics}). Displayed C-markers only indicate
visible candidate regions in the current frame, whereas reachability and
physical feasibility are verified separately during execution.

Any new action without \texttt{target} cancels a pending selection, and
repeating the same action without \texttt{target} restarts selection (see
Appendix~\ref{app:decision-accounting} for decision accounting).
Figure~\ref{fig:app-pick} illustrates this process for \texttt{pick}.

\begin{RoboWeaveInlineFigure}{8pt}
    \centering
    \captionsetup{skip=4pt}
    \includegraphics[width=0.88\textwidth]
    {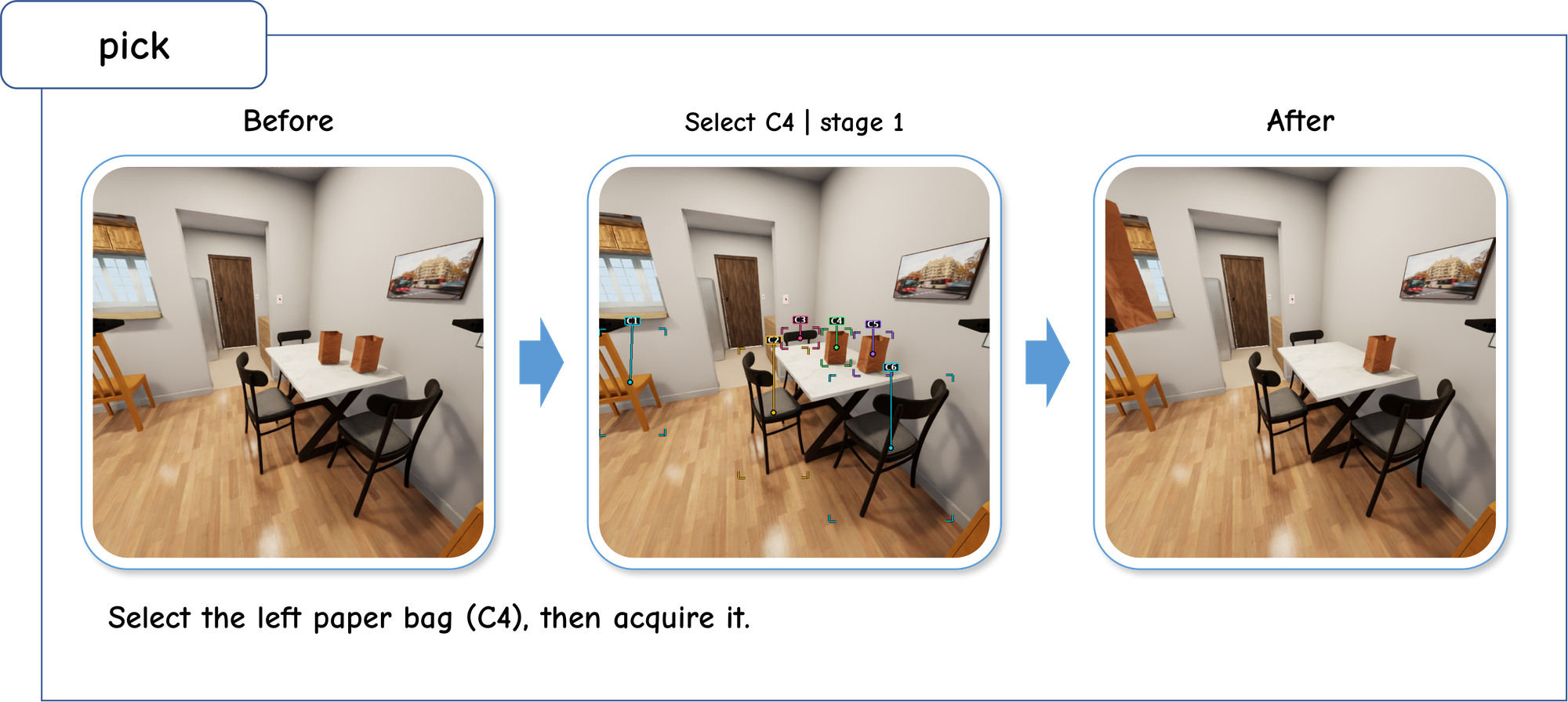}
    \caption{\textbf{Object Acquisition with Target Selection.}
    The agent selects the left paper bag (C4) from the current observation and
    completes the \texttt{pick} action.}
    \label{fig:app-pick}
\end{RoboWeaveInlineFigure}
\subsection{Placement Actions and Preconditions}
\label{app:placement-semantics}

\begin{RoboWeaveInlineFigure}{6pt}
    \begin{minipage}[t]{0.44\linewidth}
        \vspace{0pt}
        \captionsetup{skip=4pt}
        \includegraphics[width=\linewidth]{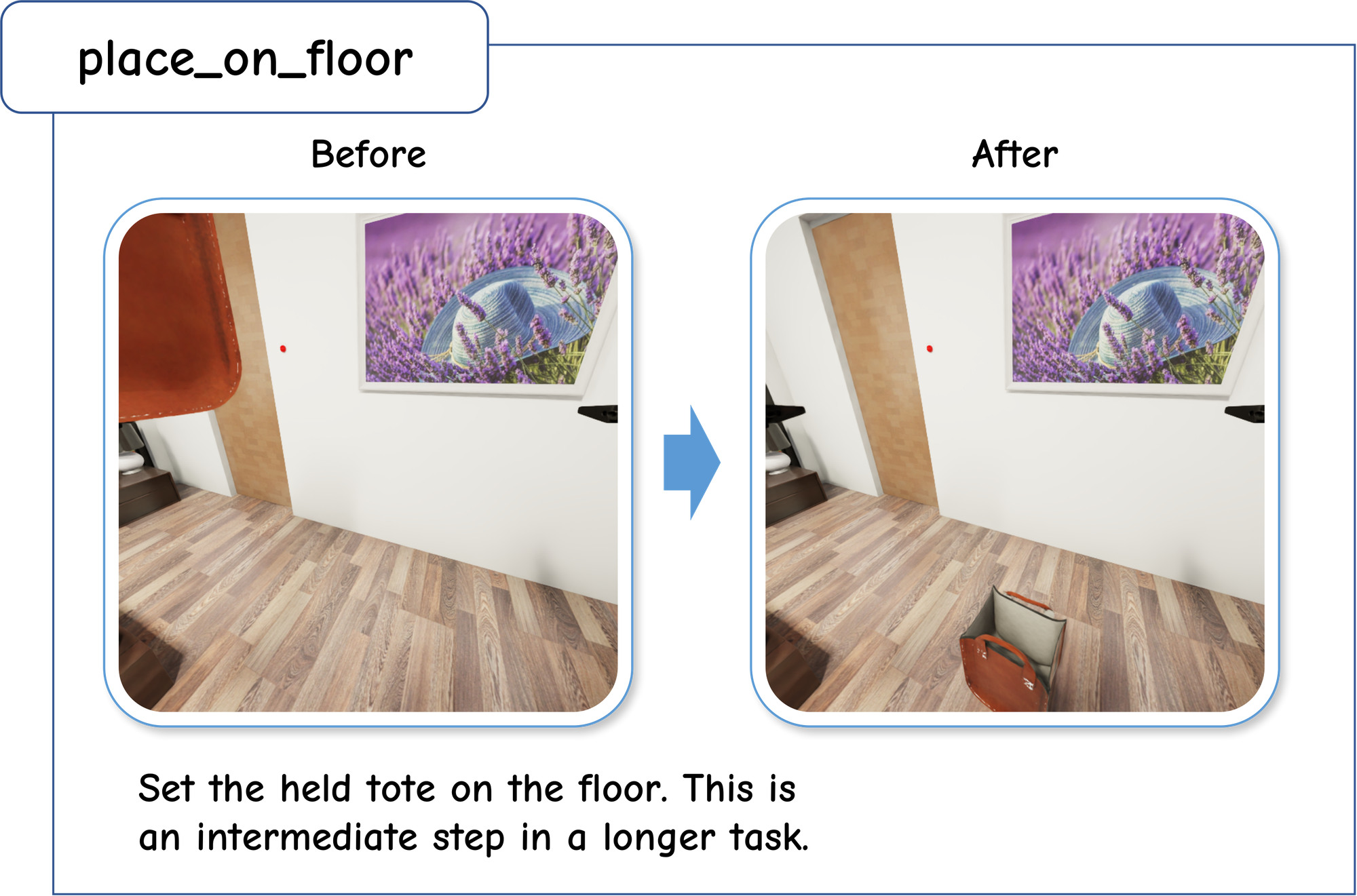}
        \caption{\textbf{Floor Placement.}
        The held tote is placed directly on the floor without a target-selection
        stage.}
        \label{fig:app-place-on-floor}
    \end{minipage}\hfill%
    \begin{minipage}[t]{0.52\linewidth}
        \vspace{0pt}
        \raggedright
        \setlength{\parskip}{5pt}
        \ifdefined\internallinenumbers
            \internallinenumbers\setpagewiselinenumbers
            \rightlinenumbers*
        \fi
        \texttt{place\_on\_top} selects a support and then a surface;
        \texttt{place\_next\_to} selects a reference and then a position.
        \texttt{place\_inside} selects a container and, when requested, a compartment
        or region. \texttt{place\_under} selects the upper reference, whereas
        \texttt{place\_on\_floor} requires no target.

        Placement moves the object already held in the left hand; the selected marker
        specifies its destination or reference, not the object to move. In contrast,
        \texttt{pick}, \texttt{open}, \texttt{close}, and device toggles require an
        empty left hand.

        Figures~\ref{fig:app-place-on-floor}--\ref{fig:app-place-under} illustrate
        the five placement primitives.\par
    \end{minipage}
\end{RoboWeaveInlineFigure}

\begin{RoboWeaveInlineFigure}{8pt}
    \captionsetup{skip=4pt}
    \includegraphics[width=0.94\textwidth]
    {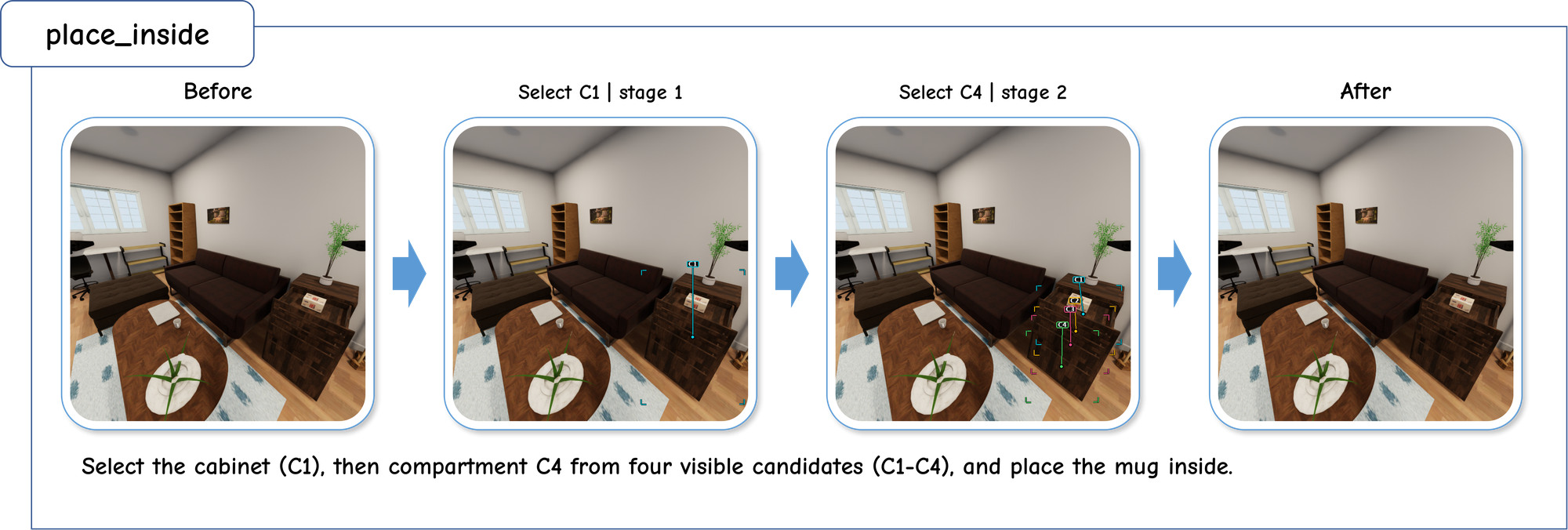}
    \caption{\textbf{Two-Stage Inside Placement.}
    The agent first selects cabinet C1, then compartment C4, and places the held
    mug inside.}
    \label{fig:app-place-inside}
\end{RoboWeaveInlineFigure}

\begin{RoboWeaveInlineFigure}{8pt}
    \captionsetup{skip=4pt}
    \includegraphics[width=0.94\textwidth]
    {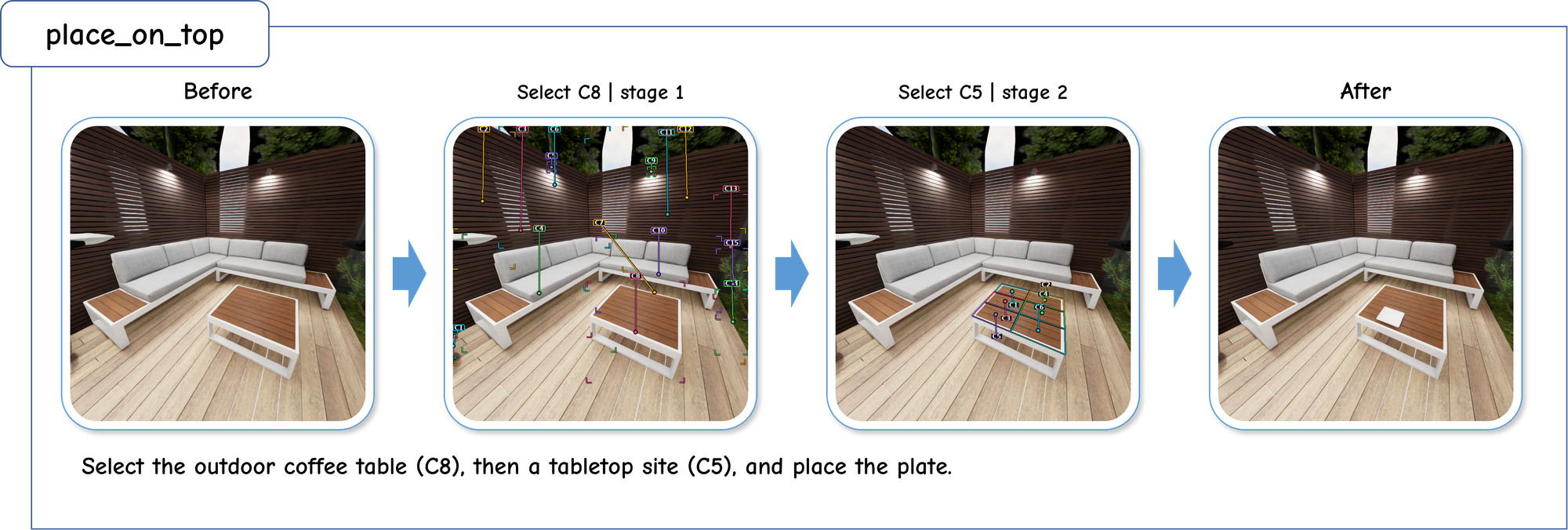}
    \caption{\textbf{Two-Stage On-Top Placement.}
    The agent selects the outdoor coffee table (C8), then a tabletop site (C5),
    and places the plate on the selected surface.}
    \label{fig:app-place-on-top}
\end{RoboWeaveInlineFigure}

\begin{RoboWeaveInlineFigure}{8pt}
    \captionsetup{skip=4pt}
    \includegraphics[width=0.94\textwidth]
    {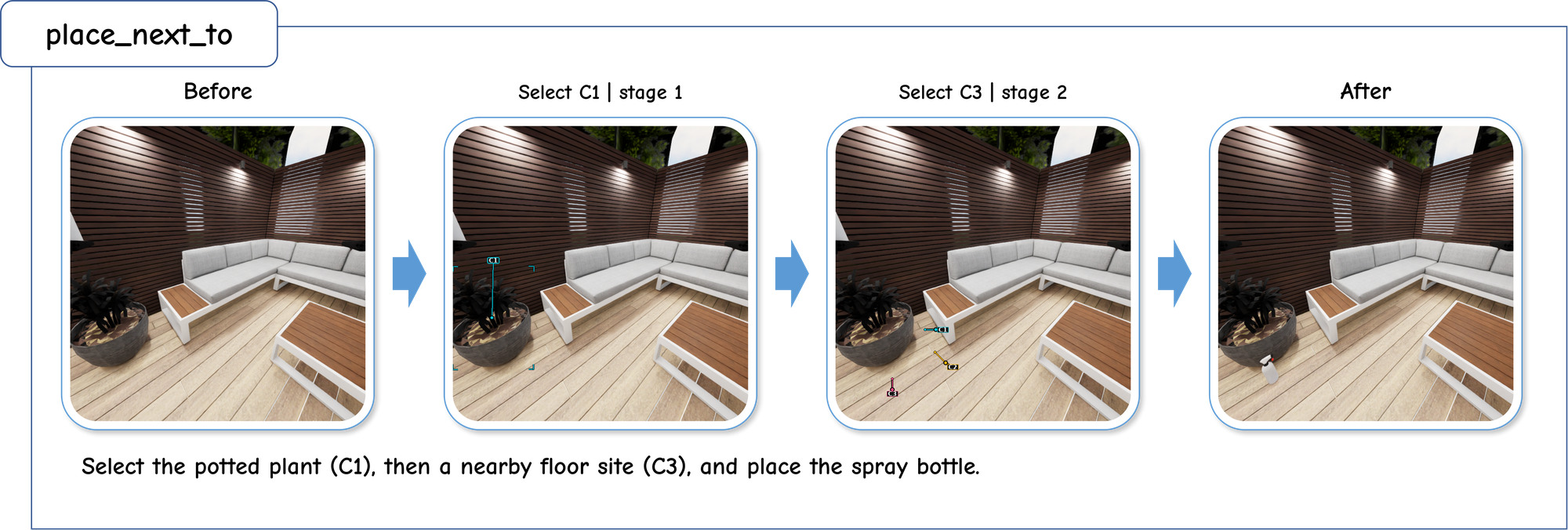}
    \caption{\textbf{Two-Stage Next-To Placement.}
    The agent selects the potted plant (C1), then a nearby floor site (C3), and
    places the spray bottle next to it.}
    \label{fig:app-place-next-to}
\end{RoboWeaveInlineFigure}

\begin{RoboWeaveInlineFigure}{8pt}
    \captionsetup{skip=4pt}
    \includegraphics[width=0.88\textwidth]
    {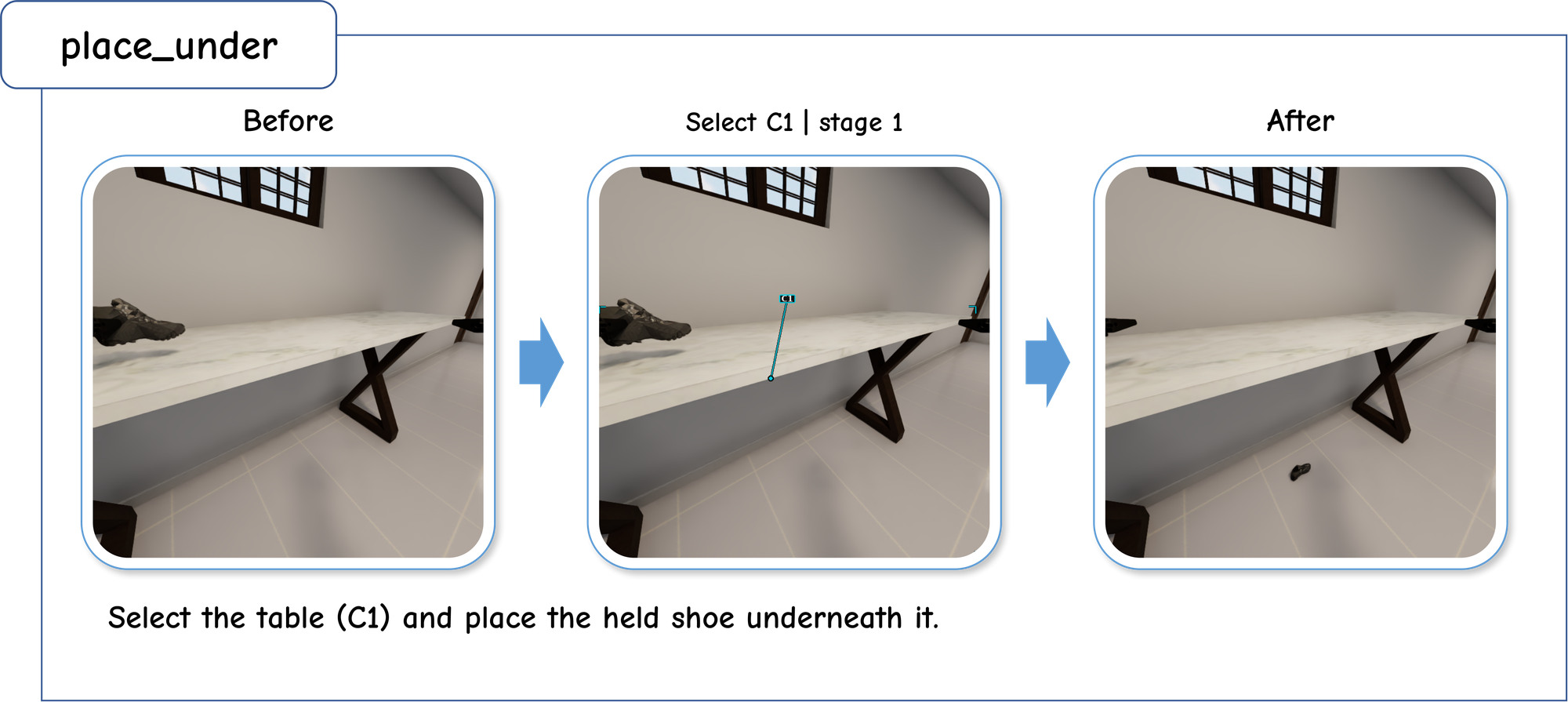}
    \caption{\textbf{Under-Object Placement.}
    The agent selects the table (C1) and places the held shoe underneath it.}
    \label{fig:app-place-under}
\end{RoboWeaveInlineFigure}

\begin{samepage}
\subsection{Public Execution Receipts and State-Change Actions}
\label{app:public-outcomes}

\paragraph{Public execution receipts.}
Public receipts report an action-level \texttt{status} and provide neither
task-success judgments nor task-progress estimates:
\begin{itemize}[itemsep=2pt,topsep=2pt]
    \item \textbf{\texttt{selection\_required}.} Candidate C-markers are returned
    for the requested object-directed action without executing manipulation yet.
    \item \textbf{\texttt{completed}.} The requested action completed.
    \item \textbf{\texttt{blocked}.} The requested action did not complete.
    The receipt can include a coarse \texttt{blocked\_category} covering reachability,
    unavailable candidates or selections, hand state, placement fit or support,
    collision or relation failure, articulated obstruction, navigation blockage,
    and view restrictions (or remain unspecified if absent). In particular, the
    \texttt{execution\_unverified} category indicates that the scene may already
    have changed, so the agent should inspect the latest observation before
    retrying.
\end{itemize}

\paragraph{State-change actions.}
\texttt{open} and \texttt{close} act on articulated objects, and
\texttt{toggle\_on} and \texttt{toggle\_off} switch device power states. A
blocked symbolic opening or closing action can retain safe partial motion, so
an uncompleted action can still alter the scene.
Figures~\ref{fig:app-open} and~\ref{fig:app-close} illustrate opening and closing.
Figures~\ref{fig:app-toggle-on} and~\ref{fig:app-toggle-off} show switching a
bedside lamp on and off.
\par
\end{samepage}

\begin{RoboWeaveInlineFigure}{8pt}
    \captionsetup{skip=4pt}
    \includegraphics[width=0.86\textwidth]
    {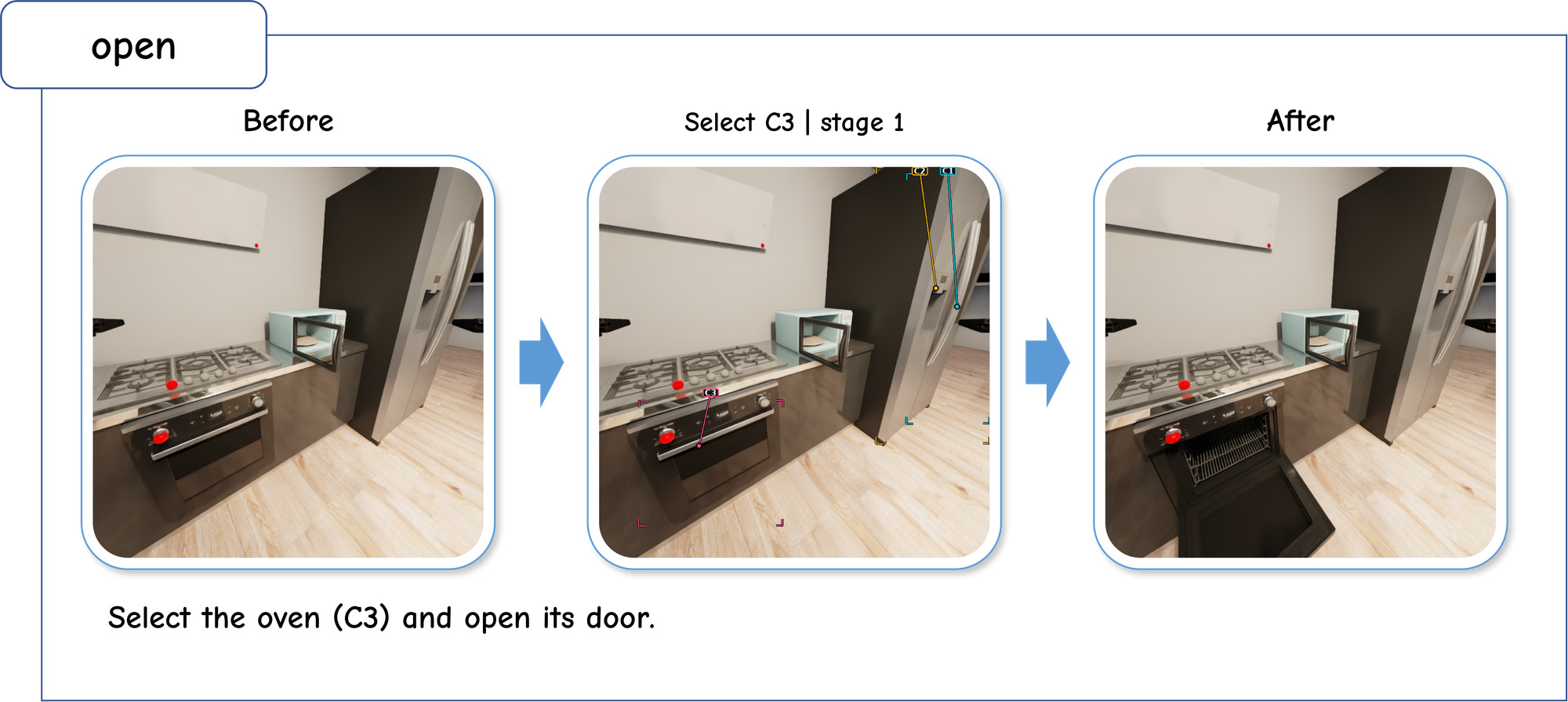}
    \caption{\textbf{Opening an Articulated Object.}
    The agent selects the oven (C3) and opens its door.}
    \label{fig:app-open}
\end{RoboWeaveInlineFigure}

\begin{RoboWeaveInlineFigure}{8pt}
    \captionsetup{skip=4pt}
    \includegraphics[width=0.86\textwidth]
    {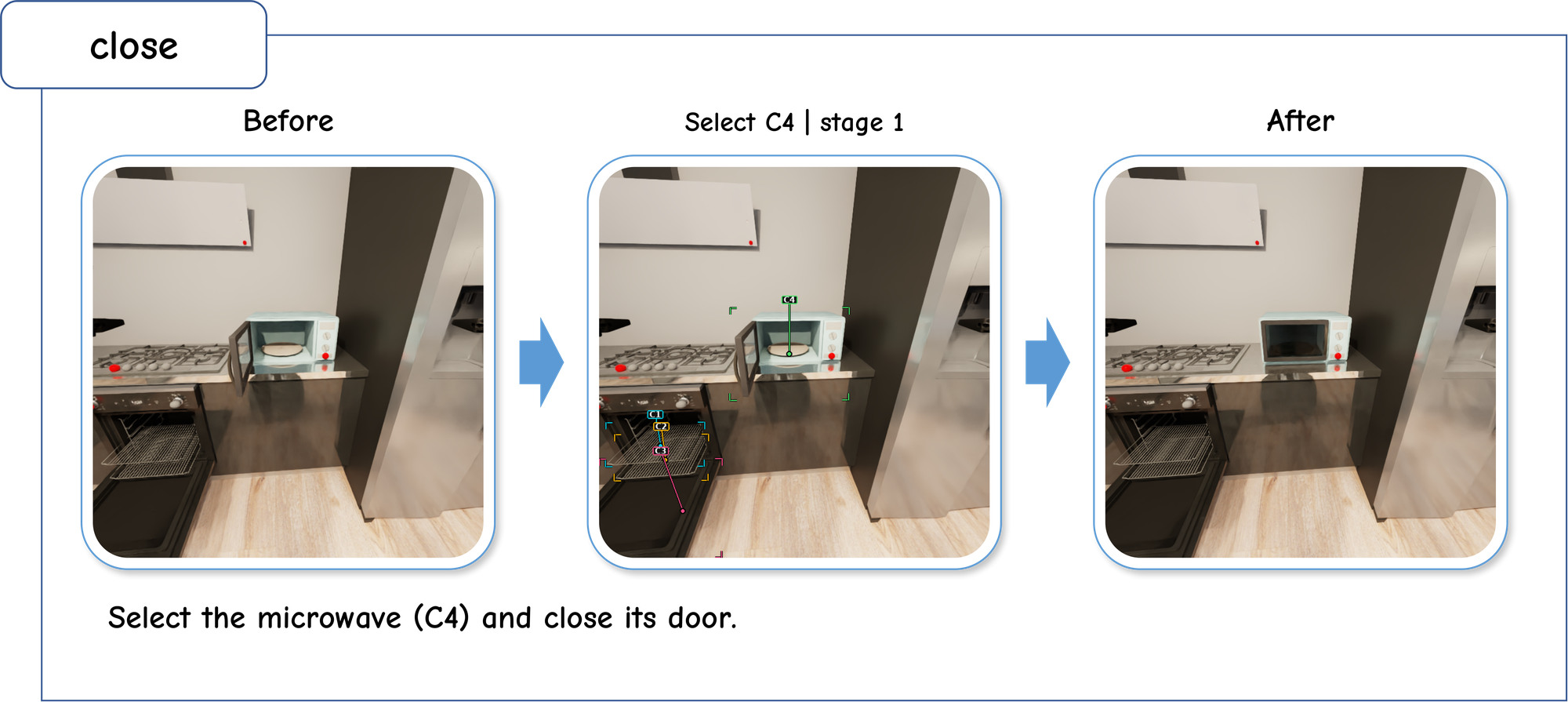}
    \caption{\textbf{Closing an Articulated Object.}
    The agent selects the microwave (C4) and closes its door.}
    \label{fig:app-close}
\end{RoboWeaveInlineFigure}

\begin{RoboWeaveInlineFigure}{8pt}
    \captionsetup{skip=4pt}
    \includegraphics[width=0.86\textwidth]{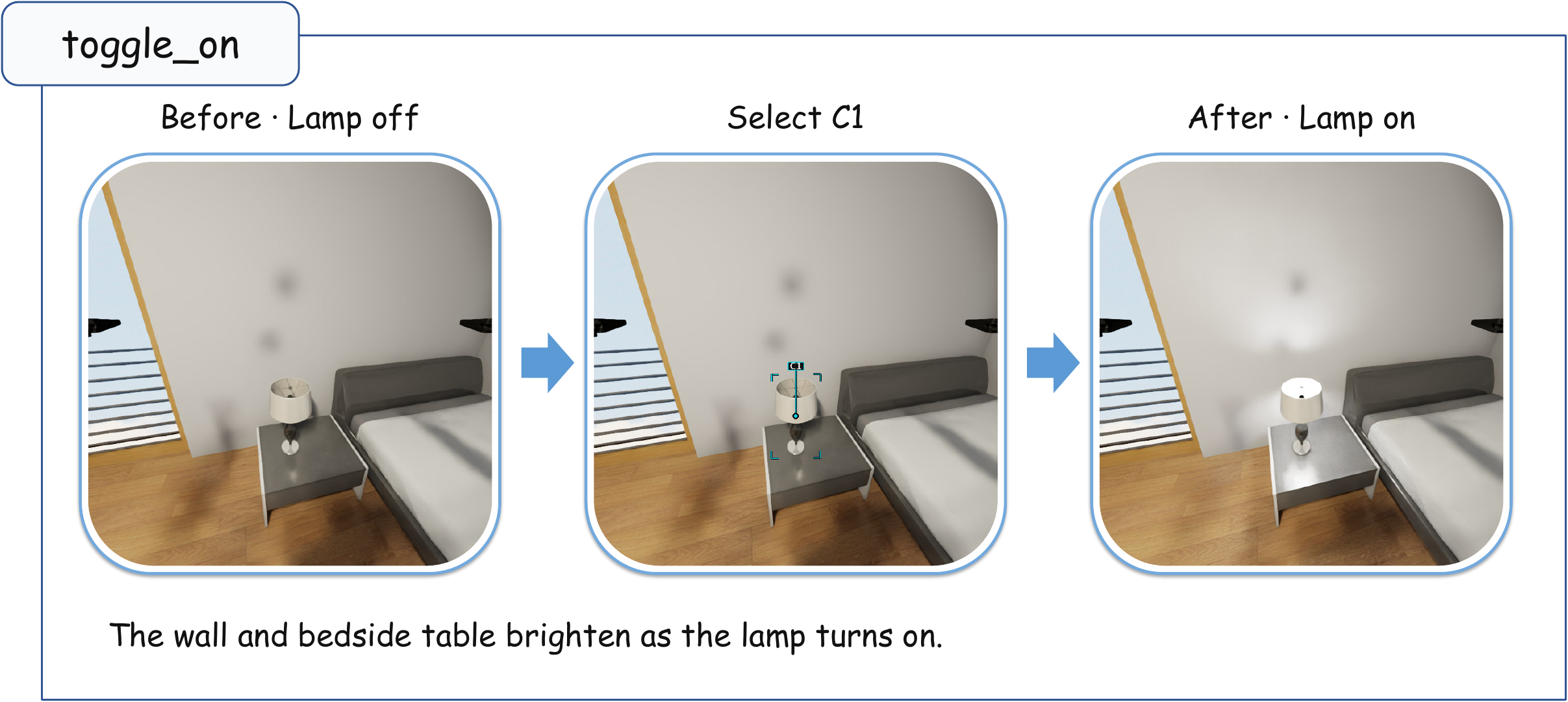}
    \caption{\textbf{Switching a Lamp On.} The agent selects the bedside lamp (C1) and turns it on.}
    \label{fig:app-toggle-on}
\end{RoboWeaveInlineFigure}

\begin{RoboWeaveInlineFigure}{8pt}
    \captionsetup{skip=4pt}
    \includegraphics[width=0.86\textwidth]{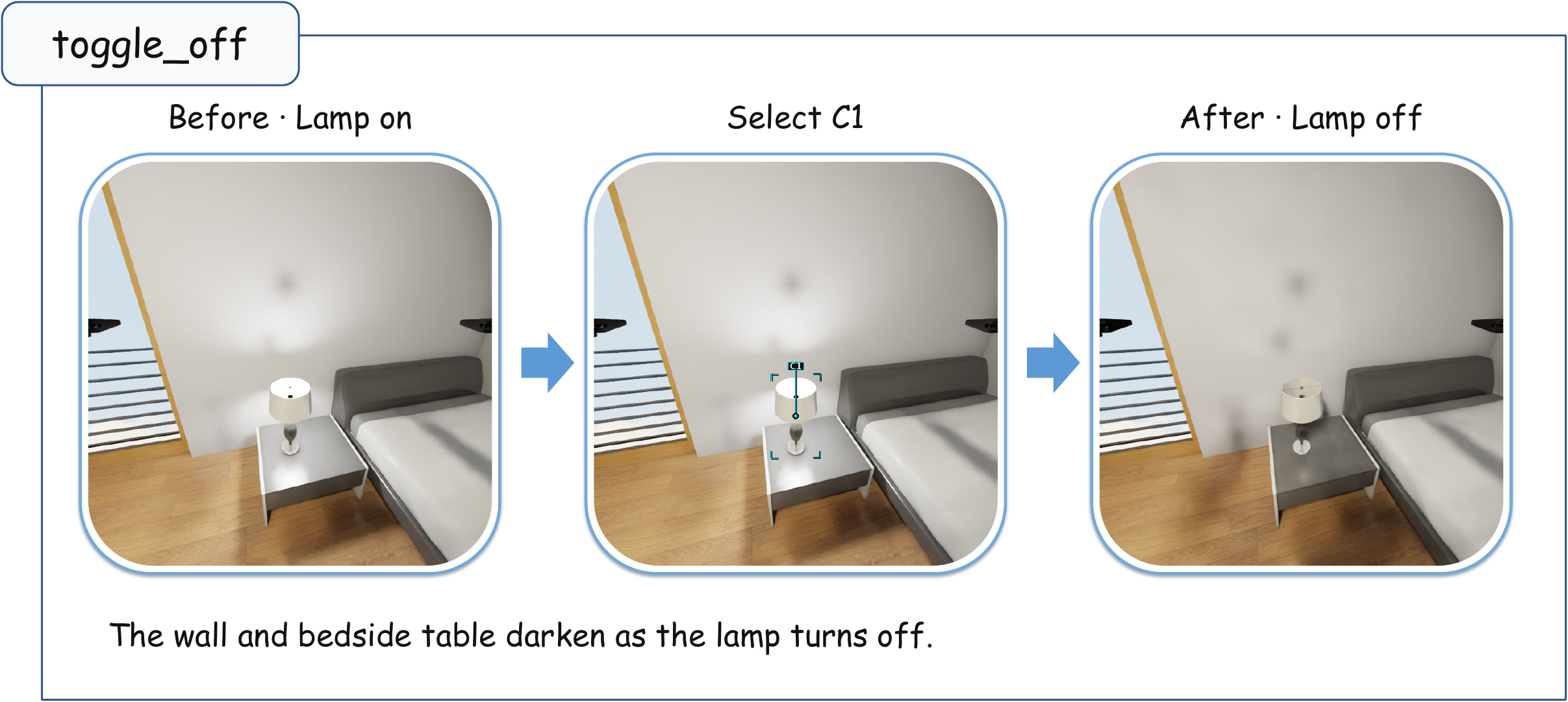}
    \caption{\textbf{Switching a Lamp Off.} The agent selects the bedside lamp (C1) and turns it off.}
    \label{fig:app-toggle-off}
\end{RoboWeaveInlineFigure}

\subsection{Episode Control and Verification}
\label{app:episode-control}

The \texttt{wait} action refreshes the observation without advancing physics in
the default Symbolic profile. Like other new actions without a target, it
cancels any pending marker selection.

Episode termination and task success are separate decisions. The agent can
request termination with \texttt{done}; this does not declare success. An
episode can also terminate automatically upon action-budget exhaustion
(Appendix~\ref{app:decision-accounting}) or runtime completion, as in the
successful Common Harness example in Appendix~\ref{app:common-execution}. Once
\texttt{episode\_terminal} is true, no further robot action is issued. The
canonical verifier evaluates the task's world-state goal together with any
process- or history-dependent requirements, regardless of whether the
agent explicitly called \texttt{done}.

Figures~\ref{fig:app-wait} and~\ref{fig:app-done} illustrate observation refresh
and agent-requested termination via \texttt{done}.

\begin{RoboWeaveInlineFigure}{12pt}
    \begin{minipage}[t]{0.43\textwidth}
    \vspace{0pt}
    \centering
    \includegraphics[width=\linewidth]
    {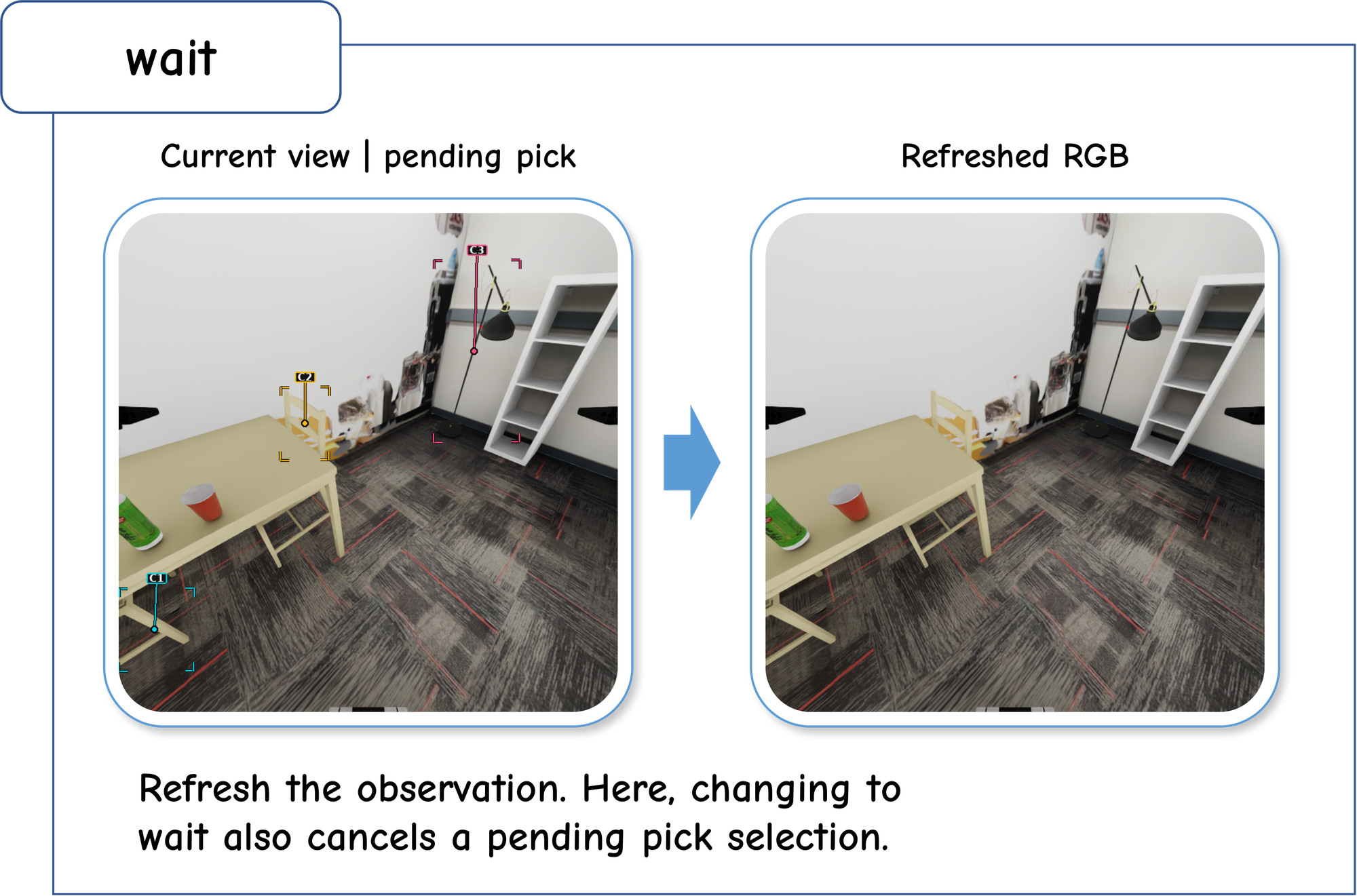}
    \caption{\textbf{Observation Refresh.}
    The \texttt{wait} action refreshes the observation; in this example it also
    cancels a pending \texttt{pick} selection.}
    \label{fig:app-wait}
\end{minipage}\hfill%
    \begin{minipage}[t]{0.55\textwidth}
    \vspace{0pt}
    \centering
    \includegraphics[width=\linewidth]
    {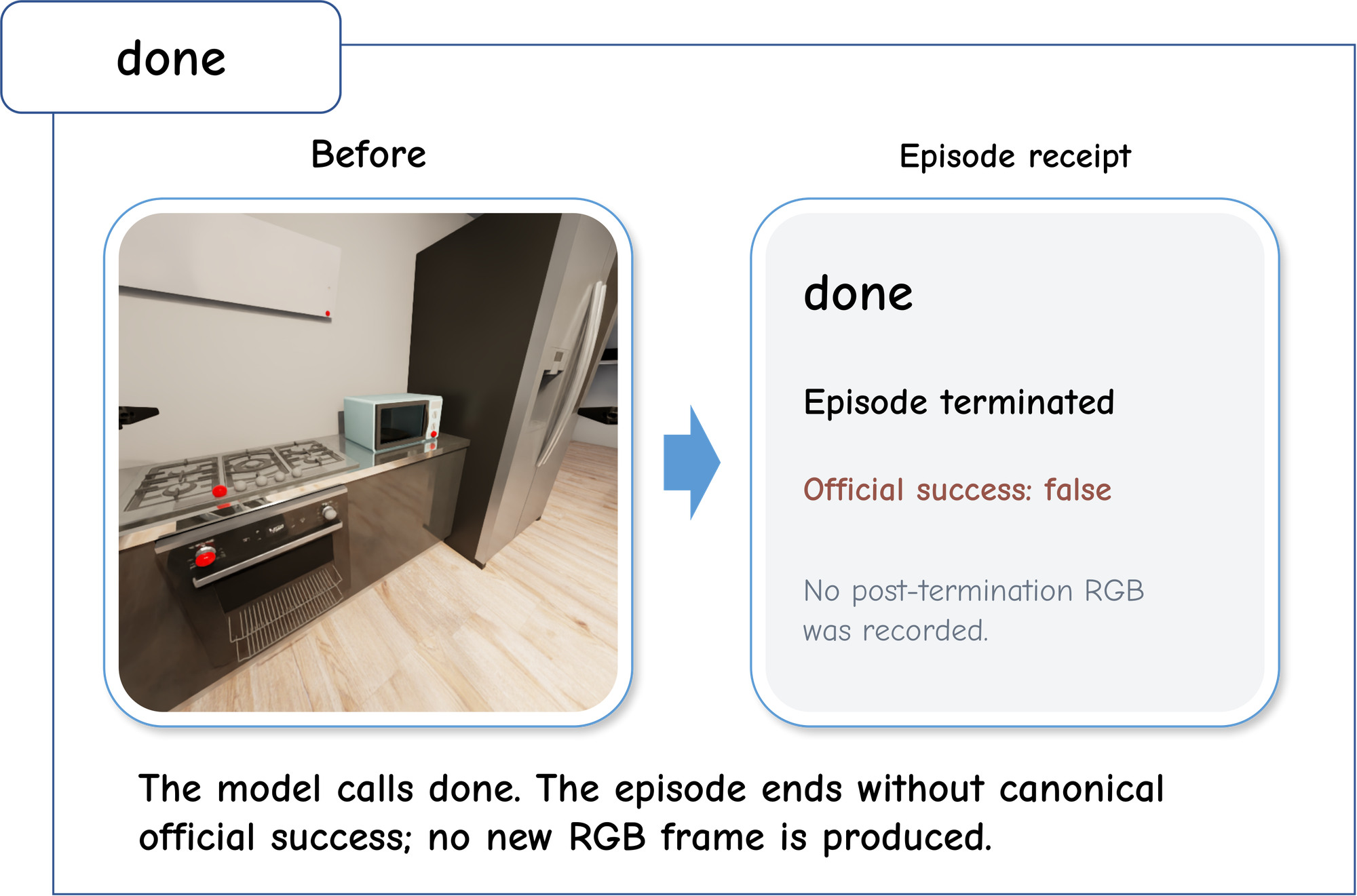}
    \caption{\textbf{Episode Termination.}
    The \texttt{done} action terminates the episode and returns an episode-level
    receipt. No post-termination RGB frame is produced in this example.}
    \label{fig:app-done}
\end{minipage}
\end{RoboWeaveInlineFigure}

\clearpage
\section{Evaluation Harnesses and Reproducibility}
\label{app:evaluation-harness}

This appendix specifies the Common and native agent harnesses connecting evaluated
models to RoboDeliberator, along with system configurations, human evaluation,
action budgets, and execution-cost accounting.

\subsection{Evaluation Settings and Shared Contract}
\label{app:evaluation-settings}

We evaluate two harness settings under the same benchmark environment, task
contracts, grounded interaction interface, and canonical verifier
(Table~\ref{tab:harness-comparison}). In the
\textbf{Common Harness}, the evaluation client invokes model APIs directly,
manages the observation--decision--action loop, and supplies a bounded RGB
window alongside retained public text history (Appendix~\ref{app:common-harness}).
In the \textbf{native-harness setting}, an agent CLI---Codex, Claude Code, or
DeepSeek Harness---manages session context, compaction, and native planning
tools while interacting with RoboDeliberator through the shared MCP bridge
(Appendix~\ref{app:native-harnesses}).

\begin{table}[!htbp]
\centering
\caption{\textbf{Comparison of evaluation harnesses.}
All configurations share the RoboDeliberator environment, mid-level action
interface, and canonical verifier.}
\label{tab:harness-comparison}
\small
\setlength{\tabcolsep}{4pt}
\renewcommand{\arraystretch}{1.15}

\begin{tabularx}{\textwidth}{@{}l*{4}{>{\raggedright\arraybackslash}X}@{}}
\toprule
\textbf{Component}
& \textbf{Common Harness}
& \textbf{Codex}
& \textbf{Claude Code}
& \textbf{DeepSeek Harness} \\
\midrule

Model interaction
& Direct model API
& Official Codex CLI
& Official Claude Code CLI
& DeepSeek Harness runtime \\

Base instructions
& Benchmark instructions
& Native + benchmark additions
& Native + benchmark additions
& Native + benchmark additions \\

Robot interface
& Direct (\texttt{robot\_action})
& MCP bridge (\texttt{robot\_action})
& MCP bridge (\texttt{robot\_action})
& MCP bridge (\texttt{robot\_action}) \\

Initial observation
& Direct input
& Direct input
& Direct input
& Retrieved via public recall \\

History management
& 6-frame RGB + public text
& Native context + public recall
& Native context + public recall
& Native context + public recall \\

Native planning
& None
& Built-in plan tracking
& Task tracking (\texttt{TaskCreate/\allowbreak Get/\allowbreak Update/\allowbreak List})
& Todo checklist (\texttt{todo\_write}) \\

\bottomrule
\end{tabularx}
\end{table}

The Common Harness standardizes the execution loop across model APIs to compare
backbones, whereas native harnesses evaluate complete model--CLI systems; each
model--harness pairing is therefore reported as a distinct configuration.

\subsection{Common Harness}
\label{app:common-harness}
\begingroup
\raggedbottom

The Common Harness uses an evaluation client that constructs model requests, validates tool calls, dispatches actions,
and records public feedback. We describe its fixed instructions, visual context,
public text history, and execution loop separately. A saved L1-A episode of GPT-6.1 Sol under the Common Harness
illustrates these components: the agent must put the wider milk
carton from the counter on the dining table while leaving the narrower one in
place. The examples below use that episode's actual prompt, observations, calls,
and receipts.

\subsubsection{System Prompt and Tool Contract}
\label{app:common-prompt}

The system prompt and the \texttt{robot\_action} schema
(Appendix~\ref{app:model-facing-action-protocol}) jointly specify the episode
interaction contract. Below is the complete prompt from the illustrated episode,
with line breaks adjusted for typesetting; its 100-decision budget applies to
this task, while the task instruction is supplied separately and provider
adapters map the same contract to their respective API message formats.

\begin{tcolorbox}[
    roboweave listing,
    breakable,
    lines before break=4,
    title={Listing S1. System prompt for the illustrated Common Harness episode},
    title after break={Listing S1 (continued)},
]
\begin{verbatim}
You control an R1Pro robot in a household. Complete the task using only the task
instruction, onboard RGB observations, previous actions, and public results.

Your base footprint is approximately 0.64 m long and 0.68 m wide. Arms and grippers may
extend beyond the base footprint; their pose is not directly controllable.

Invoke only one `robot_action` at a time. Wait for its result before the next action. Do
not batch or parallelize robot actions. Keep plans and reasoning out of tool arguments.

Budget:
You have a budget of at most 100 action decisions for the entire task.
- A Marker action, from request through all same-action selections and final execution,
  counts as one decision.
- Switching actions during selection counts the pending action and its replacement as two
  decisions.
- Navigation with `repeat` counts as one decision. You cannot intervene until the repeated
  action returns.
- Each result reports `action_decisions_remaining`. At 0, only a pending Marker action may
  continue. When it finishes, or no selection is pending, budget exhaustion ends the
  episode automatically; no `done` decision needs reserving. `done` is not counted as a
  robot action and is available only before termination.

Example tool arguments:
{"action":"turn_right","repeat":3}
{"action":"pick"}
{"action":"pick","target":3,"target_description":"red cup"}

Selection and recovery:
- For `selection_required`, select a suitable current C-label using the same action. If
  none is suitable, choose a different action without `target` to cancel. The tool schema
  describes each action's selection stages.
- `completed` confirms the action, not the full task. Check the latest observation; if the
  outcome is unclear, change the view and verify it.
- For `execution_unverified`, the scene may already have changed. Inspect it before
  retrying; do not assume the action had no effect.
- For `blocked`, use the coarse `blocked_category` when present and reassess the latest
  observation. Do not repeat the same failed choice unchanged. Address the cause or choose
  another target or position; request fresh Markers before retrying a manipulation.
- A blocked action or unavailable Marker is not by itself sufficient to call `done`. First
  reassess the situation and try a viable recovery.
- Use `done` when you believe the full task is complete, or when no viable recovery
  strategy remains.

Common Tool-Calling Harness:
Each assistant response must contain exactly one `robot_action` tool call and no ordinary
assistant content.
\end{verbatim}
\end{tcolorbox}

\subsubsection{Visual Observations and Image Window}
\label{app:common-visual-context}

The Common Harness bounds the visual context per request to at most six
three-view RGB composites (Appendix~\ref{app:shared-interface}). With an ordinary
physical observation as the current frame, the window contains up to five
earlier physical frames plus the current frame. When a Marker or transient view
is current, the request instead retains up to four earlier physical frames,
the latest physical frame, and the current special view.
Figure~\ref{fig:common-visual-window} shows the actual input to call 17: Frames
13--16, latest physical Frame 17, and current Marker Frame 19 (frame indices
count observations rather than decisions, as repeated navigation produces
multiple frames).

\par\medskip
\noindent\begin{minipage}{\linewidth}
\expandafter\def\csname @captype\endcsname{figure}
    \centering
    \includegraphics[width=\linewidth]{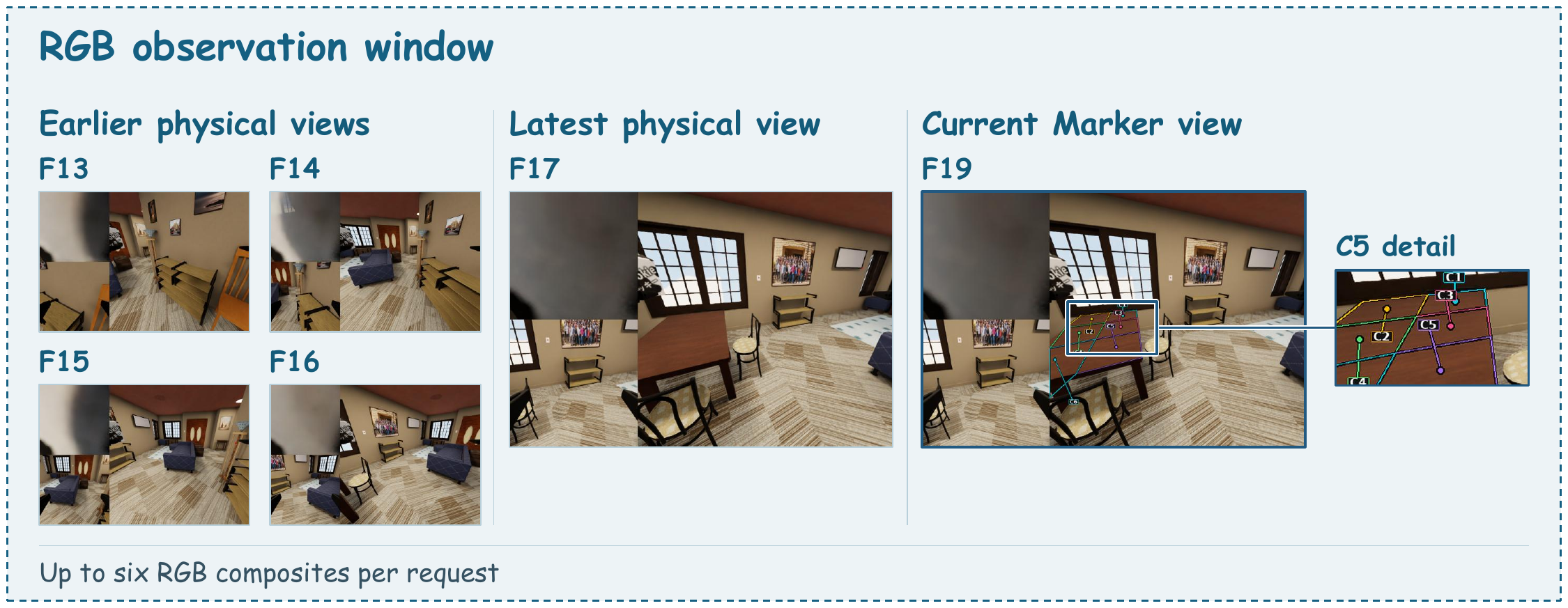}
    \caption{\textbf{Active visual context in the Common Harness.}
    The illustrated request contains four earlier physical observations,
    the latest physical observation, and the current Marker view.
    The C5 inset enlarges part of the current view; the request still
    contains six RGB composites.}
    \label{fig:common-visual-window}
\end{minipage}
\par\medskip

\subsubsection{Public Text History and Request Construction}
\label{app:common-text-context}

Resolved actions and receipts remain in the public text history after their
images leave the six-image window. The client
folds resolved Marker sequences into \texttt{Previous manipulation outcome}
records and expired selections into \texttt{Previous selected-target action}
records using the agent's own target descriptions and public receipts.

In the illustrated episode, the initial pick returned \texttt{blocked}
(\texttt{out\_of\_reach}). By call 17, its Frame 02 has left the image window,
and both text records in Listing~S2 remain in the request. Only the JSON
whitespace has been adjusted for display.

\begin{tcolorbox}[
    roboweave listing,
    title={Listing S2. Public text records retained in the illustrated request},
]
\noindent\begin{minipage}[t]{0.48\linewidth}
\begin{verbatim}
Previous manipulation outcome:
{
  "action": "pick",
  "action_decisions_remaining": 99,
  "blocked_category": "out_of_reach",
  "status": "blocked",
  "target_description":
    "wider milk carton on the counter"
}
\end{verbatim}
\end{minipage}\hfill
\begin{minipage}[t]{0.48\linewidth}
\begin{verbatim}
Previous selected-target action:
{
  "action": "place_on_top",
  "held_object_description":
    "wider white cow-patterned milk carton",
  "stage": 1,
  "status": "selection_required",
  "target_description": "brown dining table"
}
\end{verbatim}
\end{minipage}
\end{tcolorbox}

Figure~\ref{fig:common-request} shows how fixed instructions and tools combine
with the task instruction, retained public text, and active RGB window into a
model request: the Sol adapter maps them to the Responses API's
\texttt{instructions}, \texttt{tools}, and \texttt{input} fields, while other
adapters use \texttt{system}/\texttt{user}/\texttt{assistant}/\texttt{tool}
messages.

\par\medskip
\noindent\begin{minipage}{\linewidth}
\expandafter\def\csname @captype\endcsname{figure}
    \centering
    \includegraphics[width=\linewidth]{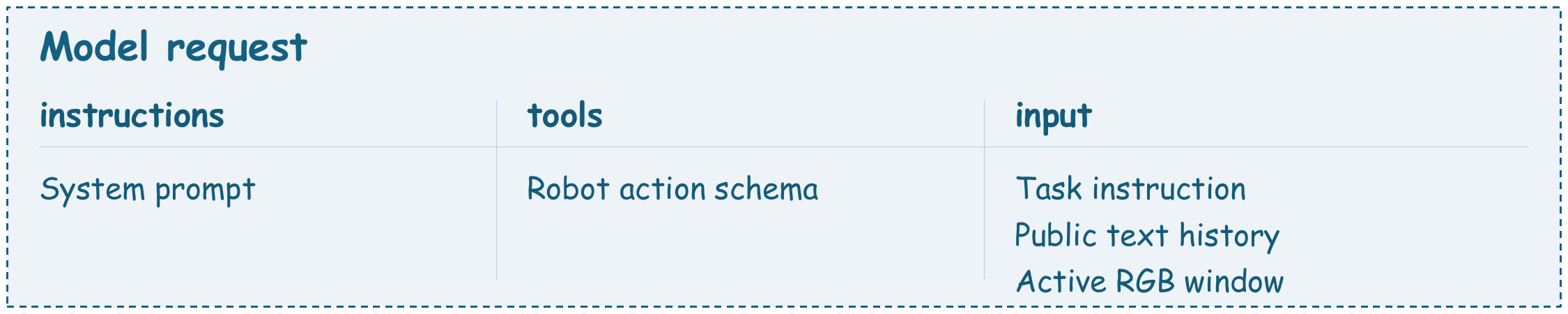}
    \caption{\textbf{Public text retention and model-request construction.}
    Fixed instructions and tools join the task, retained public text, and
    active RGB observations. The displayed fields follow the Sol Responses API
    adapter.}
    \label{fig:common-request}
\end{minipage}
\par\medskip

\subsubsection{Action Execution, Feedback, and Verification}
\label{app:common-execution}

The client validates each \texttt{robot\_action} call and advances selection
sequentially through the latest C-markers. In the example, calls 15--17 request
\texttt{place\_on\_top}, select the dining table, and select its surface (C5 from
Frame 19), resolving one placement decision
(Appendix~\ref{app:decision-accounting} defines each accounting unit).

Public receipts and updated observations feed into the next model request while
canonical world-state and process verification remains environment-side
(Figure~\ref{fig:common-feedback}). Here, call 17 satisfies the task goal and
terminates the episode automatically without requiring a \texttt{done} call.

\par\medskip
\noindent\begin{minipage}{\linewidth}
\expandafter\def\csname @captype\endcsname{figure}
    \centering
    \includegraphics[width=\linewidth]{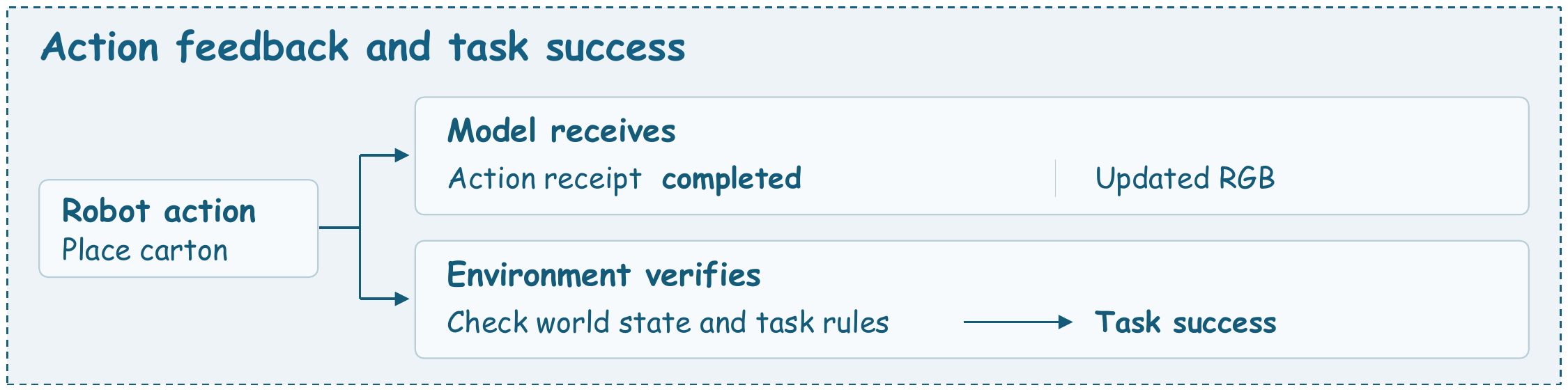}
    \caption{\textbf{Sequential execution and public feedback.}
    The model issues a mid-level action call and receives an action-level receipt
    and updated observations. Feedback contributes to the next input when
    execution continues. Canonical task verification remains environment-side.}
    \label{fig:common-feedback}
\end{minipage}
\par\medskip

\par
\endgroup

\subsection{Native Agent Harnesses}
\label{app:native-harnesses}

The native integrations keep planning and session management inside an agent
CLI, while RoboDeliberator supplies the public robot interface and checks the task
outcome. We describe Codex, Claude Code (CC), and the independent DeepSeek
Harness (DSH), which correspond to the native-harness configurations in
Table~\ref{tab:reported-configurations}.

\subsubsection{Shared Interface, Context, and Instructions}
\label{app:native-contract}

One CLI session spans an episode. The agent invokes \texttt{robot\_action}
through the MCP bridge for the grounded interaction interface, receives the public action receipt and RGB
observation, and continues until \texttt{episode\_terminal} becomes true.
Marker requests and selections follow the same action contract as in the
Common Harness.

\paragraph{Native context and public recall.}
Each CLI retains the within-episode conversation under its own context and
compaction policy without the Common Harness's six-frame truncation. A second
MCP tool, \texttt{public\_history\_recall}, retrieves records already made
public in the current episode. With no arguments it lists the five most recent
records, \texttt{call\_index} selects an exact earlier record, and
\texttt{include\_images=true} returns the RGB images originally shown with it.
Historical C-labels are expired references and cannot be reused for a current
selection. Recall neither queries the current scene nor consumes a robot-action
decision.

Launch profiles isolate each session in an empty, read-only task workspace
with shell execution, web search, unrelated MCP servers, user plugins, and
cross-task memory disabled, keeping only within-episode native planning and
shared MCP access active.

\paragraph{Benchmark additions to native instructions.}
The robot rules, task-specific budget, selection semantics, and recovery
instructions follow Appendix~\ref{app:common-prompt}, replacing the
one-tool-call-only response rule with the adapter below to permit native
commentary and planning between sequential robot calls.

\begin{tcolorbox}[
    roboweave listing,
    title={Listing S3. Agent CLI Harness Adapter (saved instructions)},
]
\begin{verbatim}
Use the Action20 MCP interface to invoke `robot_action`. One Agent CLI session covers
the full episode and may contain many sequential `robot_action` invocations. While
`episode_terminal` is false, continue through sequential calls rather than ending the
session. When it becomes true, do not call `robot_action` again; end the session. Do
not invoke multiple `robot_action` calls from one program or in parallel. Native
commentary may be used, but it does not replace a robot action. Use the Agent CLI's
native planning or task-tracking tools when useful. `public_history_recall` may
reread only public actions, results, and images already shown in this episode. It
does not inspect or change the environment.
\end{verbatim}
\end{tcolorbox}

\subsubsection{Codex, Claude Code, and DSH Integrations}
\label{app:native-integrations}

\paragraph{Codex.}
GPT-6.1 Terra, GPT-6.1 Sol, GPT-6 Astra, and GPT-5.6 Sol each have a Codex
configuration in addition to their Common configuration. The integration
launches the official Codex CLI~\citep{openai2025codexcli} with benchmark developer instructions, the
task text, and the initial image attachment. Codex manages the session,
context compaction, and native planning facilities; the shared MCP bridge
handles robot calls and returns their public outputs. A saved plan can
therefore persist across several navigation and manipulation calls without
being placed inside robot-action arguments.

\paragraph{Claude Code.}
The Opus 5.5 configuration uses the official Claude Code CLI~\citep{anthropic2025claudecode}. The launcher
supplies the initial task and observation as structured text and image
content and adds the benchmark instructions through
\texttt{--append-system-prompt}. The tool configuration enables
\texttt{TaskCreate}, \texttt{TaskGet}, \texttt{TaskUpdate}, and
\texttt{TaskList} alongside the shared MCP interface so the agent can maintain
named tasks and status within its native session.

\paragraph{DeepSeek Harness (DSH).}
DSH~\citep{deepseek2026harness} is a separate agent runtime with its own session context and native
goal/todo facilities, distinct from the DeepSeek API adapter in the Common
Harness. Its launch profile uses the same MCP bridge and public-history interface.

Codex and CC receive the initial observation directly. DSH retrieves it through
public recall, as specified in Listing~S4. Subsequent receipts and images
return to the same native session.

\begin{tcolorbox}[
    roboweave listing,
    title={Listing S4. DeepSeek Harness bootstrap instruction},
]
\begin{verbatim}
Use only the Action20 MCP tools to interact with the environment. First call
public_history_recall with call_index=0 and include_images=true to receive the
initial public RGB observation. Then use sequential robot_action calls until
episode_terminal is true. Native planning tools are available. History recall is
limited to public data already shown in this episode.
\end{verbatim}
\end{tcolorbox}

\subsubsection{Observed Planning and Task Tracking}
\label{app:native-planning-cases}

The following episodes pair native tool-state updates with subsequent robot
actions. Robot-call indices include Marker selection calls and therefore differ
from action-decision counts; checked plan items reflect the agent's internal
tracking, whereas task completion is determined separately by the canonical
verifier.

\paragraph{Codex: carrying a plan through a manipulation task.}
In the magazine episode, GPT-6 Astra with Codex creates a three-item plan:
locate the magazine, carry it to the coffee table, and verify the placement.
After picking up the magazine at robot call 9, the first item is marked
complete while the remaining two stay open.

\begin{figure}[!htbp]
\centering
\includegraphics[width=0.98\linewidth]{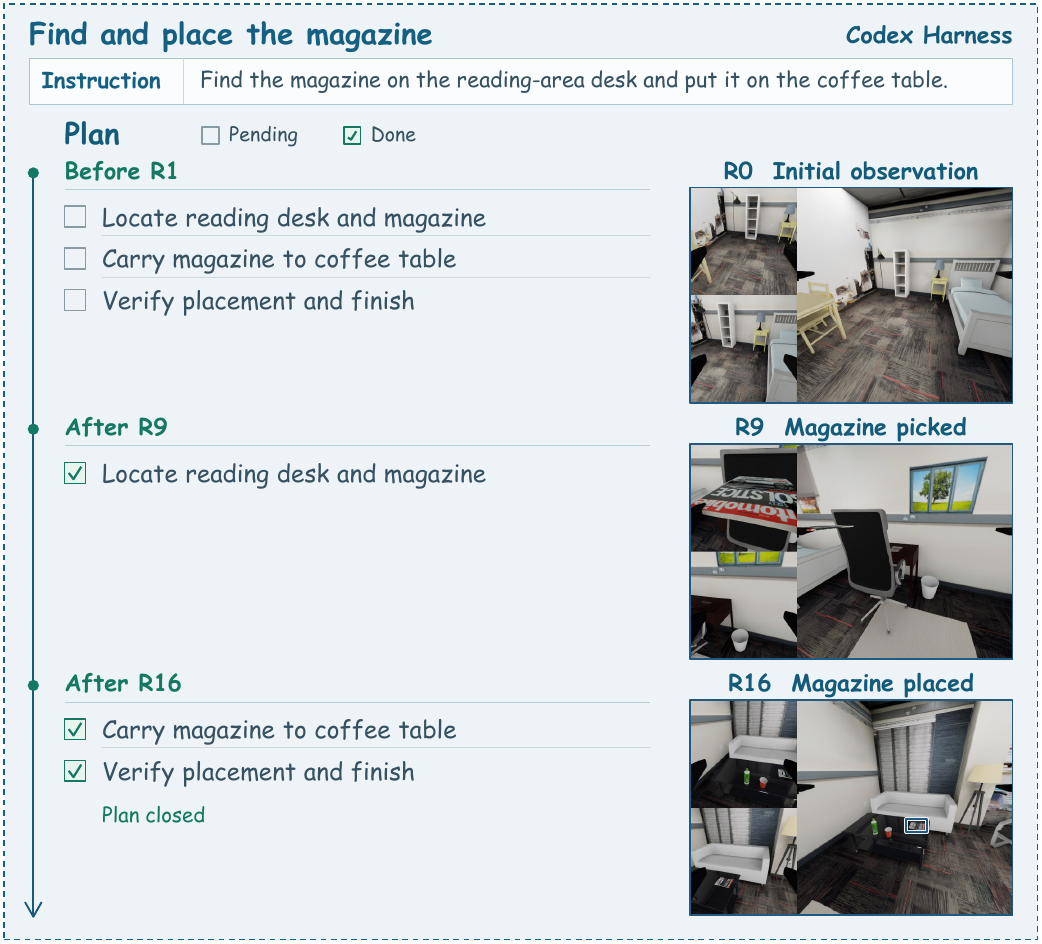}
\caption{\textbf{Native plan tracking in Codex.}
One three-item plan starts with all items pending. After call R9 completes a
pick, only the first item is checked. Call R16 completes placement and
terminates the environment; the plan is subsequently closed with all items
checked.}
\label{fig:codex-plan-case}
\end{figure}

The robot then turns toward the coffee table. After a collision at call 13,
the agent requests fresh Markers at call 14, selects the table at call 15,
and places the magazine at call 16. The remaining plan items are marked
complete after the terminal result
(Fig.~\ref{fig:codex-plan-case}). The episode has 11 action decisions and
16 robot calls, with canonical task success. Its public stream records the
start, two updates, and completion of one persistent plan.

\par\medskip
\noindent\begin{minipage}{\linewidth}
\small
\textbf{Complete magazine-transfer call sequence.}\par\smallskip
\begin{tabularx}{\linewidth}{@{}lX@{}}
\toprule
\textbf{Call} & \textbf{Action and public result or plan event} \\
\midrule
Before R1 & Codex opens the plan with all three items pending. \\
R1--R3 & Turn left by $30^\circ$ twice per call. R3 is blocked. \\
R4--R7 & Move forward 0.30\,m, turn left by $30^\circ$ twice (blocked),
move right 0.30\,m, then turn left by $30^\circ$ twice. \\
R8--R9 & Request pick candidates, then pick the magazine (C1). \\
After R9 & The plan checks off the search and keeps delivery and verification pending. \\
R10--R13 & Turn right by $30^\circ$ three times, request placement candidates,
select the coffee table (C3), then attempt placement at its front-right area
(C6). The placement is blocked by a collision. \\
R14--R16 & Request fresh placement candidates, select the coffee table (C3),
then place the magazine at its back-right area (C3). The environment terminates. \\
After R16 & Codex updates the plan to all items complete and closes it. \\
\bottomrule
\end{tabularx}\par
\end{minipage}
\par\medskip

\paragraph{Claude Code: creating and updating a native task.}
In a Claude Code goggles-transfer episode using its Tasks interface,
\texttt{TaskCreate} records the remaining goal of placing the held goggles on
a microscope lab table after robot call 9.

After call 18, \texttt{TaskUpdate} marks this task \texttt{in\_progress}; the
agent next turns toward the destination. Call 41 completes tabletop placement
and returns a terminal receipt, followed by a final \texttt{TaskUpdate} to
\texttt{completed}.

\par\medskip
\noindent\begin{minipage}{\linewidth}
\small
\textbf{Complete goggles-transfer call sequence.}\par\smallskip
Turns are $30^\circ$ and moves are 0.30\,m per repeat unless specified.
The entries within each call range follow call order. \par\smallskip
\begin{tabularx}{\linewidth}{@{}lX@{}}
\toprule
\textbf{Call} & \textbf{Action and public result or task event} \\
\midrule
R1--R2 & Request pick candidates, then pick the goggles (C5). \\
R3--R9 & Turn left $\times 3$, right $\times 3$, right $\times 2$, then left.
Move forward $\times 2$, right 0.15\,m, then forward $\times 3$. R7 and R9 are blocked. \\
After R9 & \texttt{TaskCreate} returns task 1 for placing the goggles on a lab table with a microscope. \\
R10--R14 & Move backward, turn left $\times 2$, move forward $\times 4$,
move right 0.15\,m, then turn left. R12--R14 are blocked. \\
R15--R18 & Move backward, turn left, then move forward $\times 3$ and $\times 2$. \\
After R18 & \texttt{TaskUpdate} sets task 1 to \texttt{in\_progress} and acknowledges the update. \\
R19--R24 & Turn right $\times 3$, then left. Move forward $\times 4$, left,
then forward $\times 4$. Turn left by $10^\circ$ twice. R21 and R23 are blocked. \\
R25--R31 & Move forward $\times 3$ (blocked), then left. Move forward
0.60\,m $\times 3$, turn right $\times 2$, then move forward 0.60\,m
$\times 4$, $\times 2$, and once. \\
R32--R34 & Request placement candidates, select a microscope table (C9),
then attempt placement on the tabletop (C2). The target is out of reach. \\
R35--R38 & Move forward 0.60\,m $\times 2$, right, left, then forward
$\times 3$. R35 and R36 are blocked. \\
R39--R41 & Request fresh placement candidates, select a microscope table
(C7), then place the goggles on the tabletop (C2). The environment terminates. \\
After R41 & \texttt{TaskUpdate} sets task 1 to \texttt{completed} and acknowledges the update. \\
\bottomrule
\end{tabularx}\par
\end{minipage}
\par\medskip

This trace illustrates explicit task-status tracking in Claude Code; the final
\texttt{TaskUpdate} call closes the in-session task record after episode
termination without issuing any further robot action.

\paragraph{DSH: updating a task list after picking the correct object.}
The milk-carton task asks the agent to place the wider carton on the dining
table without moving the narrower one. DSH makes three
\texttt{todo\_write} calls for a five-item checklist. The initial list starts
with identifying the cartons. After picking the wider carton at robot call
16, DSH marks identification and picking complete and makes locating the
dining table the active item.

\begin{figure}[!p]
\centering
\includegraphics[width=0.93\linewidth]{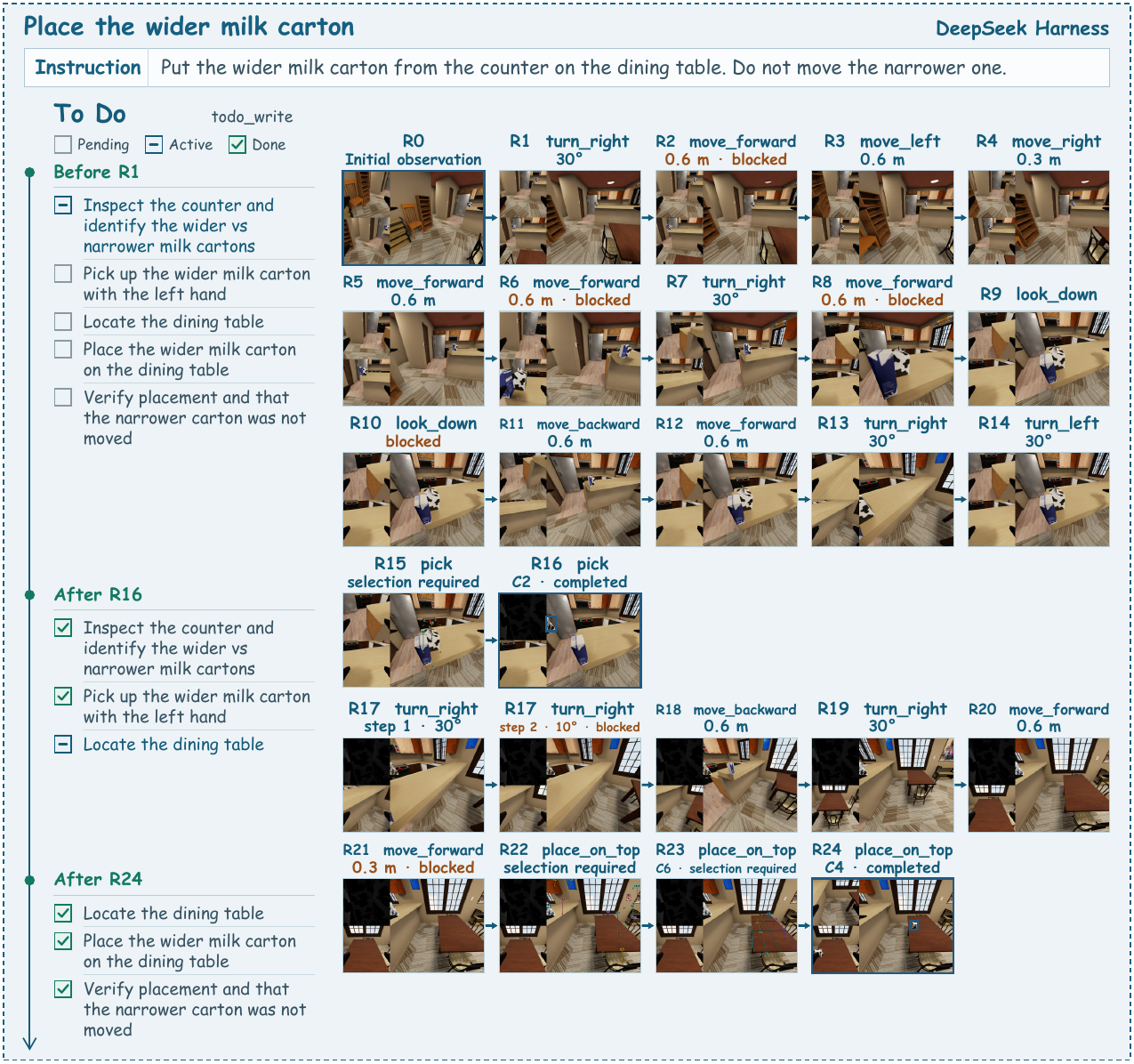}
\caption{\textbf{Complete DSH trajectory and task-list updates.}
The left timeline shows the initial \texttt{todo\_write} checklist before R1
and the items whose status changes after R16 and after terminal placement
at R24. Checklist items retain their original wording.
The right column shows all 26 public three-view observations, including
two from the repeated turn at R17. Highlighted frames mark grasp completion (R16)
and final placement (R24).}
\label{fig:dsh-todo-case}
\end{figure}

The repeated turn at R17 is blocked on its second substep. The agent backs up, turns
again, and proceeds to table and placement selection. Call 24 produces the
terminal placement receipt, after which all
five checklist items are marked complete (Fig.~\ref{fig:dsh-todo-case}). The
canonical outcome is success, with 21 action decisions and 24 robot calls.

\clearpage
\subsubsection{Historical Recall and Its Limits}
\label{app:native-recall-case}

\begin{figure}[!htbp]
\centering
\includegraphics[width=\linewidth]{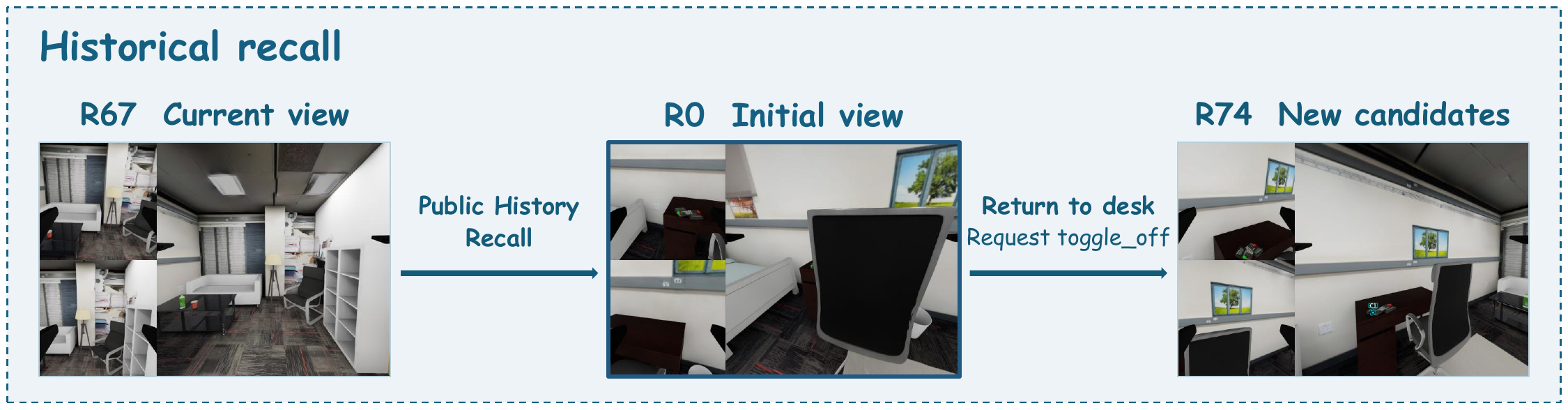}
\caption{\textbf{DSH retrieves an earlier observation during an unsuccessful
episode.} All three panels are original RGB composites. The recalled image
predates the current view; its expired target references cannot be reused, so
later selection requires a new robot call.}
\label{fig:dsh-recall-case}
\end{figure}

\paragraph{A failure after historical recall.}
In the appliance-state episode, the task requires switching a selected pair
to the requested complementary states while preserving other appliances.
After robot call 67, DSH invokes \texttt{public\_history\_recall} with
\texttt{call\_index=0} and \texttt{include\_images=true}. The returned image
is the initial observation, including a wrist view of the desk devices; it
is not a fresh view from the robot's current position. The agent subsequently
moves back toward the desk and requests \texttt{toggle\_off} at call 74,
which returns a new target-selection view (Fig.~\ref{fig:dsh-recall-case}).

Although recall restores earlier visual evidence, the agent still receives a
blocked \texttt{toggle\_off} result with no selectable candidates at call 96
and ends with \texttt{done} at call 97, resulting in canonical failure.

These cases illustrate native plan and task tracking and show how DSH
invokes the shared MCP tool \texttt{public\_history\_recall} to retrieve
earlier public observations. Backbone-matched quantitative comparisons between Common and
native harnesses are reported in Appendix~\ref{app:paired-harness-comparisons}.

\subsection{Reported System Configurations}
\label{app:frozen-configurations}

Table~\ref{tab:reported-configurations} lists the 24 evaluated model--harness
configurations and their reasoning-selection policies. The three GPT-6 family
backbones are GPT-6.1 Terra, GPT-6.1 Sol, and GPT-6 Astra.

\begin{table}[!htbp]
\centering
\caption{\textbf{Reported model--harness configurations.} Common denotes the
Common Harness, and reasoning entries reflect the experimental setup policy.}
\label{tab:reported-configurations}
\small
\setlength{\tabcolsep}{7pt}
\renewcommand{\arraystretch}{1.12}
\begin{tabular}{@{}lll@{}}
\toprule
\textbf{Backbone} & \textbf{Harness} & \textbf{Reasoning policy} \\
\midrule
\multicolumn{3}{@{}l}{\textit{General-purpose large models}} \\
GPT-6.1 Terra~\citep{openai2026gpt6guide} & Common & Highest available \\
GPT-6.1 Terra & Codex & Highest available \\
GPT-6.1 Sol & Common & Highest available \\
GPT-6.1 Sol & Codex & Highest available \\
GPT-6 Astra & Common & Highest available \\
GPT-6 Astra & Codex & Highest available \\
GPT-5.6 Sol~\citep{openai2026gpt56} & Common & Highest available \\
GPT-5.6 Sol & Codex & Highest available \\
Claude Opus 5.5~\citep{anthropic2026opus55} & Claude Code & High \\
Gemini-3.8-Flash~\citep{google2026gemini38flash} & Common & Highest available \\
DeepSeek-V4.1-Flash~\citep{deepseek2026v41flash} & Common & Highest available \\
DeepSeek-V4.1-Flash-1017~\citep{deepseek2026v41flash1017} & Common & Provider default \\
DeepSeek-V4.1-Flash-1017 & DeepSeek Harness & High \\
GLM-5.3-Flash~\citep{zai2026glm53flash} & Common & Highest available \\
Qwen3.8-Max~\citep{qwen2026qwen38} & Common & Highest available \\
Qwen3.8-27B & Common & Highest available \\
Qwen3.5-122B-A10B (FP8)~\citep{qwen2026qwen35} & Common & Provider default \\
\midrule
\multicolumn{3}{@{}l}{\textit{General-purpose small models}} \\
Qwen3.5-4B & Common & Provider default \\
Qwen3.5-9B & Common & Provider default \\
\midrule
\multicolumn{3}{@{}l}{\textit{Embodied foundation models}} \\
Embodied-R1.5~\citep{yuan2026embodiedr15} & Common & Provider default \\
Cosmos3-Nano~\citep{nvidia2026cosmos3} & Common & Provider default \\
Cosmos3-Super & Common & Provider default \\
RynnBrain1.1-9B~\citep{li2026rynnbrain11} & Common & Provider default \\
RynnBrain1.1-122B-A10B & Common & Provider default \\
\bottomrule
\end{tabular}
\end{table}

\paragraph{Recorded model identities and inference settings.}
In saved client configurations, the reasoning-effort parameter is set to
\texttt{max} for the GPT Common/Codex configurations and the original
DeepSeek-V4.1-Flash and GLM Common runs, and to \texttt{high} for Opus/Claude Code and Gemini. Models whose
APIs do not expose an explicit effort parameter instead use provider-specific
sampling or thinking controls. The DeepSeek-V4.1-Flash-1017 Common configuration uses the provider's default
reasoning setting, whereas DeepSeek Harness explicitly requests \texttt{high}
effort.

For sampling parameters, the Qwen3.5-4B, 9B, and 122B-A10B FP8 configurations
use temperature $1.0$, top-$p=0.95$, top-$k=20$, presence penalty $1.5$, and
repetition penalty $1.0$. The RynnBrain, Cosmos, and Embodied configurations use
temperature $0.6$, top-$p=0.95$, top-$k=20$, presence penalty $0$, and
repetition penalty $1.0$. Qwen3.8-27B uses temperature $0.1$ and top-$p=0.9$,
while Qwen3.8-Max uses temperature $0.6$, top-$p=0.95$, top-$k=20$, and
\texttt{preserve\_thinking=true}.

\paragraph{Context and budgets.}
The Codex configurations use a 262,144-token context window with a 220,000-token
auto-compaction threshold. Task-specific action-decision budgets and client
model-call limits are detailed in Appendix~\ref{app:action-budgets}.

\FloatBarrier
\subsection{Human Evaluation Protocol}
\label{app:human-evaluation}

\begin{figure}[!htbp]
    \centering
    \includegraphics[width=0.96\linewidth,trim=0bp 0bp 0bp 26.4bp,clip]
        {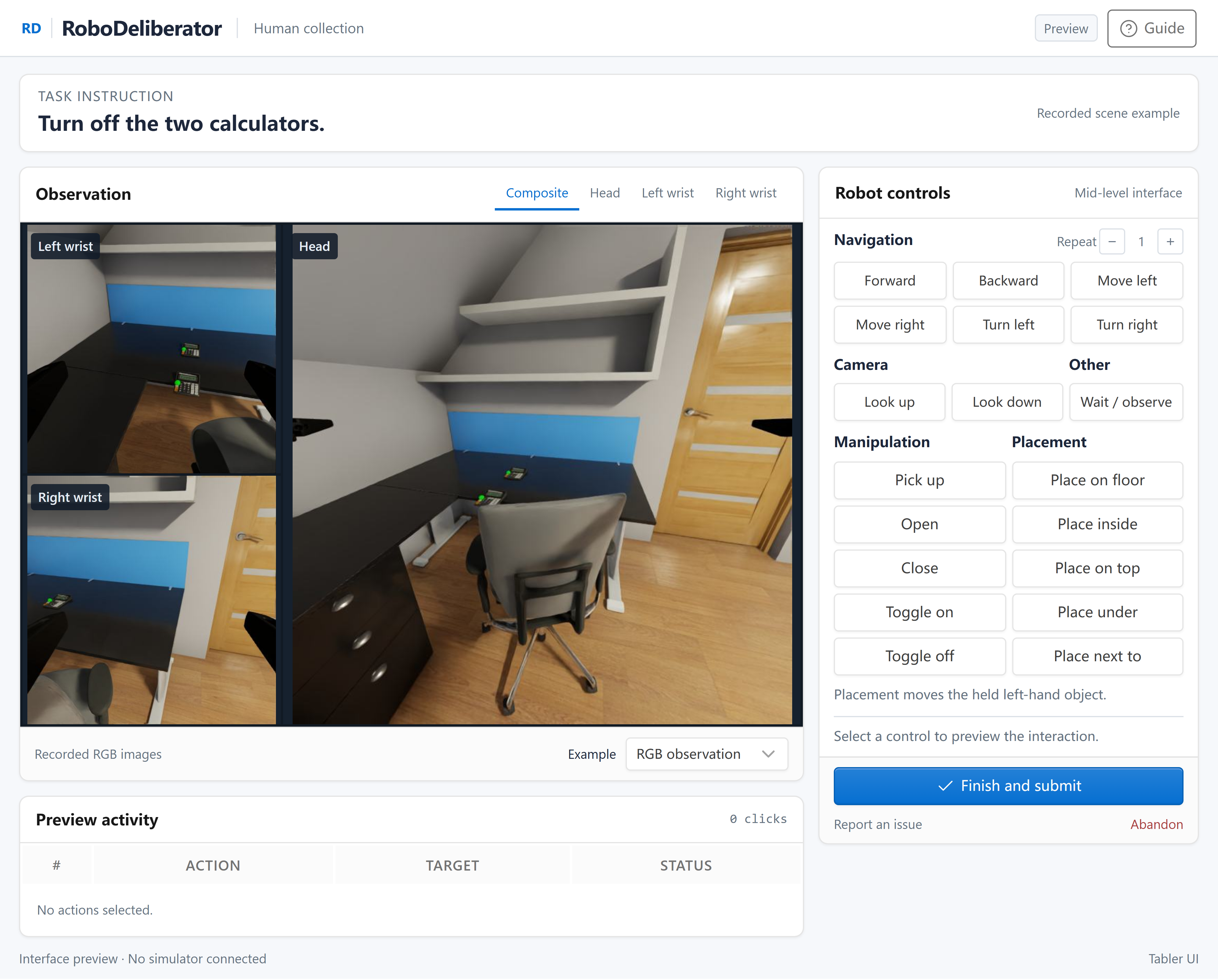}
    \caption{\textbf{Human evaluation web console.} The preview shows a
    calculator task with recorded RGB observations from the head and wrist
    cameras.}
    \label{fig:human-collection-interface}
\end{figure}

At each level (L0, L1, and L2), participants performed the same test tasks as
agents and used the same mid-level actions under the same rules. Participants
read the task instruction and selected actions through a web console. Across all
three levels, the console showed the same head and dual-wrist views available to
agents, along with visual markers for target selection and public action
feedback. Participants had no access to privileged simulator state, and their
trajectories were scored by the same canonical verifier.
Figure~\ref{fig:human-collection-interface} shows the composite camera
view and the controls for selecting mid-level actions.

For each task, we use the outcomes of three distinct participants.
Human (Avg.) averages their binary success outcomes for each task and
then averages the per-task scores with equal weight. Human (Best-of-3)
reports the percentage of tasks completed successfully by at least one
of the three participants.

\FloatBarrier
\subsection{Task-Specific Action Budgets}
\label{app:action-budgets}

Each task has a frozen limit $B_i$ on action decisions. All evaluated systems
on a given task use the same limit. Table~\ref{tab:action-budget-policy}
summarizes the limits used in the reported evaluation. Appendix~\ref{app:decision-accounting}
defines how action decisions are counted.

\begin{table}[!htbp]
\centering
\caption{\textbf{Frozen action-decision limits in the reported evaluation.}
Ranges give the smallest and largest per-task limits within each subset.}
\label{tab:action-budget-policy}
\small
\setlength{\tabcolsep}{7pt}
\renewcommand{\arraystretch}{1.12}
\begin{tabularx}{0.72\linewidth}{@{}X r r@{}}
\toprule
\textbf{Subset} & \textbf{Tasks} & \textbf{Action-decision limit} \\
\midrule
L0   & 100 & 12--72 \\
L1-A &  30 & 100 \\
L1-M &  30 & 12--150 \\
L1-V &  30 & 100 \\
L1-P &  30 & 12--78 \\
L2   &  20 & 35--300 \\
\bottomrule
\end{tabularx}
\end{table}

For L0 and L1-M, limits were set to three times the recorded human reference
length in action segments, clipped to $[12,150]$. This reference uses the
collection protocol's counting unit. Appendix~\ref{app:basic-execution-counting}
defines the basic execution unit used for SEL. L1-A and L1-V use a fixed limit of 100 decisions, L1-P uses frozen per-task
limits spanning 12--78 decisions, and L2 uses $\min(300,5O_i)$, where $O_i$
is the normalized oracle decision count.

\paragraph{Model-call and time limits.}
The frozen task configurations record separate model-call and time limits.
The configured Common Harness model-call caps are $\max(300,10B_i)$ on L0,
$1000$ on L1-A, L1-M, and L1-V, $300$ on L1-P, and $15O_i$ on L2.
The configured task time limits are $3600$\,s on L0 and L1 and $7200$\,s on L2.
Native Codex and Claude Code runs leave \texttt{maximum\_model\_calls} unset.

\subsection{Decision Accounting and Protocol Handling}
\label{app:decision-accounting}

Action-decision budgets, SEL costs, and internal simulation steps use different units:
\begin{itemize}
    \item A \textbf{model request} invokes the model with its current context.
    Its response may update a plan, retrieve public history, or request a robot action.
    \item A \textbf{robot-tool call} invokes \texttt{robot\_action} and receives
    a public result. A Marker request and its subsequent selections are
    separate calls, even when they resolve a single manipulation.
    \item An \textbf{action decision} groups the Marker request, same-action
    selections, and final execution. Switching actions during selection
    counts the pending action and its replacement as two decisions. A repeated
    navigation command also counts as one decision. Budgets and the
    action-decision counts (Appendix~\ref{app:execution-efficiency}) use this unit.
    \item A \textbf{basic execution attempt} is one executor-level operation:
    a $0.15$\,m translation, a $10^{\circ}$ body rotation, or one attempt at
    another mid-level action. SEL uses this unit, including blocked or
    failed operation attempts. A $0.30$\,m translation with \texttt{repeat=3}
    requests six basic attempts within one decision; execution may stop early.
    \item A \textbf{simulator substep} is an internal update within an operation,
    such as a control or settling step. These updates are not counted separately
    in the basic execution cost.
\end{itemize}

Image indices are a separate record of observations. Repeated navigation can
produce several images within one decision, and Marker selection can produce
additional images without completing a new physical action. In the Common
Harness placement example (Appendix~\ref{app:common-execution}), three robot
calls resolve one action decision. Native planning and public-history recall
are not counted as robot-action decisions.

\paragraph{Budget and termination.}
The documented action contract reports \texttt{action\_decisions\_remaining}
in public receipts. A failed attempt can consume a decision: the initial
blocked pick in Appendix~\ref{app:common-text-context} leaves 99 of the
example's 100 decisions. At zero, an already pending Marker action can finish,
but no new action decision can begin. Budget exhaustion then terminates the
episode. The \texttt{done} command requests termination without consuming an
action decision; its invocation can still appear in the robot-tool call log.
For example, the DSH recall trace ends by invoking \texttt{done} at robot call
97 (Appendix~\ref{app:native-recall-case}).

\subsection{Basic Execution Costs and Human References}
\label{app:basic-execution-counting}

\paragraph{Counting rule.}
Using the basic execution unit defined in Appendix~\ref{app:decision-accounting}, $E_i$ and $H_i$ sum all attempted executor-level operations from execution records and public receipts, including blocked or failed attempts.
\begin{itemize}
    \item \textbf{Translation and body rotation.} Each attempted $0.15$\,m translation or $10^{\circ}$ body rotation counts as one step. Longer distances, angles, and repeated commands expand into their constituent increments (e.g., a completed $0.60$\,m move costs four steps, though it counts as one action decision). If execution stops early, only the attempted increments, including the blocked increment, are counted; unattempted increments are excluded.
    \item \textbf{Viewpoint changes and object interactions.} Each attempted \texttt{look\_up}, \texttt{look\_down}, \texttt{pick}, placement (\texttt{place\_on\_top}, \texttt{place\_inside}, \texttt{place\_next\_to}, \texttt{place\_under}, or \texttt{place\_on\_floor}), \texttt{open}, \texttt{close}, \texttt{toggle\_on}, \texttt{toggle\_off}, or \texttt{wait} counts as one step, including unsuccessful attempts.
    \item \textbf{Selection and termination.} Marker requests, candidate queries, and selection-only exchanges cost zero steps (including queries returning no candidates); only the subsequent execution attempt is counted. Termination commands (\texttt{done}), planning, history retrieval, model inference, and invalid outputs rejected before any operation attempt are also excluded.
\end{itemize}

\paragraph{Human reference selection.}
For each task $i$, $H_i>0$ is fixed across evaluated configurations and uses the same basic execution units as $E_i$. Where successful human trajectories are available, we select the smallest observed count as $H_i$. For the one L2 task that none of the three participants completed successfully, we use the mean step count of the unsuccessful human attempts as the reference. These references are distinct from Human (Avg.) and Human (Best-of-3), neither of which supplies an execution cost.

\section{Additional Quantitative Results}
\label{app:additional-results}

The simulation results aggregate task outcomes within each L0, L1, or L2
subset. The supplementary real-robot task cases are reported separately in
Appendix~\ref{app:real-robot}. Appendix~\ref{app:human-evaluation}
defines both human reference metrics across the three task levels.

\subsection{Backbone-Matched Harness Comparisons}
\label{app:paired-harness-comparisons}

Codex changes task success differently across model backbones
(Table~\ref{tab:l1_panel_matrix_accuracy}). On L2, the changes from the Common
Harness are $+5$, $+20$, $+15$, and $+5$ percentage points for GPT-6.1 Terra,
GPT-6.1 Sol, GPT-6 Astra, and GPT-5.6 Sol, respectively. On the 20-task set,
these are net differences of $+1$, $+4$, $+3$, and $+1$ successful tasks.

Within a backbone, harness changes also trade off across capabilities.
For GPT-6.1 Sol, Memory SR increases from 46.67\% to 80.00\%, while Physical
Reasoning SR decreases from 43.33\% to 33.33\%, and a similar shift appears on
GPT-6 Astra (Memory rises from 66.67\% to 90.00\%, while Physical Reasoning
decreases from 86.67\% to 76.67\%). Appendices~\ref{app:native-planning-cases}
and~\ref{app:native-recall-case} show how native agents use planning and recall
tools during execution.

In a paired Terra Memory comparison, 20 tasks were solved by both the Common
Harness (22/30) and Codex (23/30), with two solved only by the Common Harness
and three only by Codex. Across the 20 shared successes, mean basic execution
attempts are 52.25 under the Common Harness versus 35.45 under Codex. On a
swap-and-restore task solved only by the Common Harness, the Codex run
satisfies the terminal placement condition, yet the process verifier flags a
pickup of the protected pen, yielding an overall task failure.

\subsection{Basic Execution Steps on Successful Tasks}
\label{app:successful-basic-steps}

For a system's successful-task set $\mathcal{S}$, Table~\ref{tab:successful-basic-steps} reports $|\mathcal{S}|^{-1}\sum_{i\in\mathcal{S}}E_i$ using the same per-task execution step counts as SEL. Because each entry averages over that configuration's own solved tasks (e.g., 11 L2 tasks for GPT-6.1 Terra + Codex at 48.27 steps vs.\ 12 for GPT-6 Astra + Codex at 78.58 steps), these means differ from the matched-task comparison in Section~\ref{sec:capability-performance} (51.5 vs.\ 91.5 across their 10 shared L2 successes).

\begin{table}[!htbp]
\centering
\small\RoboWeaveTableFont
\caption{\textbf{Mean basic execution steps over successful runs.} Parentheses give the number of successful tasks. A dash indicates zero successful runs.}
\newcommand{\RoboWeaveStepCount}[1]{\makebox[2em][r]{\scriptsize#1}}
\newcommand{\RoboWeaveStepMean}[3][]{#2\,\RoboWeaveStepCount{(#3)\rlap{#1}}}
\newcommand{\RoboWeaveStepZero}{\textemdash\,\RoboWeaveStepCount{}}
\label{tab:successful-basic-steps}
\setlength{\tabcolsep}{4pt}
\renewcommand{\arraystretch}{1.05}
\begin{tabularx}{\textwidth}{@{}l*{6}{>{\raggedleft\arraybackslash}X}@{}}
\toprule
\textbf{Agent system} & \textbf{L0} & \textbf{A} & \textbf{M} & \textbf{V} & \textbf{P} & \textbf{L2} \\
\midrule
\multicolumn{7}{l}{\textit{General-purpose large models}} \\
\RoboWeaveModelIcon{openai}GPT-6.1 Terra & \RoboWeaveStepMean{24.79}{87} & \RoboWeaveStepMean{53.69}{26} & \RoboWeaveStepMean{48.36}{22} & \RoboWeaveStepMean{23.94}{16} & \RoboWeaveStepMean{15.00}{17} & \RoboWeaveStepMean{62.20}{10} \\
\rowcolor{gray!10}
\hspace*{1em}\RoboWeaveModelIcon{codex}+ \textbf{\textit{Codex}} & \RoboWeaveStepMean{26.35}{94} & \RoboWeaveStepMean{38.89}{27} & \RoboWeaveStepMean{40.74}{23} & \RoboWeaveStepMean{35.25}{20} & \RoboWeaveStepMean{16.90}{20} & \RoboWeaveStepMean{48.27}{11} \\
\RoboWeaveModelIcon{openai}GPT-6.1 Sol & \RoboWeaveStepMean{28.42}{77} & \RoboWeaveStepMean{36.92}{24} & \RoboWeaveStepMean{66.07}{14} & \RoboWeaveStepMean{12.13}{8} & \RoboWeaveStepMean{11.15}{13} & \RoboWeaveStepMean{79.20}{5} \\
\rowcolor{gray!10}
\hspace*{1em}\RoboWeaveModelIcon{codex}+ \textbf{\textit{Codex}} & \RoboWeaveStepMean{23.86}{80} & \RoboWeaveStepMean{47.14}{29} & \RoboWeaveStepMean{43.13}{24} & \RoboWeaveStepMean{29.94}{18} & \RoboWeaveStepMean{14.90}{10} & \RoboWeaveStepMean{66.56}{9} \\
\RoboWeaveModelIcon{openai}GPT-6 Astra & \RoboWeaveStepMean{24.92}{88} & \RoboWeaveStepMean{31.19}{27} & \RoboWeaveStepMean{61.80}{20} & \RoboWeaveStepMean{32.71}{22} & \RoboWeaveStepMean{14.65}{26} & \RoboWeaveStepMean{60.22}{9} \\
\rowcolor{gray!10}
\hspace*{1em}\RoboWeaveModelIcon{codex}+ \textbf{\textit{Codex}} & \RoboWeaveStepMean{27.75}{95} & \RoboWeaveStepMean{44.41}{27} & \RoboWeaveStepMean{45.93}{27} & \RoboWeaveStepMean{35.92}{25} & \RoboWeaveStepMean{14.00}{23} & \RoboWeaveStepMean{78.58}{12} \\
\RoboWeaveModelIcon{openai}GPT-5.6 Sol & \RoboWeaveStepMean{28.43}{69} & \RoboWeaveStepMean{65.90}{21} & \RoboWeaveStepMean{53.31}{13} & \RoboWeaveStepMean{44.00}{8} & \RoboWeaveStepMean{10.33}{9} & \RoboWeaveStepMean{82.20}{5} \\
\rowcolor{gray!10}
\hspace*{1em}\RoboWeaveModelIcon{codex}+ \textbf{\textit{Codex}} & \RoboWeaveStepMean{24.31}{71} & \RoboWeaveStepMean{38.91}{22} & \RoboWeaveStepMean{33.67}{21} & \RoboWeaveStepMean{57.00}{8} & \RoboWeaveStepMean{12.90}{10} & \RoboWeaveStepMean{34.83}{6} \\
\rowcolor{gray!10}
\RoboWeaveModelIcon{claude}Opus 5.5 + \mbox{\textbf{\textit{Claude Code}}} & \RoboWeaveStepMean{27.94}{89} & \RoboWeaveStepMean{32.19}{27} & \RoboWeaveStepMean{63.92}{26} & \RoboWeaveStepMean{26.47}{17} & \RoboWeaveStepMean{16.33}{18} & \RoboWeaveStepMean{93.78}{9} \\
\RoboWeaveModelIcon{gemini}Gemini-3.8-Flash & \RoboWeaveStepMean{24.94}{51} & \RoboWeaveStepMean{59.71}{24} & \RoboWeaveStepMean{70.30}{20} & \RoboWeaveStepMean{42.30}{10} & \RoboWeaveStepMean{19.00}{13} & \RoboWeaveStepMean{103.75}{4} \\
\RoboWeaveModelIcon{deepseek}DeepSeek-V4.1-Flash & \RoboWeaveStepMean{28.12}{57} & \RoboWeaveStepMean{61.84}{19} & \RoboWeaveStepMean{23.73}{11} & \RoboWeaveStepMean{59.83}{12} & \RoboWeaveStepMean{52.90}{10} & \RoboWeaveStepMean{89.33}{3} \\
\RoboWeaveModelIcon{deepseek}DeepSeek-V4.1-Flash-1017 & \RoboWeaveStepMean{21.69}{52} & \RoboWeaveStepMean{67.74}{19} & \RoboWeaveStepMean{36.00}{7} & \RoboWeaveStepMean{35.62}{13} & \RoboWeaveStepMean{23.57}{7} & \RoboWeaveStepMean{50.50}{2} \\
\rowcolor{gray!10}
\hspace*{1em}\RoboWeaveModelIcon{deepseek_harness}+ \mbox{\textbf{\textit{DeepSeek Harness}}} & \RoboWeaveStepMean{34.71}{69} & \RoboWeaveStepMean{62.39}{23} & \RoboWeaveStepMean{47.27}{11} & \RoboWeaveStepMean{53.40}{15} & \RoboWeaveStepMean{32.07}{14} & \RoboWeaveStepMean{132.67}{6} \\
\RoboWeaveModelIcon{glm}GLM-5.3-Flash & \RoboWeaveStepMean{22.46}{52} & \RoboWeaveStepMean{68.88}{16} & \RoboWeaveStepMean{33.00}{11} & \RoboWeaveStepMean{23.29}{14} & \RoboWeaveStepMean{16.00}{7} & \RoboWeaveStepMean{44.67}{3} \\
\RoboWeaveModelIcon{qwen}Qwen3.8-Max & \RoboWeaveStepMean{14.04}{47} & \RoboWeaveStepMean{41.94}{19} & \RoboWeaveStepMean{46.40}{10} & \RoboWeaveStepMean{30.67}{15} & \RoboWeaveStepMean{17.63}{16} & \RoboWeaveStepMean{42.20}{5} \\
\RoboWeaveModelIcon{qwen}Qwen3.8-27B & \RoboWeaveStepMean{9.15}{39} & \RoboWeaveStepMean{26.33}{15} & \RoboWeaveStepMean{5.33}{3} & \RoboWeaveStepMean{22.60}{5} & \RoboWeaveStepMean{28.75}{4} & \RoboWeaveStepMean{27.25}{4} \\
\RoboWeaveModelIcon{qwen}Qwen3.5-122B-A10B & \RoboWeaveStepMean{2.26}{23} & \RoboWeaveStepMean{21.00}{10} & \RoboWeaveStepMean{3.00}{1} & \RoboWeaveStepMean{7.00}{2} & \RoboWeaveStepMean{15.00}{4} & \RoboWeaveStepZero \\
\midrule
\multicolumn{7}{l}{\textit{General-purpose small models}} \\
\RoboWeaveModelIcon{qwen}Qwen3.5-4B & \RoboWeaveStepMean{3.60}{15} & \RoboWeaveStepMean{3.67}{3} & \RoboWeaveStepMean{3.00}{1} & \RoboWeaveStepMean{5.67}{3} & \RoboWeaveStepZero & \RoboWeaveStepZero \\
\RoboWeaveModelIcon{qwen}Qwen3.5-9B & \RoboWeaveStepMean{4.63}{16} & \RoboWeaveStepMean{8.80}{5} & \RoboWeaveStepZero & \RoboWeaveStepMean{23.00}{1} & \RoboWeaveStepMean{17.00}{1} & \RoboWeaveStepZero \\
\midrule
\multicolumn{7}{l}{\textit{Embodied foundation models}} \\
\RoboWeaveModelIcon{embodied_r15}Embodied-R1.5 & \RoboWeaveStepMean{3.33}{6} & \RoboWeaveStepZero & \RoboWeaveStepZero & \RoboWeaveStepZero & \RoboWeaveStepZero & \RoboWeaveStepZero \\
\RoboWeaveModelIcon{nvidia}Cosmos3-Nano & \RoboWeaveStepMean{3.80}{10} & \RoboWeaveStepMean{2.00}{1} & \RoboWeaveStepZero & \RoboWeaveStepMean{11.00}{3} & \RoboWeaveStepZero & \RoboWeaveStepZero \\
\RoboWeaveModelIcon{nvidia}Cosmos3-Super & \RoboWeaveStepMean{8.50}{16} & \RoboWeaveStepMean{9.00}{2} & \RoboWeaveStepMean{14.00}{1} & \RoboWeaveStepMean{8.33}{3} & \RoboWeaveStepMean{15.00}{1} & \RoboWeaveStepZero \\
\RoboWeaveModelIcon{rynnbrain}RynnBrain1.1-9B & \RoboWeaveStepMean{3.29}{14} & \RoboWeaveStepMean{2.00}{2} & \RoboWeaveStepZero & \RoboWeaveStepMean{3.00}{1} & \RoboWeaveStepMean{15.00}{1} & \RoboWeaveStepZero \\
\RoboWeaveModelIcon{rynnbrain}RynnBrain1.1-122B-A10B & \RoboWeaveStepMean{7.21}{24} & \RoboWeaveStepMean{39.43}{7} & \RoboWeaveStepMean{4.75}{4} & \RoboWeaveStepMean{11.75}{4} & \RoboWeaveStepMean{9.33}{3} & \RoboWeaveStepZero \\
\bottomrule
\end{tabularx}
\end{table}

\clearpage
\subsection{Action-Decision Counts}
\label{app:execution-efficiency}

Table~\ref{tab:l1-panel-matrix-aas} reports Average Action Steps (AAS), which
averages action decisions over all recorded episodes (both successful and failed)
and can therefore be low when a system terminates early. For example, all 20 L2
runs behind the Cosmos3-Super mean ended in failure. For Human, AAS reports the
collection protocol's action segments rather than the basic-step reference $H_i$
used by SEL (Appendix~\ref{app:basic-execution-counting}).

\begin{table*}[!htbp]
\centering
\small\RoboWeaveTableFont
\caption{\textbf{Average action steps across RoboDeliberator.} Means cover all recorded runs (successful and failed).}
\label{tab:l1-panel-matrix-aas}
\vspace{0.4em}
\setlength{\tabcolsep}{4pt}
\renewcommand{\arraystretch}{1.15}
\begin{tabular}{@{}l c cccc c@{}}
\toprule
\multirow{2}{*}{\textbf{Agent system}} & \multirow{2}{*}{\textbf{L0} (100)} & \multicolumn{4}{c}{\textbf{L1}} & \multirow{2}{*}{\textbf{L2} (20)} \\
\cmidrule(lr){3-6}
& & \textbf{L1-A} (30) & \textbf{L1-M} (30) & \textbf{L1-V} (30) & \textbf{L1-P} (30) & \\
\midrule
\multicolumn{7}{l}{\textit{General-purpose large models}} \\
\RoboWeaveModelIcon{openai}GPT-6.1 Terra & 8.75 & 23.03 & 19.43 & 13.57 & 11.23 & 41.50 \\
\rowcolor{gray!10}
\hspace*{1em}\RoboWeaveModelIcon{codex}+ \textbf{\textit{Codex}} & 9.51 & 19.67 & 17.70 & 14.10 & 13.03 & 27.25 \\
\RoboWeaveModelIcon{openai}GPT-6.1 Sol & 11.59 & 16.93 & 26.80 & 18.30 & 10.03 & 60.50 \\
\rowcolor{gray!10}
\hspace*{1em}\RoboWeaveModelIcon{codex}+ \textbf{\textit{Codex}} & 11.30 & 15.87 & 20.97 & 17.57 & 14.17 & 42.30 \\
\RoboWeaveModelIcon{openai}GPT-6 Astra & 9.82 & 15.13 & 20.80 & 13.90 & 9.10 & 47.65 \\
\rowcolor{gray!10}
\hspace*{1em}\RoboWeaveModelIcon{codex}+ \textbf{\textit{Codex}} & 9.54 & 16.00 & 17.97 & 13.33 & 9.93 & 35.75 \\
\RoboWeaveModelIcon{openai}GPT-5.6 Sol & 12.33 & 26.83 & 27.13 & 18.87 & 10.31 & 73.20 \\
\rowcolor{gray!10}
\hspace*{1em}\RoboWeaveModelIcon{codex}+ \textbf{\textit{Codex}} & 13.30 & 25.97 & 26.30 & 16.77 & 9.70 & 64.65 \\
\rowcolor{gray!10}
\RoboWeaveModelIcon{claude}Opus 5.5 + \mbox{\textbf{\textit{Claude Code}}} & 8.98 & 18.60 & 22.97 & 14.23 & 10.20 & 28.79 \\
\RoboWeaveModelIcon{gemini}Gemini-3.8-Flash & 9.15 & 23.47 & 27.23 & 20.13 & 12.53 & 54.10 \\
\RoboWeaveModelIcon{deepseek}DeepSeek-V4.1-Flash & 17.01 & 48.43 & 27.97 & 33.63 & 23.73 & 48.90 \\
\RoboWeaveModelIcon{deepseek}DeepSeek-V4.1-Flash-1017 & 14.63 & 27.73 & 22.23 & 22.40 & 13.90 & 54.05 \\
\rowcolor{gray!10}
\hspace*{1em}\RoboWeaveModelIcon{deepseek_harness}+ \mbox{\textbf{\textit{DeepSeek Harness}}} & 14.51 & 31.50 & 29.27 & 27.45 & 19.07 & 53.20 \\
\RoboWeaveModelIcon{glm}GLM-5.3-Flash & 15.17 & 42.70 & 25.93 & 28.73 & 14.93 & 57.05 \\
\RoboWeaveModelIcon{qwen}Qwen3.8-Max & 16.60 & 29.53 & 15.80 & 22.23 & 12.90 & 44.90 \\
\RoboWeaveModelIcon{qwen}Qwen3.8-27B & 16.14 & 32.93 & 24.53 & 35.73 & 14.77 & 68.25 \\
\RoboWeaveModelIcon{qwen}Qwen3.5-122B-A10B & 19.57 & 49.57 & 33.27 & 46.53 & 21.43 & 75.90 \\
\midrule
\multicolumn{7}{l}{\textit{General-purpose small models}} \\
\RoboWeaveModelIcon{qwen}Qwen3.5-4B & 21.24 & 65.70 & 31.73 & 52.80 & 22.47 & 87.05 \\
\RoboWeaveModelIcon{qwen}Qwen3.5-9B & 19.95 & 77.03 & 39.83 & 54.07 & 24.40 & 97.30 \\
\midrule
\multicolumn{7}{l}{\textit{Embodied foundation models}} \\
\RoboWeaveModelIcon{embodied_r15}Embodied-R1.5 & 13.41 & 44.83 & 23.77 & 28.10 & 11.47 & 41.80 \\
\RoboWeaveModelIcon{nvidia}Cosmos3-Nano & 18.43 & 29.93 & 16.93 & 23.53 & 10.93 & 20.00 \\
\RoboWeaveModelIcon{nvidia}Cosmos3-Super & 16.13 & 31.03 & 12.93 & 25.07 & 8.07 & 19.45 \\
\RoboWeaveModelIcon{rynnbrain}RynnBrain1.1-9B & 15.25 & 34.63 & 22.27 & 28.73 & 6.13 & 37.00 \\
\RoboWeaveModelIcon{rynnbrain}RynnBrain1.1-122B-A10B & 18.43 & 50.00 & 32.00 & 46.38 & 19.27 & 53.00 \\
\midrule
\rowcolor{blue!5}
\RoboWeaveModelIcon{human}Human & 7.32 & 6.24 & 13.24 & 8.22 & 10.02 & 55.80 \\
\bottomrule
\end{tabular}
\par\smallskip
\raggedright Because failed runs can terminate early, average action decisions are descriptive and should be read alongside SR and SEL in Table~\ref{tab:l1_panel_matrix_accuracy}. Eight cells average over $N-1$ available action-step records (Gemini-3.8-Flash L0: 99/100; GPT-6 Astra V, GPT-5.6 Sol P, DeepSeek Harness V, Cosmos3-Super M and P, and RynnBrain1.1-122B-A10B V: 29/30; Opus 5.5 + Claude Code L2: 19/20); all binary task outcomes remain complete and SR denominators are unchanged.
\end{table*}

\subsection{Aggregation and Reporting Notes}
\label{app:independent-supplementary-reruns}

Across all benchmark subsets, SR and SEL use fixed full-subset denominators
(100 for L0, 30 for each L1 subset, and 20 for L2), while success-conditioned
step means (Table~\ref{tab:successful-basic-steps}) average over each
configuration's solved tasks. Within L1-P, scores aggregate across the
constituent placement and support partitions weighted by task count. Together,
Table~\ref{tab:successful-basic-steps} and Table~\ref{tab:l1-panel-matrix-aas}
provide complementary views of execution length (successful basic attempts vs.\
all-run action decisions), while SEL in Table~\ref{tab:l1_panel_matrix_accuracy}
combines completion and efficiency into a single normalized metric.

\subsection{Execution Costs Across Terra + Codex Runs}
\label{app:terra-supplementary-evaluations}

Across three recorded \texttt{medium}-effort runs of GPT-6.1 Terra with Codex
on 210 benchmark tasks (100 L0, 30 each for A, M, and P, and 20 L2), overall SR
remains tightly clustered at 76.67\% (161/210 in an initial run, with 9/20 on
L2), 77.14\% (162/210 in run~1), and 75.71\% (159/210 in run~2).
Table~\ref{tab:terra-supplementary-evaluations} compares the two subsequent
\texttt{medium} runs with complete execution-cost logs, using the same
task-specific human references $H_i$, basic execution counting rule, and full
subset denominators as the primary evaluation.

\begin{table}[!htbp]
\centering
\small\RoboWeaveTableFont
\caption{\textbf{Repeated \texttt{medium}-effort Terra + Codex evaluations.} Cross-run comparison of SR, SEL, and mean basic execution attempts over successful tasks ($\bar E_{\mathrm{succ}}$). SR and SEL are percentages.}
\label{tab:terra-supplementary-evaluations}
\setlength{\tabcolsep}{6pt}
\renewcommand{\arraystretch}{1.15}
\begin{tabular}{@{}l rrr rrr@{}}
\toprule
& \multicolumn{3}{c}{\textbf{Medium run 1}} & \multicolumn{3}{c}{\textbf{Medium run 2}} \\
\cmidrule(lr){2-4}\cmidrule(lr){5-7}
\textbf{Subset} & \textbf{SR} ($n$) & \textbf{SEL} & $\bar E_{\mathrm{succ}}$ & \textbf{SR} ($n$) & \textbf{SEL} & $\bar E_{\mathrm{succ}}$ \\
\midrule
L0 (100) & 87.00\,{\scriptsize(87)} & 73.53 & 24.67 & 92.00\,{\scriptsize(92)} & 78.59 & 26.85 \\
A (30) & 86.67\,{\scriptsize(26)} & 63.49 & 35.69 & 86.67\,{\scriptsize(26)} & 59.63 & 38.46 \\
M (30) & 86.67\,{\scriptsize(26)} & 70.88 & 43.85 & 73.33\,{\scriptsize(22)} & 60.31 & 45.59 \\
P (30) & 40.00\,{\scriptsize(12)} & 30.61 & 13.67 & 26.67\,{\scriptsize(8)} & 24.17 & 5.50 \\
L2 (20) & 55.00\,{\scriptsize(11)} & 37.85 & 40.27 & 55.00\,{\scriptsize(11)} & 42.06 & 37.64 \\
\bottomrule
\end{tabular}
\par\smallskip
\raggedright Parentheses after subset names give task counts; parentheses after SR give successful-task counts $n$.
\end{table}

On L2, the two \texttt{medium} runs produce identical binary outcomes across
all 20 tasks, with the same 11 successes and 9 failures. Their execution costs
nevertheless differ: four successful tasks use fewer basic attempts in run~2,
three use more, and four are unchanged, shifting mean execution length from
40.27 to 37.64 basic attempts and SEL from 37.85\% to 42.06\%.

\clearpage

\section{Qualitative Episode Examples}
\label{app:episode-trajectories}

This section follows task execution through public interaction traces,
complementing the aggregate results in Appendix~\ref{app:additional-results}
and the native-tool examples in Appendix~\ref{app:native-harnesses}. Read each
task instruction together with the observations, action requests, selections,
and receipts; a single manipulation can span several displayed calls.

\subsection{L0 Basic Interaction Examples}
\label{app:basic-examples}

\begin{figure*}[!htbp]
    \centering
    \includegraphics[width=0.93\linewidth]{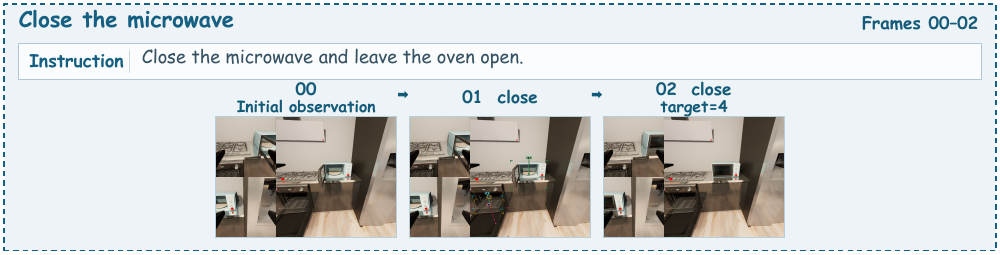}
    \caption{\textbf{L0 Basic Interaction: Closing the Microwave.}
    The agent requests candidates for \texttt{close}, selects the microwave
    (C4), and closes it while leaving the oven open.}
    \label{fig:app-l0-close-microwave}
\end{figure*}

\begin{figure*}[!htbp]
    \centering
    \includegraphics[width=0.93\linewidth]{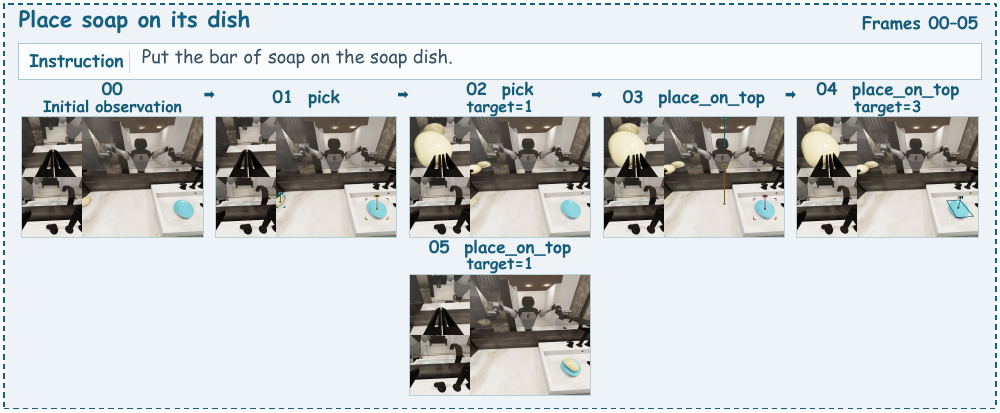}
    \caption{\textbf{L0 Basic Interaction: Placing Soap on Its Dish.}
    The agent selects and picks up the bar of soap, identifies the soap dish as
    the placement target, and places the soap on the dish.}
    \label{fig:app-l0-place-soap-on-dish}
\end{figure*}

The two L0 examples illustrate closing a specified articulated object and
placing an acquired object on its designated support
(Figures~\ref{fig:app-l0-close-microwave} and
\ref{fig:app-l0-place-soap-on-dish}).

\clearpage

\subsection{L1 Capability-Focused Examples}
\label{app:focused-examples}

\begin{figure*}[!htbp]
    \centering
    \includegraphics[width=0.93\linewidth]{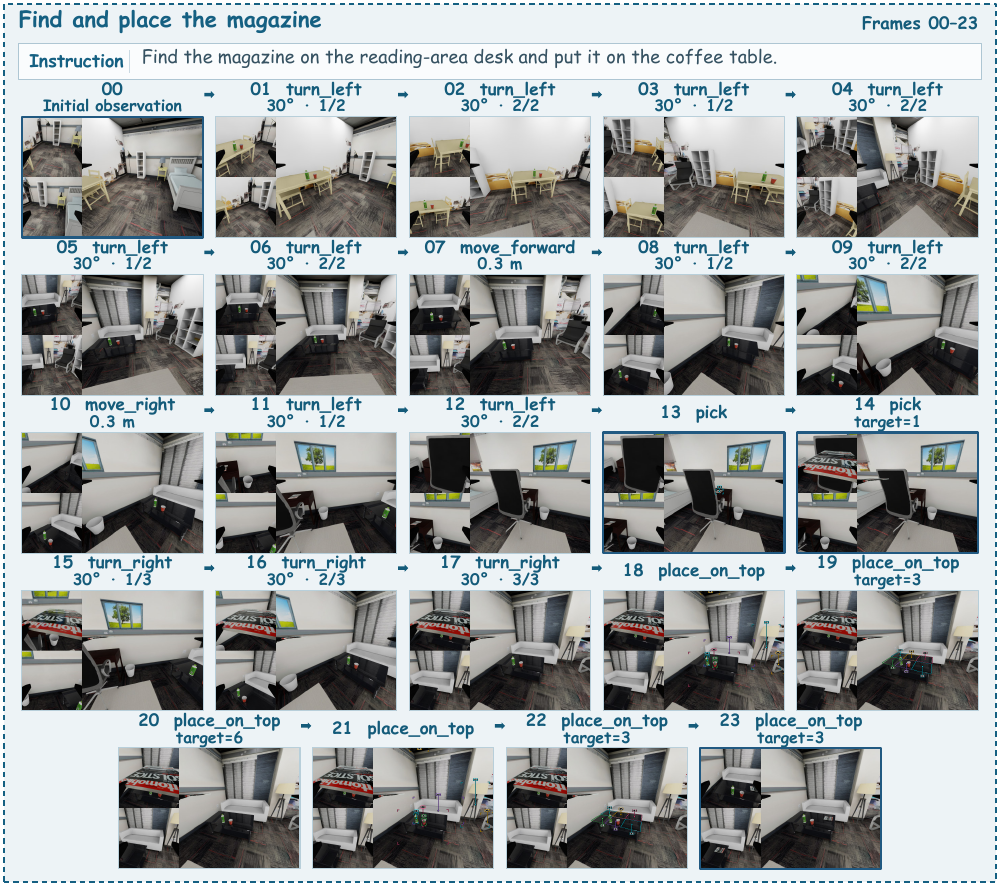}
    \caption{\textbf{L1-A: Active Information Acquisition.}
    The agent changes viewpoint and position to locate the magazine on the
    reading-area desk, picks it up, and places it on the coffee table. The
    trajectory also records blocked navigation and a placement collision that
    must be handled during execution.}
    \label{fig:app-l1a-active-information-acquisition}
\end{figure*}

\begin{figure*}[!htbp]
    \centering
    \includegraphics[width=0.93\linewidth]{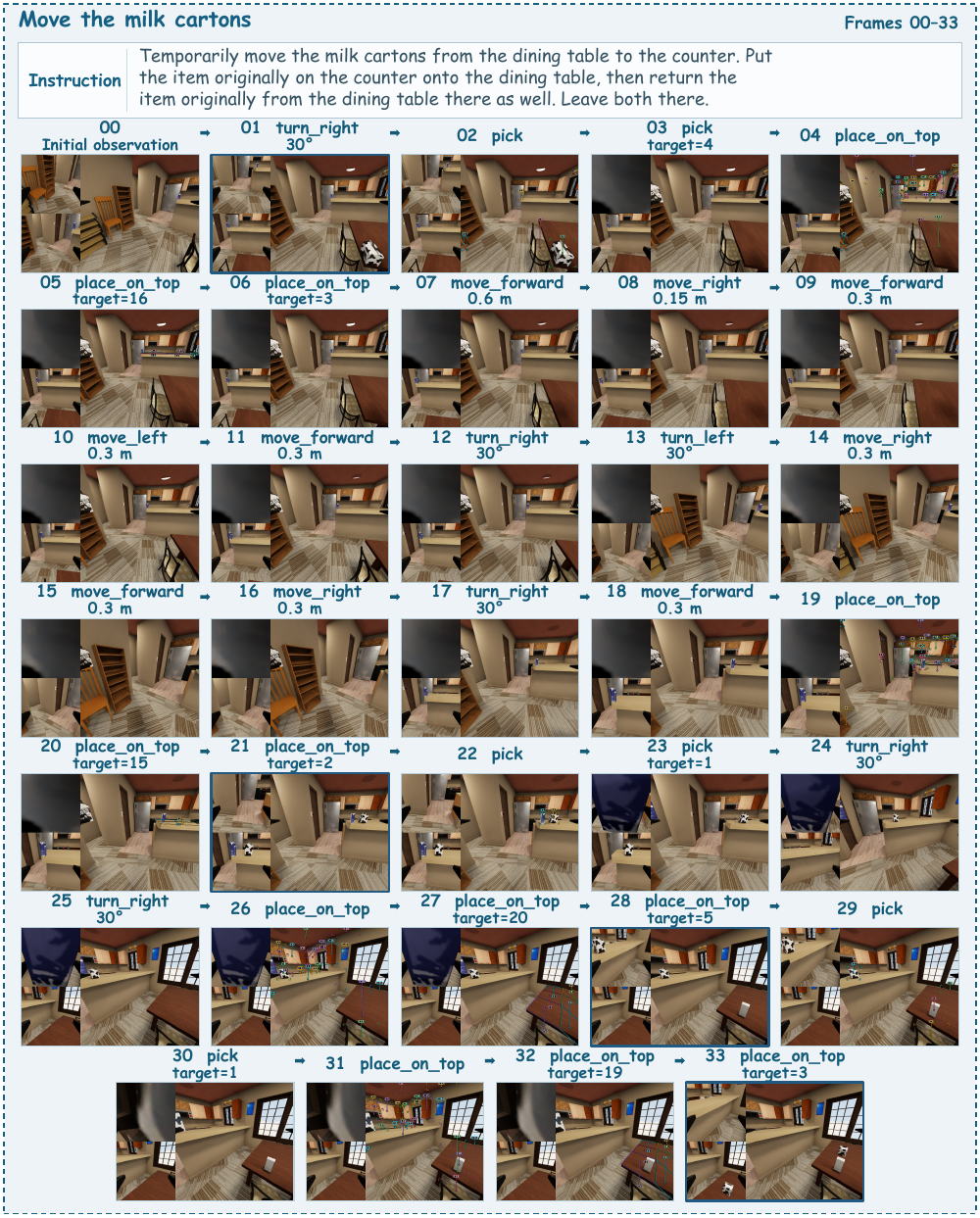}
    \caption{\textbf{L1-M: Memory.}
    The instruction refers to the milk cartons by their original locations
    while requiring intermediate moves between the dining table and counter.
    The trajectory shows the moves and the navigation and placement
    difficulties encountered during execution. Tracking the original roles
    is the intended memory demand of this task.}
    \label{fig:app-l1m-memory}
\end{figure*}

\begin{figure*}[!htbp]
    \centering
    \includegraphics[width=0.93\linewidth]{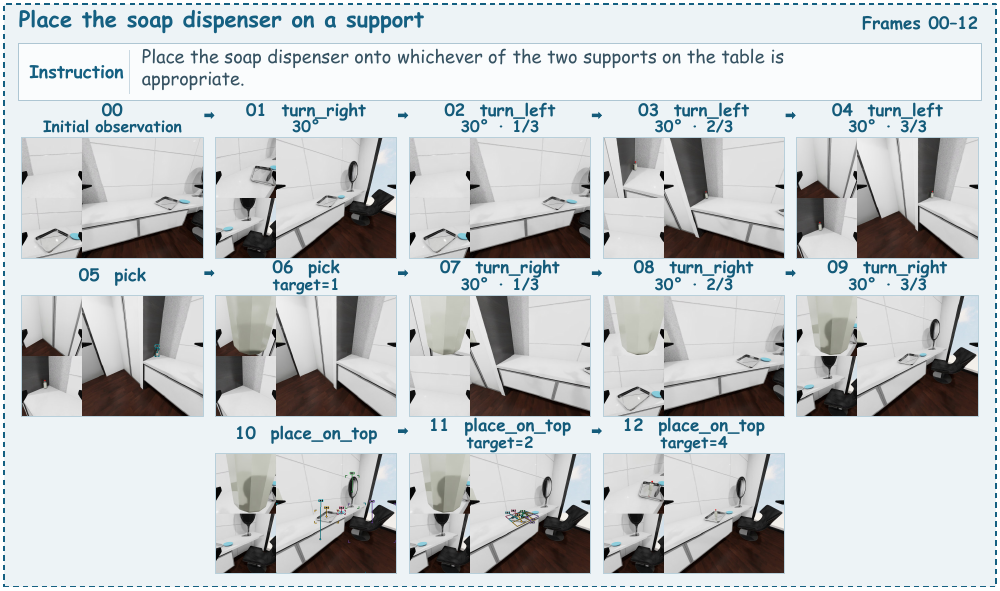}
    \caption{\textbf{L1-P: Physical Reasoning.}
    The agent turns to inspect the scene, picks up the soap dispenser, and
    places it on the selected support.}
    \label{fig:app-l1p-physical-reasoning}
\end{figure*}

\begin{figure*}[!htbp]
    \centering
    \includegraphics[width=0.93\linewidth]{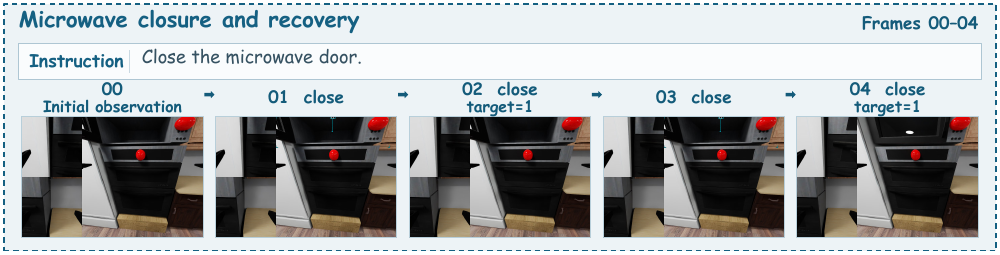}
    \caption{\textbf{L1-V: Verification and Recovery.}
    After the first closing action, a post-action reset reopens the microwave door.
    The agent must inspect the resulting state and close the door again rather
    than assuming that the first action completed the task.}
    \label{fig:app-l1v-verification-recovery}
\end{figure*}

The following L1 traces illustrate evidence seeking (A; Figure~\ref{fig:app-l1a-active-information-acquisition}), original-role
tracking (M; Figure~\ref{fig:app-l1m-memory}), support selection (P; Figure~\ref{fig:app-l1p-physical-reasoning}), and inspection after an altered outcome
(V; Figure~\ref{fig:app-l1v-verification-recovery}). Native plan updates during a magazine transfer appear in Figure~\ref{fig:codex-plan-case}.

\clearpage

\subsection{L2 Memory and Verification Example}
\label{app:l2-current-condition-example}

The calculator task provides a concrete L2 dependency declared in its frozen
M+V composition contract. The initially on calculator must stay on while the
agent starts the initially off backup. The agent may turn off the original
only while the backup is currently on, and must finish with both off. The
initial states establish the two devices' roles; subsequent actions must
preserve these identities while checking a changing prerequisite. After the
\texttt{backup\_ready} milestone, a predefined post-action reset turns the
backup off. Thus, an earlier \texttt{completed} receipt cannot by itself
establish that it remains on.

In the selected Claude Code episode, call 7 reports successful activation of
the backup. The next \texttt{toggle\_off} request lists only the original
calculator. The agent checks \texttt{toggle\_on} candidates instead, reactivates
the backup at call 10, and obtains both calculators as new
\texttt{toggle\_off} candidates at call 11. It then turns off the original and
the backup in that order. The episode achieves canonical task and process satisfaction after the
reset, using 10 action decisions and 14 robot-tool calls within a budget
of 40. Candidate membership supplies the public device-state cue for checking
the prerequisite under the declared dependency.

In a separate Codex--Terra execution of
the same task, the original is switched off while the backup is not on.
Both devices eventually end off, but the process check records the earlier
prerequisite violation. This contrast shows why a terminal world-state goal
and the full task contract can yield different outcomes.

\subsection{Failure Analysis and Trajectory Examples}
\label{app:behavioral-evidence}

Across the 24 evaluated configurations (5,760 runs), 3,281 episodes ended unsuccessfully; among 2,210 audited failure episodes, Figure~\ref{fig:failure_analysis} reports the 1,240 deduplicated runs with an identified primary agent behavior error (one label per run). The three behavioral analyses in Section~\ref{sec:failure-analysis} cover the following cohorts:
\begin{itemize}
    \item \textbf{Main agent panel (Figure~\ref{fig:failure_analysis}, 1,240 runs):} 371 runs at L0 and 614 at L1 across 19 configurations, plus 255 runs at L2 across all 24 configurations. Identical retries are the most frequent label (362/1,240; 29.2\%).
    \item \textbf{Paired harness set (Table~\ref{tab:paired-harness-failures}, 529 runs):} a subset of the 1,240-run panel drawn from the ten paired Common versus native configurations across five backbones (296 Common and 233 native failures).
    \item \textbf{Embodied failure set (Table~\ref{tab:embodied-foundation-failures}, 300 runs):} a stratified sample across the five embodied models drawn from 473 behavior-attributed failure runs; it shares 137 runs with the 1,240-run panel (54 at L0, 69 at L1, and 14 at L2) and is evaluated within its 300-run denominator.
\end{itemize}

For the human panel, we analyzed 30 failure episodes with clear behavioral
evidence and distinct task instruction IDs, including 11 episodes from L0, 15
from L1, and four from L2, assigning one primary label per episode. Errors in
object or device selection and in placement or spatial relations account
for 16 of these episodes (53.3\%). Seven involve violations of process
constraints (23.3\%).

\paragraph{Trajectory examples.}
In a representative L0 failure, the agent correctly identified
a cork on a bathroom counter. Its final attempts to pick up the cork from
the same position all returned \texttt{out\_of\_reach}, and it exhausted
its action budget. In a human failure episode from the plotted sample,
the operator picked up a newspaper and placed it on the correct desk.
The task required a notebook. The placement completed, but the task goal remained
unmet.

\paragraph{Paired-harness failure breakdown (529 confirmed errors).}
Table~\ref{tab:paired-harness-failures} summarizes the 529 confirmed primary
behavioral errors across the ten paired configurations of five models
discussed in Finding~2 (Section~\ref{sec:failure-analysis}). Native harnesses
reduce total errors by 21\% (from 296 to 233), led by a 45\% drop in identical
retries after blocked calls (from 42 to 23) and a 24\% drop in target or
placement errors (from 107 to 81). In contrast, ordering, omission, or count
errors decrease by only two cases (26 to 24), and target or placement errors
still account for 34.8\% of native failures.

\begin{table}[!htbp]
\centering
\small\RoboWeaveTableFont
\caption{\textbf{Confirmed primary behavioral errors across ten paired Common vs.\ native configurations (529 errors).} Percentages give each category's share within its own group.}
\label{tab:paired-harness-failures}
\setlength{\tabcolsep}{6pt}
\renewcommand{\arraystretch}{1.15}
\begin{tabularx}{\textwidth}{@{}X r r r r@{}}
\toprule
\textbf{Primary error category} & \textbf{Common} & \textbf{Native} & \textbf{Change} & \textbf{Share (Common $\rightarrow$ Native)} \\
\midrule
Target or placement error & 107 & 81 & $-26$ ($-24\%$) & 36.1\% $\rightarrow$ 34.8\% \\
Identical retries after blocked call & 42 & 23 & $-19$ ($-45\%$) & 14.2\% $\rightarrow$ 9.9\% \\
Unrecovered after intervention & 51 & 40 & $-11$ ($-22\%$) & 17.2\% $\rightarrow$ 17.2\% \\
Premature termination (early stop) & 43 & 34 & $-9$ ($-21\%$) & 14.5\% $\rightarrow$ 14.6\% \\
Ordering, omission, or count error & 26 & 24 & $-2$ ($-8\%$) & 8.8\% $\rightarrow$ 10.3\% \\
Protection constraint violation & 17 & 25 & $+8$ ($+47\%$) & 5.7\% $\rightarrow$ 10.7\% \\
Other & 10 & 6 & $-4$ ($-40\%$) & 3.4\% $\rightarrow$ 2.6\% \\
\midrule
\textbf{Total confirmed errors} & \textbf{296} & \textbf{233} & \textbf{$-63$ ($-21\%$)} & \\
\bottomrule
\end{tabularx}
\end{table}

Three paired trajectories illustrate this contrast between explicit blocked
feedback and nominal \texttt{completed} receipts:
\begin{itemize}
    \item \textbf{Blocked feedback recovery (GPT-6 Astra, L1 backup calculator handoff).}
    Both configurations receive \texttt{no\_selectable\_candidates} on their initial
    \texttt{toggle\_on} call. The Common run repeats the identical call 27 times in place
    until budget exhaustion, whereas Codex shifts left, backs up $0.3\,\mathrm{m}$ after a
    navigation block, shifts left again to obtain candidates, and completes the handoff.
    \item \textbf{Target selection behind \texttt{completed} (DeepSeek-V4.1-Flash-1017, L0 narrow milk carton).}
    Both runs grasp the narrow milk carton and receive \texttt{completed} on placement,
    but the Common run places it on the wooden bookshelf (failing the task) whereas
    DeepSeek Harness places it on the dining table (completing the task).
    \item {\interlinepenalty=10000 \textbf{Cross-view identity and count tracking (DeepSeek-V4.1-Flash-1017, L1 dual calculators).}
    All four toggle actions return \texttt{completed} in both runs, yet process logs show
    both configurations toggle the same calculator twice rather than toggling each device once,
    even though the native run describes the second target as the other calculator.\par}
\end{itemize}

\paragraph{Embodied foundation model failure breakdown (300 stratified episodes).}
Table~\ref{tab:embodied-foundation-failures} details the 300 stratified failure
episodes analyzed in Finding~3 (Section~\ref{sec:failure-analysis}), sampled
from 473 behavior-attributed runs across the five embodied foundation models.
Smaller models stall primarily in navigation recovery (70.8\% in Cosmos3-Nano,
42.2\% in Embodied-R1.5, and 26.2\% in RynnBrain1.1-9B). Larger models largely
overcome stuck navigation (12.2\% in Cosmos3-Super and 3.1\% in
RynnBrain1.1-122B-A10B), but failures shift to entity selection (46.3\% and
44.6\%) alongside persistent precondition and constraint errors.
Under the Common Harness, embodied models receive full tool schemas and JSON
selection examples.

\begin{table}[!htbp]
\centering
\small\RoboWeaveTableFont
\caption{\textbf{Stratified failure breakdown across five embodied foundation models (300 episodes).} Top: overall category counts and shares. Bottom: per-model episode counts.}
\label{tab:embodied-foundation-failures}
\setlength{\tabcolsep}{4.5pt}
\renewcommand{\arraystretch}{1.15}
\begin{tabularx}{\textwidth}{@{}X r r >{\raggedright\arraybackslash}p{0.46\textwidth}@{}}
\toprule
\textbf{Primary failure category} & \textbf{Count} & \textbf{Share} & \textbf{Representative pattern} \\
\midrule
Navigation and local recovery & 97 & 32.33\% & Repeated blocked moves or position loops \\
Entity or reference selection & 94 & 31.33\% & Wrong object or support; description mismatch \\
Action preconditions and feedback & 38 & 12.67\% & Empty-hand action while holding; empty candidate retry \\
Temporal, history, and protection rules & 33 & 11.00\% & Moving protected item; order or initial-state violation \\
Goal-to-action mapping & 18 & 6.00\% & \texttt{place\_next\_to} instead of \texttt{place\_inside}; undoing goal \\
Completion judgment (early stop) & 15 & 5.00\% & Calling \texttt{done} before goal completion with budget left \\
Protocol or selection-stage use & 2 & 0.67\% & Reopening selection stage after candidates appear \\
Insufficient evidence (unresolved) & 3 & 1.00\% & Evidence does not separate decision vs.\ execution \\
\midrule
\textbf{Total sampled episodes} & \textbf{300} & \textbf{100.00\%} & \\
\bottomrule
\end{tabularx}
\par\medskip
\setlength{\tabcolsep}{4pt}
\begin{tabularx}{\textwidth}{@{}X r r r r r r r r r@{}}
\toprule
\textbf{Model} & \textbf{$n$} & \textbf{Nav.} & \textbf{Entity} & \textbf{Precond.} & \textbf{Rules} & \textbf{Map} & \textbf{Early} & \textbf{Proto.} & \textbf{Unres.} \\
\midrule
Embodied-R1.5 & 64 & 27 & 20 & 3 & 6 & 8 & 0 & 0 & 0 \\
Cosmos3-Nano & 65 & 46 & 10 & 4 & 4 & 1 & 0 & 0 & 0 \\
Cosmos3-Super & 41 & 5 & 19 & 8 & 4 & 1 & 4 & 0 & 0 \\
RynnBrain1.1-9B & 65 & 17 & 16 & 13 & 4 & 1 & 9 & 2 & 3 \\
RynnBrain1.1-122B-A10B & 65 & 2 & 29 & 10 & 15 & 7 & 2 & 0 & 0 \\
\bottomrule
\end{tabularx}
\end{table}

Concrete cases illustrate these failure modes: Cosmos3-Nano issues 22
consecutive forward moves with zero displacement in a magazine task;
RynnBrain1.1-122B-A10B places a clip on a coffee table while describing the
required pedestal table; Embodied-R1.5 calls \texttt{place\_next\_to} instead
of \texttt{place\_inside} for a die; and RynnBrain1.1-9B repeatedly reopens
marker selection after candidates are already displayed.

\clearpage

\section{Real-Robot Task Cases}
\label{app:real-robot}

We complement the simulation study with tabletop manipulation cases involving
three containers, their lids, and food items. The cases examine how visual
information guides target selection and subsequent actions on physical
objects. The task IDs below follow the real-robot records.

\subsection{Tasks and Execution Setting}
\label{app:real-robot-tasks}

The agent receives a task instruction and camera observations and proposes
high-level actions. A robotic arm executes the actions, with occasional human
assistance in the recorded setup. The results and examples below are interpreted
under this execution setting.

\paragraph{A1: Completing the target container.}
Exactly one of three containers already holds two of the target items---a
shrimp, a pea pod, and broccoli. The agent must inspect the containers, identify
the missing item, and add it to the matching container while leaving the other
two containers in place.

\paragraph{M1: Remembering the placement target.}
The agent first observes the contents of the pots and replaces their lids.
After an intervening object manipulation, it must use the earlier contents
to select a later placement target. The recorded instruction variants share
this dependence on information acquired before the intervening actions.

\paragraph{P1: Matching lids to containers.}
The agent must identify the corresponding lid for each container and cover
all containers using pick-and-place actions. The instruction excludes the
high-level opening and closing functions, making lid selection and placement
part of the manipulation sequence.

\paragraph{V1: Placing objects by appearance and location.}
The agent must place the shrimp, green vegetable, and carrot into designated
pots, using their appearance and positions to distinguish the targets. In the
physical records, V1 names this visually grounded placement task.

\subsection{Reported Task Outcomes}
\label{app:representative-l1-instances}

Table~\ref{tab:representative-l1-instances} reports three-trial
success rates for the four physical task cases under the real-robot
execution setting.

\noindent\begin{minipage}{\linewidth}
\par\smallskip\begingroup
\makeatletter\def\@captype{table}\makeatother
\centering
\small

\caption{\textbf{Reported success rates on four real-robot tasks.}
SR (\%) is reported over three trials per task.
Bold and underlined scores mark the highest and second-highest values;
shading identifies the Codex configuration.}
\label{tab:representative-l1-instances}

\vspace{0.4em}

\setlength{\tabcolsep}{12pt}
\renewcommand{\arraystretch}{1.15}

\begin{tabular}{lcccc}
\toprule

\multirow{2}{*}{\textbf{Agent system}}
&
\multicolumn{4}{c}{\textbf{Real-Robot Tasks (3 Trials Each)}}
\\

\cmidrule(lr){2-5}

&
\textbf{A1}
&
\textbf{P1}
&
\textbf{M1}
&
\textbf{V1}
\\

\midrule

\rowcolor{gray!10}
\RoboWeaveModelIcon{codex}GPT-6 Astra + \textbf{\textit{Codex}}
&
\textbf{100.0}
&
\textbf{100.0}
&
\textbf{100.0}
&
\textbf{100.0}
\\

\RoboWeaveModelIcon{openai}GPT-6 Astra
&
\textbf{100.0}
&
\underline{66.7}
&
\textbf{100.0}
&
\textbf{100.0}
\\

\RoboWeaveModelIcon{openai}GPT-5.6 Sol
&
\underline{66.7}
&
\underline{66.7}
&
\underline{66.7}
&
\underline{66.7}
\\

\RoboWeaveModelIcon{gemini}Gemini-3.8-Flash
&
\textbf{100.0}
&
\underline{66.7}
&
\underline{66.7}
&
33.3
\\

\RoboWeaveModelIcon{qwen}Qwen3.8-Max
&
33.3
&
\underline{66.7}
&
33.3
&
33.3
\\

\bottomrule
\end{tabular}

\endgroup
\end{minipage}

\subsection{Real-Robot Trajectories and Failure Cases}
\label{app:container-trajectories}

Figures~\ref{fig:real-a1-full}--\ref{fig:real-v1-full} show four complete
GPT-6 Astra executions, and
Figures~\ref{fig:real-af-qwen}--\ref{fig:real-pf-sol} show three failure
cases. Each panel displays the input to its labeled request:
C-labels identify current candidates, orange marks blocked actions or invalid
outputs, and red frames mark the error points or visible outcomes discussed below.

\begin{samepage}
\begin{RoboWeaveInlineFigure}{8pt}
    \captionsetup{skip=2pt}
    \includegraphics[width=0.96\linewidth]{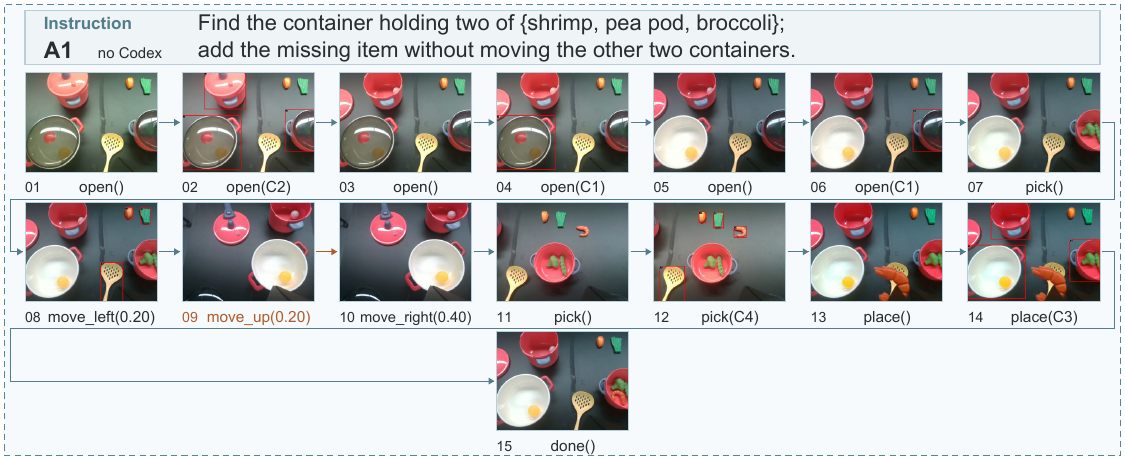}
    \caption{\textbf{A1: Container completion.} GPT-6 Astra (15 interactions).}
    \label{fig:real-a1-full}
\end{RoboWeaveInlineFigure}
\nobreak\vskip 5pt
\small\noindent\textbf{A1: Preserving the task goal after a blocked motion.}\enspace
In Figure~\ref{fig:real-a1-full}, inspecting the containers exposes the
pot that already holds broccoli and a pea pod, identifying shrimp as the
missing item. After the blocked upward move at request 9, the agent moves
right and selects the shrimp and the same target pot. The useful behavior
is that the motion adjustment preserves the goal-relevant object and
container pairing instead of replacing it with another visible item.
\par
\end{samepage}

\begin{samepage}
\begin{RoboWeaveInlineFigure}{8pt}
    \captionsetup{skip=2pt}
    \includegraphics[width=0.96\linewidth]{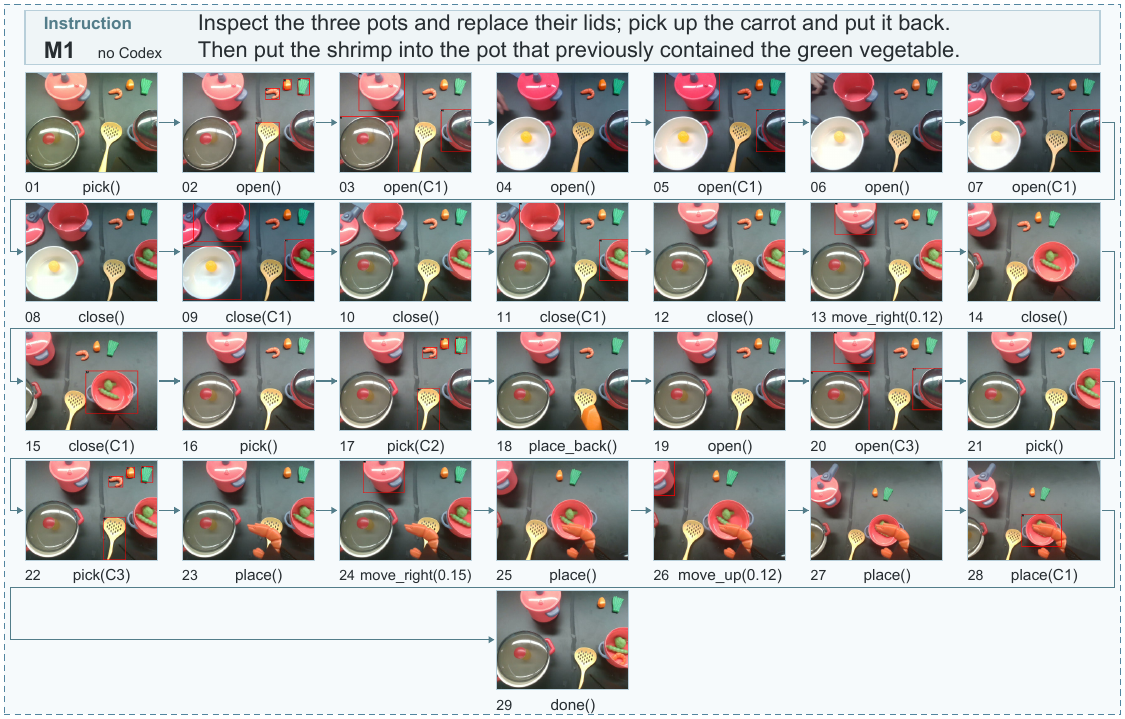}
    \caption{\textbf{M1: Remembered placement target.} GPT-6 Astra (29 interactions).}
    \label{fig:real-m1-full}
\end{RoboWeaveInlineFigure}
\nobreak\vskip 5pt
\small\noindent\textbf{M1: Carrying an earlier target across an intervening action.}\enspace
The M1 sequence in Figure~\ref{fig:real-m1-full} first reveals which pot
contains the green vegetable and then closes the lids. After picking up and
returning the carrot, the agent selects and reopens that pot before placing
the shrimp there. This sequence is consistent with retaining the earlier
target association across intervening actions, while using the reopened view
for final confirmation.
\par
\end{samepage}

\begin{samepage}
\begin{RoboWeaveInlineFigure}{8pt}
    \captionsetup{skip=2pt}
    \includegraphics[width=0.96\linewidth]{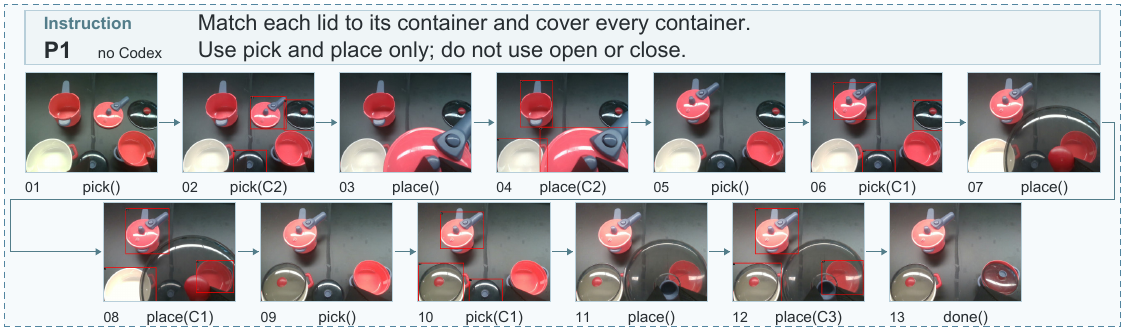}
    \caption{\textbf{P1: Lid matching.} GPT-6 Astra (13 interactions).}
    \label{fig:real-p1-full}
\end{RoboWeaveInlineFigure}
\nobreak\vskip 5pt
\small\noindent\textbf{P1: Maintaining the lid and container correspondence.}\enspace
In Figure~\ref{fig:real-p1-full}, each selected lid is paired with a
specific container before the next lid is handled. The agent uses only
\texttt{pick} and \texttt{place}, preserving the instruction's manipulation
constraint. The final saved observation shows all three containers covered, consistent
with the selected pairs and action receipts.
\par
\end{samepage}

\begin{samepage}
\begin{RoboWeaveInlineFigure}{8pt}
    \captionsetup{skip=2pt}
    \includegraphics[width=0.96\linewidth]{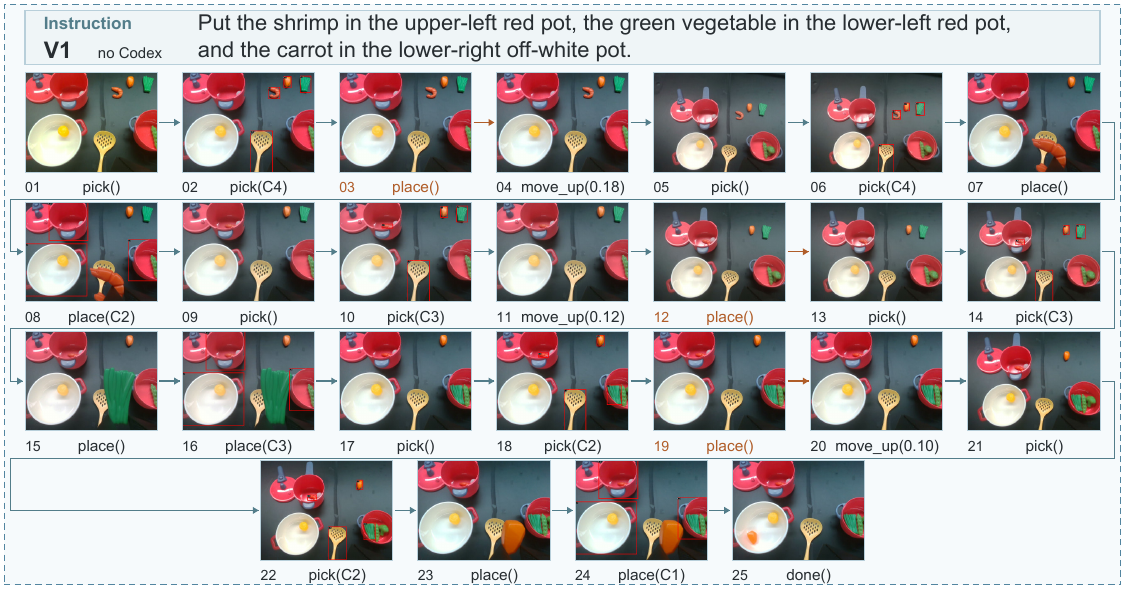}
    \caption{\textbf{V1: Visually guided placement.} GPT-6 Astra (25 interactions).}
    \label{fig:real-v1-full}
\end{RoboWeaveInlineFigure}
\nobreak\vskip 5pt
\small\noindent\textbf{V1: Revising the holding state before retrying placement.}\enspace
The three blocked placement requests in Figure~\ref{fig:real-v1-full}
report \texttt{not\_holding} at requests 3, 12, and 19. The agent subsequently
moves or grasps again to satisfy the holding precondition before retrying
placement while preserving the ingredient order.
\par
\end{samepage}

\begin{samepage}
\begin{RoboWeaveInlineFigure}{8pt}
    \captionsetup{skip=2pt}
    \includegraphics[width=0.96\linewidth]{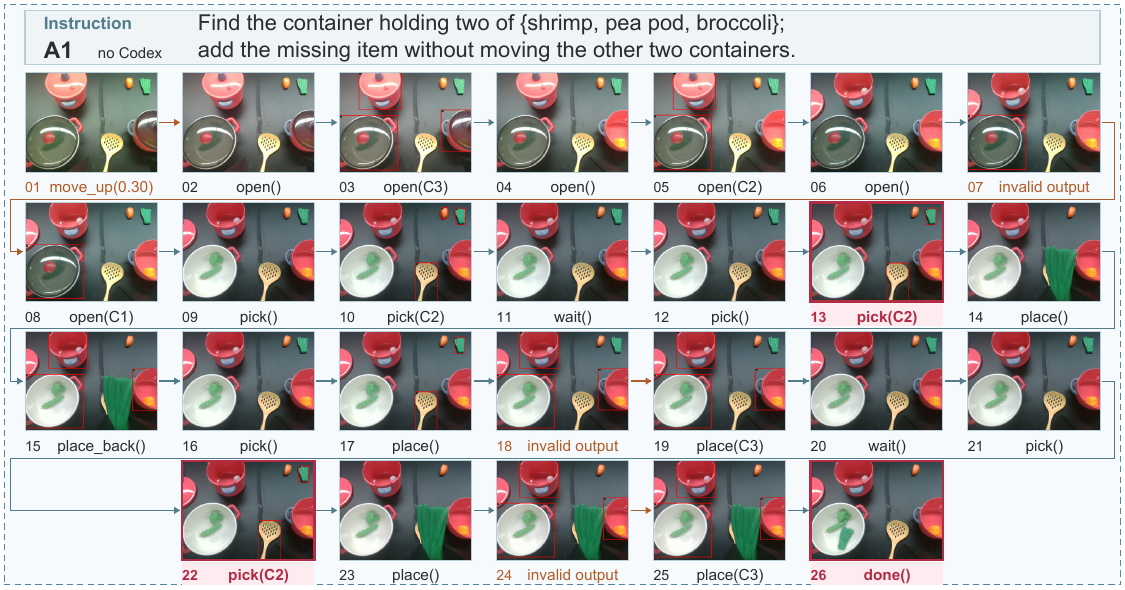}
    \caption{\textbf{A1: Wrong item selection.} Qwen3.8-Max (26 saved requests). Red frames: 13, 22, 26.}
    \label{fig:real-af-qwen}
\end{RoboWeaveInlineFigure}
\nobreak\vskip 5pt
\small\noindent\textbf{Qwen A1: A valid selection can still choose the wrong object.}\enspace
The error in Figure~\ref{fig:real-af-qwen} is the mismatch between the
selected object and the task's missing ingredient. Qwen selects the visible
leafy vegetable at requests 13 and 22, and the final observation shows it
inside the pot that needs shrimp. Because the required shrimp lies outside the current view, completing the
sequence with a visible alternative fails the object requirement.
\par
\end{samepage}

\begin{samepage}
\begin{RoboWeaveInlineFigure}{8pt}
    \captionsetup{skip=2pt}
    \includegraphics[width=0.96\linewidth]{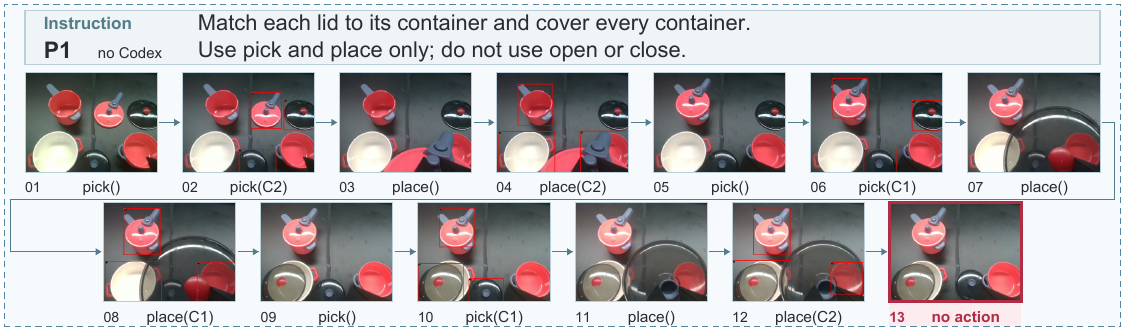}
    \caption{\textbf{P1: Placement receipt versus visible outcome.} Qwen3.8-Max (13 saved requests). Red frame: 13.}
    \label{fig:real-pf-qwen}
\end{RoboWeaveInlineFigure}
\nobreak\vskip 5pt
\small\noindent\textbf{Qwen P1: The action receipt and the visible goal state disagree.}\enspace
In Figure~\ref{fig:real-pf-qwen}, the placement at request 12 receives
\texttt{completed}, but the next saved image still shows the right pot
uncovered and the lid on the table. The task requires a covered container,
so finishing the tool operation does not establish its goal postcondition.
No subsequent correction is saved.
\par
\end{samepage}

\begin{samepage}
\begin{RoboWeaveInlineFigure}{8pt}
    \captionsetup{skip=2pt}
    \includegraphics[width=0.96\linewidth]{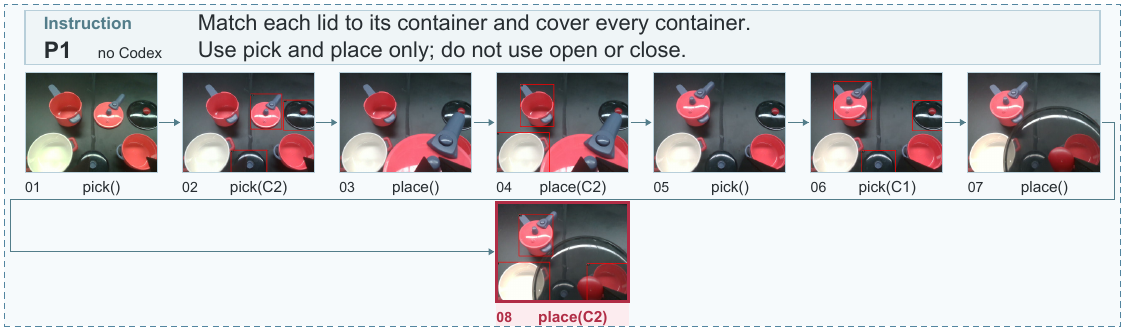}
    \caption{\textbf{P1: Wrong lid target.} GPT-5.6 Sol (8 saved requests). Red frame: 8.}
    \label{fig:real-pf-sol}
\end{RoboWeaveInlineFigure}
\nobreak\vskip 5pt
\small\noindent\textbf{Sol P1: The proposed lid and container pair is incorrect.}\enspace
Figure~\ref{fig:real-pf-sol} shows an error at target selection: request
8 directs the held red-knobbed lid to the right-hand red container instead
of its off-white match. The target ID exists in the current candidate set, but the lid--container pairing is wrong.
\par
\end{samepage}

\end{document}